\documentclass[11pt,a4paper]{article}

\usepackage[T1]{fontenc}
\usepackage{amsmath, amsfonts, amssymb, amsthm, mathtools}
\usepackage{lmodern}
\usepackage[tracking=true, kerning=true, spacing=true]{microtype}

\usepackage[
    a4paper,
    top=2.85cm,   
    bottom=3.15cm,    
    left=2.7cm,     
    right=2.7cm,     
    footskip=1.2cm   
]{geometry}

\usepackage{graphicx}
\usepackage[font=small, labelfont=bf, labelsep=period, margin=1.2cm]{caption} 
\usepackage{subcaption}
\usepackage{booktabs}            
\usepackage{threeparttable}
\usepackage{algorithm}
\usepackage{algorithmic}

\usepackage[x11names]{xcolor}
\definecolor{theorynavy}{rgb}{0.05, 0.15, 0.45} 
\usepackage[colorlinks=true,
            linkcolor=theorynavy,
            citecolor=theorynavy,
            urlcolor=theorynavy,
            breaklinks=true,
            pdfborder={0 0 0}]{hyperref}

\usepackage{titlesec}
\titleformat{\section}{\large\bfseries}{\thesection.}{0.6em}{}
\titlespacing*{\section}{0pt}{2.2ex plus 0.5ex minus .2ex}{1.0ex plus .2ex}
\titleformat{\subsection}{\normalsize\bfseries}{\thesubsection.}{0.5em}{}
\titlespacing*{\subsection}{0pt}{1.8ex plus 0.4ex minus .2ex}{0.7ex plus .2ex}
\titleformat{\subsubsection}{\normalsize\itshape}{\thesubsubsection.}{0.5em}{}
\titlespacing*{\subsubsection}{0pt}{1.4ex plus 0.3ex minus .2ex}{0.5ex plus .2ex}
\titleformat{\paragraph}[runin]{\normalfont\normalsize\bfseries}{}{0pt}{}
\titlespacing*{\paragraph}{0pt}{1.2ex plus 0.3ex minus .2ex}{0.8em}

\theoremstyle{plain}
\newtheorem{theorem}{Theorem}[section]
\newtheorem{corollary}[theorem]{Corollary}
\newtheorem{lemma}[theorem]{Lemma}
\newtheorem{proposition}[theorem]{Proposition}

\theoremstyle{definition}
\newtheorem{hypothesis}{Assumption}
\newtheorem{definition}[theorem]{Definition}

\theoremstyle{remark}
\newtheorem{remark}[theorem]{Remark}

\numberwithin{equation}{section}
\allowdisplaybreaks
\usepackage{authblk}

\newcommand{\defeq}{\triangleq}
\newcommand{\Les}{L_{\mathrm{ES}}}
\newcommand{\NFE}{\mathrm{NFE}}
\newcommand{\kobj}{\kappa_{\mathrm{obj}}}

\renewenvironment{abstract}{%
  \vspace{0.6em}%
  \begin{center}%
    {\small\bfseries\scshape Abstract}%
  \end{center}%
  \vspace{-0.6em}%
  \quotation\small\noindent%
}{%
  \par\vspace{0.8em}%
  \noindent\textbf{Keywords:} Zeroth-order optimization, stochastic gradient descent, interpolation regime, critical batch size, query complexity, single-sample rule.\par%
  \vspace{0.3em}%
  \noindent\textbf{Mathematics Subject Classification (2020):} 90C56, 90C15, 90C25, 62L20.%
  \endquotation\vspace{1.0em}%
}

\begin{document}

\title{\LARGE\bfseries Critical Batch Size and the Single-Sample Rule\\[0.35ex]
for Zeroth-Order SGD under Interpolation}

\author[1]{Killian Guillaume}
\author[1]{Julien Chhor}
\affil[1]{Toulouse School of Economics, Universit\'e Toulouse Capitole, Toulouse, France}

\date{\vspace{-2.5ex}}
\maketitle

\begin{abstract}
Modern overparameterized models interpolate their training data, a regime known to accelerate first-order SGD. We study mini-batch zeroth-order SGD (ZO-SGD) under interpolation, with two-point estimators that give each sampled component its own random direction, and measure cost in function evaluations (NFE). With constant step sizes, ZO-SGD converges at an $\mathcal{O}(d/k)$ rate for smooth convex objectives and linearly for strongly convex and Polyak--\L{}ojasiewicz (PL) objectives, matching first-order interpolation rates up to a factor $d$. For strongly convex and PL objectives, our NFE guarantees depend on the batch size $m$, up to a constant factor, only through $D\Les + (m-1)B$, where $D = \Theta(d)$ and $\Les$ is an expected-smoothness constant. When $\Les \le nL$, which holds for convex components, this yields a critical batch size $m_{\mathrm{crit}} = D\Les/B$, below which the guaranteed NFE barely depends on $m$ and above which it grows linearly. The single-sample choice $m = 1$ is a safe default: its guarantee is within a factor $1+(4d)^{-1}+\mathcal{O}(d^{-2})$ of that of the best batch size, and within $d/(d-1)$ when $\Les > nL$, whereas that of the full batch can be $1+\Theta(n/m_{\mathrm{crit}})$ times worse, a penalty that a worst-case lower bound shows to be intrinsic to constant-step ZO-SGD, up to a constant factor, in the strongly convex case. Without interpolation, the guarantee of $m = 1$ stays within a factor $d/(d-1)$ of that of the best batch size in the strongly convex case. We also show that sharing a single direction across the mini-batch, as in MeZO, divides the critical batch size of our guarantees by $D$. Experiments on synthetic problems, including a non-convex PL objective, are consistent with these predictions.
\end{abstract}

\section{Introduction}

Zeroth-order (ZO) optimization is widely used for problems where gradient computation is intractable or altogether inaccessible. 
Its reach now spans adversarial robustness evaluation~\cite{Chen_2017}, memory-efficient fine-tuning of billion-parameter language models~\cite{malladi2023mezo}, 
and reinforcement learning policy search~\cite{salimans2017evolutionstrategiesscalablealternative}. 
Because each function evaluation is expensive in these applications, the natural measure of cost is the total Number of Function Evaluations (NFE), and the mini-batch size $m$ is the main knob trading the cost of an iteration against its progress. In practice, ZO methods use very few random directions per iteration: MeZO~\cite{malladi2023mezo}, for instance, uses a single direction per step, shared by a mini-batch of data, a choice motivated empirically by its efficiency. Lin et al.~\cite{lin2026multiquery} show that averaging several directional estimates per iteration is query-inefficient. To the best of our knowledge, how the number of sampled components affects the query complexity of ZO-SGD under interpolation has, however, not been characterized.
In this work, we provide this characterization under the interpolation regime, connecting a well-studied structural property of modern overparameterized models to the oracle efficiency of zeroth-order methods: we identify a critical batch size below which our guaranteed NFE is essentially independent of the batch size and above which it grows linearly, and we show that, for our guarantees, $m = 1$ is always a safe default choice. Throughout, the batch size $m$ counts sampled components, each of which receives its own random direction; we compare this estimator with the shared-direction estimator of MeZO in Remark~\ref{rem:shared}. We consider the finite-sum problem:

\begin{equation}
    \label{eq:problem_statement}
    \min_{\theta \in \mathbb{R}^d} F(\theta) \defeq \frac1n\sum_{i = 1}^n f_i(\theta),
\end{equation}
where $n \ge 2$ and each $f_i$ is smooth. 
We treat three regimes: $F$ convex or strongly convex, with convex components, 
and $F$ satisfying the Polyak--\L{}ojasiewicz (PL) condition, with neither $F$ nor the $f_i$ required to be convex. 
The algorithm accesses the components only through function values $f_i(\theta)$ of randomly sampled indices~$i$.

Duchi et al.~\cite{duchi2014optimalrateszeroorderconvex} established the minimax-optimal convergence rate of $\mathcal{O}(\sqrt{d/k})$, where $k$ is the number of iterations and $d$ the dimension, for ZO methods on smooth convex functions in the \emph{general} stochastic setting. Our work shows that under the additional interpolation assumption, this rate can be strictly improved to $\mathcal{O}(d/k)$, matching deterministic ZO-GD and variance-reduced ZO-SVRG without their computational overhead. The main drawback of these methods is their strong dependence on the problem’s dimension $d$. For strongly convex functions and under further smoothness assumptions (e.g., twice-differentiable functions with Lipschitz Hessian), Yu et al.~\cite{yu2024stochasticzerothorderoptimizationstrongly} showed that one can improve this rate to $\mathcal{O}(dk^{-2/3}\alpha^{-1})$ where $\alpha$ is the strong convexity parameter, thanks to favorable geometric properties of the objective.

Schmidt and Le Roux~\cite{schmidt2013fastconvergencestochasticgradient} showed that, under a strong growth condition, constant-step SGD attains the rates of full gradient descent for smooth convex and strongly convex objectives. This condition is closely related to interpolation: modern overparameterized models can fit their training data exactly and still generalize well, contrary to the classical bias--variance trade-off, a phenomenon known as double descent~\cite{Belkin_2019}. Under interpolation, Ma et al.~\cite{ma2018powerinterpolationunderstandingeffectiveness} and Vaswani et al.~\cite{vaswani2019fastfasterconvergencesgd} showed that constant-step SGD attains the iteration complexity of full-batch gradient descent, up to replacing $L$ by $L_{\max}$, while each of its iterations costs a single gradient evaluation instead of $n$.

As shown in Table~\ref{tab:fo}, there is clear evidence of a connection between variance-reduced algorithms and the interpolation setting. Ma et al.~\cite{ma2018powerinterpolationunderstandingeffectiveness} show that, under interpolation and for strongly convex losses, mini-batch SGD with a constant step size already converges exponentially fast, which leaves little room for explicit variance reduction: in this regime, the variance of SGD is already reduced. Indeed, Garrigos and Gower~\cite[Lemma 4.17]{garrigos2024handbookconvergencetheoremsstochastic} established that, for finite-sum problems under the interpolation assumption, the gradient noise at the minimizer is null.

These recent results on SGD under interpolation motivate us to study the behavior of ZO algorithms in the same setting. Our goal is to determine whether, under identical assumptions, ZO algorithms can also achieve faster convergence and whether they continue to suffer from a dimension-dependent penalty. Moreover, summarizing known convergence rates for first order methods will guide us in identifying potential improvements yet to be discovered for ZO algorithms.

\paragraph{Our contributions.} While the accelerated convergence of first-order SGD under the interpolation regime is now well-documented, the behavior of ZO oracles in this setting has received much less attention. In this work, we bridge this gap with the following theoretical and empirical contributions:
\begin{itemize}
    \item \textbf{Convergence of ZO-SGD under interpolation.} With a constant step size, mini-batch ZO-SGD attains an $\mathcal{O}(d/k)$ rate for smooth convex objectives and the linear rates $\mathcal{O}\left((1-\frac{\alpha}{2\mathcal{L}(m)})^k\right)$ for $\alpha$-strongly convex and $\mathcal{O}\left((1-\frac{\alpha_{\mathrm{PL}}^2}{4L\mathcal{L}(m)})^k\right)$ for $\alpha_{\mathrm{PL}}$-PL objectives. For $m = 1$ these read $\mathcal{O}\left((1-\frac{\alpha}{4d\Les})^k\right)$ and $\mathcal{O}\left((1-\frac{\alpha_{\mathrm{PL}}^2}{8dL\Les})^k\right)$, where $\Les \le L_{\max}$ is the expected-smoothness constant of Definition~\ref{def:Les}; these are the first-order interpolation rates of SGD~\cite{garrigos2024handbookconvergencetheoremsstochastic, vaswani2019fastfasterconvergencesgd} up to a factor $d$, without any explicit variance reduction. Rates of this type are in line with unified analyses of SGD~\cite{gorbunov2019unified, khaled2020better} (see Section~\ref{related_works}). Our analysis makes explicit the dependence on $m$ and the smoothing bias.

    \item \textbf{A critical batch size for zeroth-order SGD.} For strongly convex and PL objectives with $\Les \le nL$, our query-complexity guarantees depend on $m$ only through $D \Les + (m-1)B$, so that $\mathrm{NFE}(m,\varepsilon)/\mathrm{NFE}(1,\varepsilon) = \Theta\left(1 + \frac{m-1}{m_{\mathrm{crit}}}\right)$ with $m_{\mathrm{crit}} = D \Les/B$ (Corollary~\ref{cor:critical_batch}). Below $m_{\mathrm{crit}}$, our guarantee is essentially independent of $m$, so that the batch size can be chosen for parallelism reasons without degrading it. Above it, the guarantee grows linearly with $m$. Since $m_{\mathrm{crit}} \ge D$, every batch size satisfies $m \le m_{\mathrm{crit}}$ as soon as $n \le D$, e.g., for overparameterized PL problems with $d \gg n$; our guarantee for any batch size is then at most $2$ times the one for $m = 1$. For the shared-direction estimator of MeZO~\cite{malladi2023mezo}, the same analysis gives a critical batch size $\Les/B$, a factor $D$ smaller (Remark~\ref{rem:shared}).
    \item \textbf{The single-sample rule as a safe default.} For convex objectives, $m = 1$ exactly minimizes our query-complexity bound. For strongly convex and PL objectives, the minimizer lies in $\{1, n\}$. When $\Les \le nL$, $m = 1$ is within a factor $1 + \frac{1}{4d} + \mathcal{O}(1/d^2)$ of the optimum of our bound (and in any case at most $\frac76$). When $\Les > nL$, the full batch is optimal, but $m = 1$ remains within a factor $\frac{d}{d-1}$ of it. Conversely, choosing the full batch when $m^\star = 1$ can cost a factor $1 + \Theta(n/m_{\mathrm{crit}})$.

    \item \textbf{A matching worst-case lower bound.} On a hard interpolating quadratic instance, no constant step size allows mini-batch ZO-SGD to beat our strongly convex guarantee by more than a factor $64$ as $\varepsilon \to 0$, uniformly in $m$, $d$ and $n$; under PL, the gap is $\mathcal{O}(L/\alpha_{\mathrm{PL}})$. In the strongly convex case, the $(m-1)B$ penalty is therefore intrinsic to constant-step ZO-SGD in the worst case, up to a constant factor, and not an artifact of the analysis.

    \item \textbf{Beyond exact interpolation.} For strongly convex objectives with a gradient noise $\sigma_\star^2 > 0$ at the optimum, we reduce the analysis to an interpolating problem plus a pure noise term, and obtain an explicit guarantee that is affine in $m$. The noise term decreases by at most a factor $d/(d-1)$ with the batch size, so that $m = 1$ stays within a factor $\frac{d}{d-1}$ of the best guarantee, while the critical batch size grows with $\sigma_\star^2/\varepsilon$.
    \item \textbf{Numerical experiments.} On synthetic problems, including a non-convex PL objective, the critical batch size persists with tuned step sizes, moves with the heterogeneity of the components as predicted by $m_{\mathrm{crit}}$, and is much smaller with a direction shared by the mini-batch, as predicted by Remark~\ref{rem:shared} (Section~\ref{numexp}).
\end{itemize}

Table~\ref{tab:fo} summarizes first-order rates under these assumptions; Table~\ref{tab:zo} places our contributions within the ZO landscape.

\begin{table}[t]
\centering
\small
\begin{threeparttable}
    \caption{\textbf{First-Order (FO) convergence rates.} Comparison across $L$-smooth convex, $\alpha$-strongly convex, and non-convex Polyak--\L{}ojasiewicz (PL) functions after $k$ iterations.}
    \label{tab:fo}

    \renewcommand{\arraystretch}{1.4} 
    
    \begin{tabular}{@{}lcccc@{}}
        \toprule
        & \textbf{SGD} & \textbf{GD} & \textbf{SVRG} & \textbf{SGD interp.} \\
        \cmidrule(r){1-1} \cmidrule(l){2-5}
        
        \textbf{Convex} &
        $\mathcal{O}\bigl(1/\sqrt{k}\bigr)$ &
        $\mathcal{O}\bigl(L/k\bigr)$ &
        $\mathcal{O}\bigl(1/k\bigr)$ &
        $\mathcal{O}\bigl(1/k\bigr)$ \\
        
        \textbf{Strongly convex} &
        $\mathcal{O}\bigl(1/(\alpha k)\bigr)$ &
        $\mathcal{O}\bigl((1-\tfrac{\alpha}{L})^k\bigr)$ &
        $\mathcal{O}\bigl(e^{-\alpha k/L_{\max}}\bigr)$ &
        $\mathcal{O}\bigl((1-\tfrac{\alpha}{L_{\max}})^k\bigr)$ \\
        
        \textbf{Non-convex (PL)} &
        $\tilde{\mathcal{O}}\bigl(1/k\bigr)$ &
        $\mathcal{O}\bigl((1-\tfrac{\alpha_{\mathrm{PL}}}{L})^k\bigr)$ &
        $\mathcal{O}\bigl(e^{-\alpha_{\mathrm{PL}} k/L_{\max}}\bigr)$ &
        $\mathcal{O}\bigl((1-\tfrac{\alpha_{\mathrm{PL}}^2}{L L_{\max}})^k\bigr)$ \\
        \bottomrule
    \end{tabular}

    \begin{tablenotes}[flushleft]
        \footnotesize
        \item \textit{References:}~\cite{bassily2018exponential, garrigos2024handbookconvergencetheoremsstochastic, Nesterov2004, Johnson2013, ma2018powerinterpolationunderstandingeffectiveness, rakhlin2012makinggradientdescentoptimal, Xiao2014, karimi2016linear, vaswani2019fastfasterconvergencesgd}.
        \item SGD rates are for decreasing step sizes; $\tilde{\mathcal{O}}$ hides logarithmic factors. For SVRG and SGD interp., $L_{\max}$ is the maximum component smoothness. The PL rate of SVRG is proved for convex components~\cite{karimi2016linear}, and that of SGD interp. assumes interpolation only (no strong growth condition).
    \end{tablenotes}
\end{threeparttable}
\end{table}

\begin{table}[t]
\centering
\small
\begin{threeparttable}
    \caption{\textbf{Zeroth-Order (ZO) convergence rates.} Comparison across $L$-smooth convex, $\alpha$-strongly convex, and non-convex Polyak--\L{}ojasiewicz (PL) functions.}
    \label{tab:zo}
    \renewcommand{\arraystretch}{1.4}
    \begin{tabular}{@{}lcccc@{}}
        \toprule
        & \textbf{ZO-SGD} & \textbf{ZO-GD} & \textbf{ZO-SVRG} & \textbf{ZO-SGD interp. (Ours)} \\
        \cmidrule(r){1-1} \cmidrule(l){2-5}
        \textbf{Convex} &
        $\mathcal{O}\bigl(\sqrt{d/k}\bigr)$ &
        $\mathcal{O}\bigl(d/k\bigr)$ &
        $\mathcal{O}\bigl(d/S\bigr)$ &
        $\boldsymbol{\mathcal{O}\bigl(d/k\bigr)}$ \\
        \textbf{Strongly convex} &
        $-$ &
        $\mathcal{O}\bigl((1-\tfrac{\alpha}{8(d+4)L})^k\bigr)$ &
        $\mathcal{O}\bigl((\tfrac34)^{S}\bigr)$ &
        $\boldsymbol{\mathcal{O}\bigl((1-\tfrac{\alpha}{4d\Les})^k\bigr)}$ \\
        \textbf{Non-convex (PL)} &
        $-$ &
        $\mathcal{O}\bigl((1-\tfrac{\alpha_{\mathrm{PL}}}{dL})^k\bigr)$ &
        $-$ &
        $\boldsymbol{\mathcal{O}\left(\left(1-\tfrac{\alpha_{\mathrm{PL}}^2}{8dL \Les}\right)^k\right)}$ \\
        \bottomrule
    \end{tabular}
    \begin{tablenotes}[flushleft]
        \footnotesize
        \item \textit{References:} ZO-SGD~\cite{duchi2014optimalrateszeroorderconvex}; ZO-GD~\cite{Nesterov2017} (convex and strongly convex) and~\cite{kozak2023zeroth} (PL); ZO-SVRG~\cite{JMLR:v22:20-611}. The rates for \textbf{ZO-SGD interp.} are the contributions of this work.
        \item $k$ is the number of iterations: an iteration costs $\mathcal{O}(1)$ function evaluations for ZO-SGD, $\mathcal{O}(n)$ for ZO-GD and $2m$ for ours. Rates are stated up to additive terms in the smoothing parameter $\mu$, which vanish as $\mu \to 0$.
        \item ZO-SGD (convex) assumes bounded stochastic gradients. For ZO-SVRG, $S$ is the number of epochs; in the strongly convex case, every component is assumed $\alpha$-strongly convex and an epoch has $\Theta(dL/\alpha)$ inner iterations. A dash means that we did not find a rate for this method under the assumptions of this table; under an additional Lipschitz-Hessian assumption, see~\cite{yu2024stochasticzerothorderoptimizationstrongly} for strongly convex objectives.
        \item For ZO-SGD interp., $\Les \in [L, L_{\max}]$ is the expected-smoothness constant of Definition~\ref{def:Les}, $L_{\max}$ is the maximum component smoothness and $\alpha_{\mathrm{PL}}$ is the PL parameter.
    \end{tablenotes}
\end{threeparttable}
\end{table}

The remainder of this paper is structured as follows. Section~\ref{related_works} discusses related work, 
and Section~\ref{notations} introduces our notation, the zeroth-order estimator and our assumptions. 
Section~\ref{convergence} presents our main convergence results under interpolation, establishing a 
$\mathcal{O}(d/k)$ rate for convex objectives, a linear $\mathcal{O}\bigl((1-\frac{\alpha}{2\mathcal L(m)})^k\bigr)$ rate for the 
$\alpha$-strongly convex case and $\mathcal{O}\left(\left(1-\tfrac{\alpha_\mathrm{PL}^2}{4L \mathcal L(m)}\right)^k\right)$ for non-convex PL objectives. 
Section~\ref{query-complexity} analyzes the query complexity, identifies the critical batch size, shows that $m = 1$ is a safe default choice, and derives a matching lower bound on a hard instance. 
Section~\ref{sec:noise} extends the analysis beyond exact interpolation in the strongly convex case, and Section~\ref{numexp} provides numerical experiments on synthetic problems, including a non-convex PL objective. Section~\ref{sec:limitations} discusses limitations and open questions, and Section~\ref{conclusion} concludes the paper. 
Proofs are deferred to Appendix~\ref{proof}, Appendix~\ref{appendix} shows that $L_{\max} \le nL$ for convex components and treats the shared-direction estimator, and Appendix~\ref{sec:exp_details} gives the details of the experiments.

\section{Related Work}
\label{related_works}

\paragraph{Foundations of zeroth-order optimization.}
Early gradient estimators built from function values include SPSA~\cite{119632}, which uses two evaluations per step along a random perturbation; Flaxman et al.~\cite{flaxman2004onlineconvexoptimizationbandit} showed that a single function evaluation suffices to build a gradient estimate that is unbiased for a smoothed version of the objective. Duchi et al.~\cite{duchi2014optimalrateszeroorderconvex} showed that, for stochastic convex optimization with two-point feedback, a dimension-dependent slowdown is unavoidable in the minimax sense, and Nesterov and Spokoiny~\cite{Nesterov2017} obtained $\mathcal{O}(d/k)$ rates for smooth deterministic problems with Gaussian smoothing, and $\mathcal{O}(d^2/k^2)$ with acceleration. This dimension dependence has since motivated a rich line of work seeking to either match it tightly~\cite{duchi2014optimalrateszeroorderconvex,shamir2015optimalalgorithmbanditzeroorder,yu2024stochasticzerothorderoptimizationstrongly} or circumvent it under additional structural assumptions such as sparsity, where~\cite{balasubramanian2019zerothordernonconvexstochasticoptimization} obtained a polylogarithmic dependence on $d$. Random-direction estimators were extended to stochastic non-convex problems by~\cite{ghadimi2013stochastic}, and compared with other gradient approximations, as a function of the number of function evaluations, by~\cite{berahas2022theoretical}. We refer the reader to~\cite{liu2020primerzerothorderoptimizationsignal} for an introduction to zeroth-order optimization and its applications in signal processing and machine learning.

\paragraph{Zeroth-order optimization in deep learning.}
Beyond convex theory, ZO methods have found strong empirical performance in modern deep learning. Chen et al.~\cite{chen2019zoadammzerothorderadaptivemomentum} adapted Adam to the ZO setting with strong results on adversarial attack benchmarks, while Salimans et al.~\cite{salimans2017evolutionstrategiesscalablealternative} deployed evolution strategies and Chen et al.~\cite{chen2024deepzeroscalingzerothorderoptimization} coordinate-wise gradient estimation at deep-network scale. Most notably, Malladi et al.~\cite{malladi2023mezo} (MeZO) showed that ZO-SGD with a single random direction per step, shared by a mini-batch of data, enables memory-efficient fine-tuning of billion-parameter language models. Their memory savings come from in-place perturbations regenerated from a random seed, while the use of a single direction is motivated empirically, as the most efficient choice in preliminary experiments; the effect of the batch size on the query complexity is not characterized. More recently, GRZO~\cite{tan2026grzo} draws one pseudo-independent perturbation per example of the mini-batch, instead of a shared one, for the fine-tuning of language models, and Song et al.~\cite{song2026edge} characterize the mean-square linear stability of ZO methods based on the two-point estimator. Focusing on the query complexity is highly pertinent, given that the Number of Function Evaluations (NFE) is the standard measure of efficiency in derivative-free optimization~\cite{Nesterov2017, duchi2014optimalrateszeroorderconvex}.

\paragraph{Variance-reduced ZO methods.}
To recover first-order-like rates despite the dimension penalty, several works have transposed variance-reduction techniques to the ZO setting~\cite{liu2018zerothorderstochasticvariancereduction,JMLR:v22:20-611,zhang2024zerothorderkatyushaacceleratedderivativefree,gautam2024variancereducedzerothordermethodsfinetuning}. These estimators improve the query complexity of ZO-SGD, some of them reaching the $\mathcal{O}(d/k)$ rate of deterministic ZO-GD (and ZO-Katyusha attaining an accelerated linear rate for strongly convex objectives), at the cost of periodic full-batch passes or auxiliary memory. We show that under interpolation, explicit variance reduction is not strictly necessary to match these rates. Vanilla ZO-SGD with $m=1$ already attains the same dependence on $d$ and $k$, with $\Les$ in place of $L$.

\paragraph{Interpolation and first-order SGD.}
The interpolation regime, in which modern overparameterized models perfectly fit the training set~\cite{Belkin_2019,Bartlett_2020,belkin2021fitfearremarkablemathematical, zhang2017understandingdeeplearningrequires, nakkiran2019deepdoubledescentbigger}, has influenced the analysis of first-order SGD. Under this assumption (or the related strong growth condition of~\cite{schmidt2013fastconvergencestochasticgradient}), the stochastic gradient variance vanishes at the optimum, and SGD with constant step size attains the rates of full-batch GD~\cite{ma2018powerinterpolationunderstandingeffectiveness,vaswani2019fastfasterconvergencesgd,garrigos2024handbookconvergencetheoremsstochastic}, and accelerated rates with Nesterov momentum~\cite{vaswani2019fastfasterconvergencesgd}. This is the mechanism we exploit in the zeroth-order setting. For first-order SGD, a critical mini-batch size under interpolation was identified by Ma et al.~\cite{ma2018powerinterpolationunderstandingeffectiveness}, and this analysis was extended to the PL condition, with a batch-size-dependent step size, by Bassily et al.~\cite{bassily2018exponential}. Additionally, optimal mini-batch sizes in the presence of gradient noise at the optimum were derived by Gower et al.~\cite{gower2019sgd}. We measure the heterogeneity of the components through the expected smoothness of~\cite{gower2019sgd}, which refines the dependence on the maximal smoothness $L_{\max}$. More generally, unified analyses of SGD~\cite{gorbunov2019unified, khaled2020better} rely on a bound on the second moment of the stochastic gradient, and cover mini-batch sampling and gradient compression such as quantization. As $\mu \to 0$, the two-point estimator is also an unbiased random compression of the gradient, and the second-moment bound of Lemma~\ref{lem:5} is of this type.

\paragraph{Bridging interpolation and zeroth-order optimization.}
Few works combine these two lines of research. Roy et al.~\cite{roy2020escaping} study how fast stochastic algorithms escape saddle points under interpolation-like conditions, including with zeroth-order information. Two works close to ours each have a limitation that the other avoids.
On the theoretical side, Lobanov and Gasnikov~\cite{lobanov2024acceleratedzeroordersgdmethod} show that under a vanishing-variance condition at the optimum, Nesterov-type acceleration can be transferred to the ZO setting, yielding an $\mathcal{O}(1/k^2)$ rate for convex objectives. 
Their analysis relies on an accelerated scheme with three sequences. They choose the mini-batch size of this scheme so as to obtain a total number of queries that they describe as optimal. We study instead, for plain ZO-SGD, how the number of queries varies with the mini-batch size. On the empirical side, Malladi et al.~\cite{malladi2023mezo} demonstrate the effectiveness of ZO-SGD with a single direction per step for LLM fine-tuning, a choice motivated empirically rather than by a query-complexity analysis. 
We analyze plain two-point ZO-SGD under standard $L$-smoothness and establish a \emph{query-complexity} characterization of the batch size, with a matching worst-case lower bound for constant-step ZO-SGD in the strongly convex case, up to a constant factor. Our estimator assigns to each sampled component its own direction; we compare it with the shared-direction estimator of MeZO in Remark~\ref{rem:shared}.

\section{Problem Setup and Notation}
\label{notations}

\paragraph{Notation.} 
Throughout this paper, we use standard asymptotic notation $\mathcal{O}(\cdot)$ and $\Omega(\cdot)$ to hide universal constants. 
For any vectors $\theta, u \in \mathbb{R}^d$, $\langle \theta, u \rangle$ denotes the standard inner product and 
$\|\cdot\|$ represents the Euclidean norm $\ell_2$. 
The unit sphere in $\mathbb{R}^d$ is denoted $\mathbb{S}^{d-1}$, and $U \sim \mathcal{U}(\mathbb{S}^{d-1})$ indicates that the random vector $U$ is uniformly distributed on this sphere. 
The unit ball in $\mathbb{R}^d$ is denoted $\mathbb{B}^d$, and $\mathbb{B}(\theta, R)$ is the closed ball of center $\theta$ and radius $R$. For $m \in \{1, \dots, n\}$, $\mathcal{V}_m$ denotes the set of subsets of $\{1, \dots, n\}$ of cardinality $m$.
At iteration $k$, Algorithm~\ref{alg:mbzo-sgd} draws a mini-batch $v_k$ and directions $U_{\cdot,k} = (U_{i,k})_{i \in v_k}$. For stochastic processes, $\mathcal{F}_k := \sigma(v_1, U_{\cdot,1}, \dots, v_{k-1}, U_{\cdot,k-1})$ is the filtration generated by the iterates,
and $\mathbb{E}_k[\cdot] := \mathbb{E}[\cdot \mid \mathcal{F}_k]$ denotes the conditional expectation for any $k \ge 1$. The iterate $\theta_k$ is $\mathcal{F}_k$-measurable for all $k$, and $(v_k, U_{\cdot,k})$ is independent of $\mathcal{F}_k$.
A differentiable function $F : \mathbb{R}^d \to \mathbb{R}$ is $L$-\textit{smooth} if its gradient is $L$-Lipschitz continuous, \emph{i.e.}, for all $\theta, \theta' \in \mathbb{R}^d, \|\nabla F(\theta) - \nabla F(\theta')\| \leq L \|\theta - \theta'\|.$ Throughout, increasing and decreasing are meant in the strict sense.

\subsection{The Zeroth-Order Estimator}
\label{subsec:zo_estimator}

In the derivative-free setting, the true gradient $\nabla F(\theta)$ is inaccessible. Instead, we rely on a randomized estimator constructed from finite differences. Following~\cite{flaxman2004onlineconvexoptimizationbandit}, we sample directions uniformly from the unit sphere. 

Let $(\mu_k)_{k \ge 1}$ be a sequence of positive smoothing parameters, and let $U_{i,k} \sim \mathcal{U}(\mathbb{S}^{d-1})$ be a random direction. The central-difference zeroth-order gradient estimator for a function $f_i$ evaluated at $\theta_k$ is defined as:
\begin{equation}
    \label{eq:zo_estimator}
    g_i^{\mu_k}(\theta_k) = \frac{d}{2\mu_k}\left[ f_i(\theta_k + \mu_k U_{i,k}) - f_i(\theta_k - \mu_k U_{i,k}) \right]U_{i,k}.
\end{equation}

Taking the expectation over the random direction $U_{i,k}$, this estimator yields the exact gradient of the ball-smoothed surrogate $f_i^{\mu_k}(\theta) = \mathbb{E}_{W \sim \mathcal{U}(\mathbb{B}^d)}[f_i(\theta + \mu_k W)]$ (Lemma~\ref{lem:1}); its bias therefore satisfies $\|\nabla f_i^{\mu_k} - \nabla f_i\| \le L_i \mu_k$ under $L_i$-smoothness (Lemma~\ref{lem:2}), and becomes $\mathcal{O}(\mu_k^2)$ only if $\nabla^2 f_i$ is Lipschitz. The forward-difference estimator has exactly the same expectation; the benefit of the symmetric construction lies in its per-sample error: the even-order Taylor terms cancel, so that the estimator is exact on quadratic functions and its deviation from $d\langle \nabla f_i(\theta_k), U_{i,k}\rangle U_{i,k}$ is $\mathcal{O}(d\mu_k^2)$ under a Lipschitz Hessian (versus $\mathcal{O}(d\mu_k)$ for forward differences); see~\cite{Nesterov2017} for the analogous result with Gaussian directions. For a sufficiently small smoothing parameter $\mu_k$, it is thus a nearly unbiased estimator of $\nabla f_i$.

The choice of the smoothing parameter $\mu_k$ dictates the nature of our guarantees: we obtain exact convergence of the objective values to the optimal value with a summable sequence $(\mu_k)_{k\ge 1}$ ($\mu \in \ell^1(\mathbb{N})$) in the convex case, and with a geometrically decaying one in the strongly convex (to $\theta^\star$) and PL cases (of the objectives). With a constant smoothing parameter $\mu > 0$, we guarantee fast convergence to a tight, user-controllable neighborhood of the optimum, which is better suited to practical implementations, as it avoids numerical instability.

\subsection{Preliminaries}

In Empirical Risk Minimization, $f_i$ is the loss on the $i$-th of $n$ training points, and $F$ in~\eqref{eq:problem_statement} is the empirical risk. Throughout, $n \ge 2$ and $d \ge 2$.

Our analysis will rely on the following assumptions.

\begin{hypothesis}
\label{hyp:bounded}
 Let $(\theta_k)_{k\geq 1}$ be the iterates generated by Algorithm~\ref{alg:mbzo-sgd} and let $\theta^\star$ be as in Assumption~\ref{hyp:inter}. We assume there exists a bounding radius $R > 0$ such that, almost surely, $\theta_k \in \mathbb{B}(\theta^\star,R)$ for all iterations $k \ge 1$.
\end{hypothesis}

\begin{hypothesis}
\label{hyp:smooth}
    The global objective $F$ is $L$-smooth. Furthermore, each individual component $f_i$ is convex and $L_i$-smooth, and we denote the maximal individual smoothness constant by $L_{\max} := \max_{i \in \{1, \dots, n\}} L_i$. Here, $L$ and $L_i$ denote the smallest smoothness constants of $F$ and $f_i$.
\end{hypothesis}

\begin{hypothesis}[Interpolation]\label{hyp:inter}
There exists $\theta^\star \in \mathbb{R}^d$ such that, for all $i \in \{1,\dots,n\}$, (a)~$\nabla f_i(\theta^\star) = 0$, and, in the non-convex PL setting, (b)~$f_i(\theta^\star) = \inf_{\theta} f_i(\theta) > -\infty$.
\end{hypothesis}
When the components are convex, (a) implies (b).

We do not assume that $F$ has a unique minimizer, which would exclude overparameterized convex problems: in the convex and PL cases, $\theta^\star$ denotes any point given by Assumption~\ref{hyp:inter}, and under strong convexity, it is the unique minimizer of $F$. Under the convexity of the components (Assumption~\ref{hyp:smooth}), one always has $L \le L_{\max}\le nL$ (Appendix~\ref{A}). In the PL setting, where the components need not be convex, the inequality $L_{\max} \le nL$ may fail: for $n = 2$, $d = 1$ and $M > 0$, the components $f_1(\theta) = M(1 - \cos\theta)$ and $f_2(\theta) = M(\cos\theta - 1 + \theta^2/2)$ are nonnegative and minimized at $\theta^\star = 0$, and $F(\theta) = M\theta^2/4$ satisfies the PL condition with $L = M/2$, while $L_1 = M$ and $L_2 = 2M$, so that $L_{\max} = 2M > nL$.

The leading terms of our bounds do not depend on $L_{\max}$ itself, which only enters the residual terms in $\mu^2$, but on the following finer constant, which compares the average squared norm of the component gradients with the suboptimality.

\begin{definition}[Expected Smoothness under Interpolation]
\label{def:Les}
Let $\theta^\star$ be as in Assumption~\ref{hyp:inter}. We denote by $\Les$ the smallest constant $C \ge L$ such that
\begin{equation}
\label{eq:es}
    \frac1n\sum_{i=1}^n \|\nabla f_i(\theta)\|^2 \le 2C\left(F(\theta) - F(\theta^\star)\right) \qquad \text{for all } \theta \in \mathbb{R}^d.
\end{equation}
\end{definition}

Inequality~\eqref{eq:es} is the expected smoothness condition of~\cite{gower2019sgd} for uniform single-sample sampling, written under interpolation, where $\nabla f_i(\theta^\star) = 0$.

When each $f_i$ is $L_i$-smooth and $F$ is $L$-smooth, $\Les$ is well defined and $L \le \Les \le L_{\max}$. In particular, $\Les \le nL$ under Assumption~\ref{hyp:smooth} (Lemma~\ref{lem:Les} in Appendix~\ref{A}). Our proofs only use~\eqref{eq:es} and the inequalities $L \le \Les \le nL$, so that all our results remain valid when $\Les$ is replaced by any constant in $[\Les, nL]$, for instance by $L_{\max}$ in the convex case; this is useful when $\Les$ is not known. In the PL setting, this inequality may fail: we assume it where it is needed, and treat the case $\Les > nL$ in Proposition~\ref{prop:negative_B}.

\section{Theoretical Convergence Analysis}
\label{convergence}

\subsection{ZO-SGD Algorithm}
\label{sec3}

Throughout our analysis, the variance of the mini-batch estimator will depend on the problem's smoothness parameters and the batch size $m$. For clarity, we define the following structural constants for any $m \in \{1, \dots, n\}$:
\begin{equation}
    \label{eq:constants}
    c_1(m) = \frac{\Les(n-m) + Ln(m-1)}{m(n-1)}, \quad c_2(m) = \frac{\Les L(n-m) + L^2n(m-1)}{m(n-1)}.
\end{equation}

We also define $\mathcal{L}$ and $\tilde{c}_2$ by 

\begin{equation}\label{eq:const2}
    \mathcal L(m) = c_1(m) + \frac{(1+\beta)(d-1)\Les}{m}, \qquad \tilde c_2(m) = c_2(m) + (1 +\frac 1\beta)\frac{d^2L_{\max}^2}{4m}
\end{equation}
where $\beta >0$ is a free parameter of the analysis: it comes from Young's inequality and trades the leading constant $D$ below against the residual terms in $\mu^2$, so that $D$ can be taken arbitrarily close to $d$ at the price of a smaller smoothing parameter. We can rewrite $\mathcal L$ as $\mathcal L(m) = B + \frac{D\Les - B}{m}$, where $ B = \frac{nL-\Les}{n-1}$ and $D =1+(1+\beta)(d-1)$. Since $L \le \Les \le L_{\max}$ (Lemma~\ref{lem:Les}), the constants $c_1(m)$, $c_2(m)$, $\mathcal L(m)$ and $\tilde c_2(m)$ are never larger than the corresponding constants with $L_{\max}$ in place of $\Les$. Moreover, $c_1(m)$ is the expected-smoothness constant of mini-batches of size $m$ (Lemma~\ref{lem:4} in Appendix~\ref{proof}): it interpolates between $c_1(1) = \Les$ and $c_1(n) = L$.

In this section, we establish the convergence rate of the zeroth-order algorithm in the interpolation setting.

\paragraph{Notation.} Let $v \subset \{1, \dots, n\}$ be a mini-batch of size $m \in \{1,\dots,n\}$. We define the mini-batch objective as $f_v = \frac{1}{m} \sum_{i \in v} f_i$, noting that the full objective is recovered when $m=n$, \emph{i.e.}, $F \equiv f_{\{1, \dots, n\}}$. 

To construct our zeroth-order gradient estimator, we assign an independent random direction $U_i \sim \mathcal{U}(\mathbb{S}^{d-1})$ to each sample $i \in v$ in the mini-batch. The resulting biased zeroth-order estimator over the mini-batch $v$ is defined as:
\begin{equation}
\label{mini-batch-forward-estimator}
    g^\mu_v(\theta) = \frac{1}{m} \sum_{i \in v} \frac{d}{2\mu}[f_i(\theta + \mu U_i) - f_i(\theta - \mu U_i)]U_i.
\end{equation}

For the full-batch setting, we simply denote the estimator as $g^\mu(\theta) \equiv g^\mu_{\{1, \dots, n\}}(\theta)$. The pseudo-code is provided below.

\begin{algorithm}[ht]
\caption{Mini-batch Zeroth-Order SGD (ZO-SGD)}
\label{alg:mbzo-sgd}
\begin{algorithmic}[1]
\STATE \textbf{Input:} Initial parameters $\theta_1 \in \mathbb{R}^d$, step size $\gamma > 0$, smoothing parameter schedule $(\mu_k)_{k\geq 1}$, batch size $m$.
\FOR{$k = 1, 2, \dots$ until convergence}
    \STATE Draw a mini-batch $v_k \subset \{1, \dots, n\}$ of size $m$ uniformly at random.
    \STATE For each $i \in v_k$, independently sample a random direction $U_{i,k} \sim \mathcal{U}(\mathbb{S}^{d-1})$.
    \STATE Construct the mini-batch zeroth-order estimator:
    \[
        g^{\mu_k}_{v_k}(\theta_k) = \frac{1}{m} \sum_{i \in v_k} \frac{d}{2\mu_k} \left[ f_i(\theta_k + \mu_k U_{i,k}) - f_i(\theta_k - \mu_k U_{i,k}) \right] U_{i,k}
    \]
    \STATE Update the parameters:
    \[
        \theta_{k+1} = \theta_k - \gamma g^{\mu_k}_{v_k}(\theta_k)
    \]
\ENDFOR
\end{algorithmic}
\end{algorithm}

\subsection{Convex Functions}
\label{cvx_function}
We now state our first theorem. The corollaries that follow make explicit how the rate depends on the model parameters, in particular the dimension $d$.

\begin{theorem}[Convergence of Mini-batch ZO-SGD for Convex Functions]
\label{th1}
Let $F : \mathbb{R}^d \to \mathbb{R}$ be a convex function. Fix a mini-batch size $m \in \{1,\dots,n\}$, choose $\beta >0$ and choose a step size
\begin{equation*}
    \gamma \in \left(0, \frac{1}{\mathcal L(m)} \right).
\end{equation*}

Under Assumptions~\ref{hyp:bounded} to \ref{hyp:inter}, consider the smoothing parameter sequence $(\mu_k)_{k \ge 1} \in \ell ^1(\mathbb{N})$.
Then the iterates $(\theta_k)_{k\geq 1} \in \mathbb{B}(\theta^\star,R)^\mathbb{N}$ generated by Algorithm~\ref{alg:mbzo-sgd} satisfy, for all $k\ge1$,

\[
    \mathbb{E}[F(\hat{\theta}_k) - F(\theta^\star)] \leq \frac{ \mathbb{E} \left[\left\|\theta_{1} - \theta^\star\right\|^2\right]}{2\gamma (1 - \gamma \mathcal L(m) )k} + \frac{\gamma \tilde c_2(m)\|\mu\|_2^2 }{2(1 -  \gamma \mathcal L(m)) k}+ \frac{LR\|\mu\|_1}{(1 - \gamma \mathcal L(m))k }.
\]
where $ \displaystyle\hat{\theta}_k = \frac{1}{k}\sum_{s = 1}^{k} \theta_s$.

\end{theorem}

\paragraph{Proof sketch.} The proof adapts a standard descent lemma to the zeroth-order setting. The key technical step is to combine the standard bound on the zeroth-order estimator's second moment (Lemma \ref{lem:5} in Appendix~\ref{proof}) with the exact interpolation assumption. This allows us to bound the true gradient norms, and thus the variance of the mini-batch estimator, directly by the suboptimality $F(\theta_k) - F(\theta^\star)$, bypassing the irreducible noise typical of stochastic methods. The remaining zeroth-order smoothing bias is controlled via the bounded domain assumption, and the final rate follows from a standard telescoping sum.

We seek to choose $\gamma$ to achieve the fastest decay. The step size $\gamma = \frac{1}{2\mathcal L(m)}$ maximizes $\gamma(1 - \gamma\mathcal L(m))$, and therefore minimizes the leading term of this bound; it satisfies the condition of Theorem~\ref{th1}.

Note that a constant step size suffices. Without interpolation, a decreasing step size is needed to converge to the optimum.

These facts allow us to state the following corollary:
\begin{corollary}[Optimal Step Size for Convex Functions]
\label{cor_1}
    Under the same assumptions as Theorem \ref{th1}, if we set the step size to:
    \begin{equation*}
        \gamma = \frac{1}{2\mathcal L(m)}
    \end{equation*}
    Then the iterates of Algorithm~\ref{alg:mbzo-sgd} satisfy for any $k \geq 1$:
    \begin{equation*}
        \mathbb{E}[F( \hat{\theta}_{k} )-F(\theta^\star) ] \leq \frac{1}{k} \left[ 2\mathcal L(m)R^2 + \frac{ \tilde c_2(m)}{2\mathcal L(m) } \|\mu\|_2^2 + 2L R \|\mu\|_1 \right].
    \end{equation*}
\end{corollary}

This corollary highlights an important fact: under the interpolation regime, the convergence rate of an SGD-like algorithm improves compared to the standard setting. Furthermore, it matches the rate of a variance-reduced algorithm, reinforcing the fact that the interpolation regime provides a variance reduction ``for free''.

\subsection{Strongly Convex Functions}
\label{str_cvx_function}

Consider the same finite-sum problem, but assume that the objective $F$ is $\alpha$-strongly convex. Under this setting, we analyze the behavior of Algorithm~\ref{alg:mbzo-sgd}. We establish a linear convergence rate to a neighborhood of the optimum, demonstrating the theoretical stability of the method with a constant smoothing parameter. Notably, the smoothing bias is absorbed through Young's inequality, so that the bounded domain assumption (Assumption~\ref{hyp:bounded}) is not needed in this setting.

\begin{theorem}[Linear Convergence of Mini-batch ZO-SGD]
\label{thm:linear_conv}

Let $F\colon\mathbb{R}^d\to\mathbb{R}$ be an \(\alpha\)\textup{-}strongly convex function. Fix a mini-batch size $m \in \{1,\dots,n\}$, choose $\beta >0$ and choose a constant step size
\[
  \gamma \in \left(0,\frac{1}{\mathcal L(m)}\right].
\]

Under Assumptions~\ref{hyp:smooth} and~\ref{hyp:inter}, the iterates $(\theta_k)_{k\geq 1} \in ({\mathbb R ^d} )^\mathbb{N}$ generated by Algorithm~\ref{alg:mbzo-sgd} satisfy the following.

With the smoothing schedule $\mu_k = \mu_0(1-\alpha\gamma)^k$, there exists a finite constant $\ell \ge 0$, independent of $k$, such that the normalized sequence satisfies $(1-\alpha\gamma)^{-k}\,\mathbb{E}\left[\|\theta_k-\theta^\star\|^2\right] \le \ell$, so that
\begin{equation*}
    \mathbb{E}\left[\left\|\theta_{k+1}-\theta^\star\right\|^2\right] \le \ell\,(1-\alpha\gamma)^k \qquad \text{for all } k \ge 1;
\end{equation*}
an explicit value of $\ell$ is given in Corollary~\ref{cor_3}.

With a constant smoothing parameter $\mu > 0$, for all $k \ge 1$, 
\begin{equation*}
  \mathbb{E}\left[\left\|\theta_{k+1}-\theta^\star\right\|^2\right]
  \le \left(1 - \frac{\alpha \gamma}{2}\right)^k \mathbb{E}\left[\left\|\theta_1-\theta^\star\right\|^2\right] + \frac{4L^2}{\alpha^2}\mu^2 + \frac{2 \tilde c_2(m)}{\alpha} \gamma\mu^2.
\end{equation*}
\end{theorem}

\paragraph{Proof sketch.} The proof exploits the strong convexity of $F$ to establish a linear contraction rate. The main technical challenge consists of bounding the zeroth-order smoothing bias, which scales with the unbounded distance to the optimum $\|\theta_k - \theta^\star\|$. Rather than relying on a bounded domain assumption, we employ Young's inequality to absorb a fraction of this distance into the contraction factor (yielding a modified rate $1 - \frac{\alpha \gamma}{2}$), while isolating the remainder into a stationary residual variance. The result then follows from standard geometric series bounds.

From this result, we clearly establish a geometric convergence rate for Algorithm~\ref{alg:mbzo-sgd} to a neighborhood of the optimum. Comparing this to SGD with a first-order oracle, we observe that our method is slower. This slowdown is precisely due to a factor $d$ scaling the effective condition number, which is a standard bottleneck in zeroth-order gradient estimation~\cite{Nesterov2017,duchi2014optimalrateszeroorderconvex}.

To achieve the fastest convergence rate, we can specify the optimal step size $\gamma$ that maximizes the exponential decay from Theorem~\ref{thm:linear_conv}.

\begin{corollary}[Optimal Step Size with Constant Smoothing]
\label{cor_2}
    Under the same assumptions and notation as Theorem~\ref{thm:linear_conv}, with a constant smoothing parameter $\mu > 0$, the step size that yields the optimal contraction rate is:
    \[
        \gamma = \frac{1}{\mathcal L(m)}.
    \]
    By injecting this optimal step size into the upper bound, the iterates satisfy:
    \[
        \mathbb{E}\left[\left\| \theta_{k+1} - \theta^\star\right\|^2\right] \le \left(1 - \frac{\alpha}{2\mathcal L(m)}\right)^k \mathbb{E}\left[\left\| \theta_1 - \theta^\star\right\|^2\right] + \frac{4L^2}{\alpha^2}\mu^2 + \frac{2\tilde c_2(m)}{\alpha \mathcal L(m)} \mu^2.
    \]
\end{corollary}

This corollary highlights that, with a constant smoothing parameter, we can control the distance to the optimum up to a neighborhood of $\mathcal O(\mu^2)$.

\begin{corollary}[Exact Linear Convergence with Decaying Smoothing]
\label{cor_3}
Under the same assumptions and notation as Theorem~\ref{thm:linear_conv}, with a smoothing parameter defined by an exponentially decaying schedule $\mu_k =\mu_0 \rho^k$ (where $\rho = 1-\alpha\gamma$) for all $ k \ge 1$, we have the following results:

\begin{enumerate}
    \item The optimal step size is given by $\gamma = \frac{1}{ \mathcal{L}(m)}$;
    \item The normalized sequence $u_k \defeq \rho^{-k} \mathbb{E}\left[\|\theta_k - \theta^\star\|^2\right]$ is uniformly bounded above by a finite constant $\ell \in \mathbb R_+$, where $\ell$ satisfies:
    \begin{equation*}
        \ell \le \frac{4C_m^2 L^2\mu_0^2}{\alpha^2} + 2\rho^{-1}\mathbb E\left[\left\|\theta_1-\theta^\star\right\|^2\right] + \frac{2 \tilde c_2(m)\mu_0^2}{\alpha\mathcal L(m)},
    \end{equation*}
    where $\rho = 1 - \frac{\alpha}{\mathcal L(m)} \in (0, 1)$ and $C_m \defeq 1 + \left(1 - \frac{\alpha}{\mathcal L(m)}\right)^{-1/2}$; if $\kappa = \frac{L}{\alpha} > 1$, then $C_m \le 1 + \sqrt{\frac{\kappa}{\kappa - 1}}$;
    \item The distance to the optimum decays exactly to zero at a linear rate:
    \begin{equation*}
        \mathbb E \left[\left\|\theta_k - \theta^\star\right\|^2\right] \le \left( \frac{4C_m^2 L^2\mu_0^2}{\alpha^2} + \frac{2}{1 - \frac{\alpha}{\mathcal L(m)}}\mathbb E\left[\left\|\theta_1-\theta^\star\right\|^2\right] + \frac{2\tilde c_2(m) \mu_0^2}{\alpha \mathcal L(m)} \right) \left(1 - \frac{\alpha}{\mathcal L(m)}\right)^k.
    \end{equation*}
\end{enumerate}

\end{corollary}

This corollary clearly highlights that with an appropriate smoothing parameter schedule, we can reach the global optimum in a linear convergence time without any residual.

\subsection{Linear Convergence under the Polyak--\L{}ojasiewicz (PL) Condition for Non-Convex Objectives}
\label{sec:pl_conv}
In this section, we drop the convexity assumption: neither the global objective $F$ nor the individual losses $f_i$ are assumed to be convex. This is the relevant setting for neural networks, whose training loss is non-convex even in a neighborhood of its global minimizers. Non-linear activations are one reason; another is that, in the overparameterized regime, global minimizers are not isolated but form a curved manifold, which a convex function cannot have~\cite{liu2022loss,cooper2018losslandscapeoverparameterizedneural,simsek2021geometrylosslandscapeoverparameterized}. Convexity is therefore too strong an assumption. We use instead the Polyak--\L{}ojasiewicz (PL) condition~\cite{karimi2016linear}, which sufficiently wide networks satisfy on suitable regions of the parameter space, such as balls around the initialization~\cite{liu2022loss}. As for strongly convex functions, Algorithm~\ref{alg:mbzo-sgd} achieves linear convergence to the global minimum.

\begin{definition}[Polyak--\L{}ojasiewicz (PL) Condition]
    A differentiable function $F : \mathbb R^d \to \mathbb R$ with infimum $\displaystyle F(\theta^\star) =\inf_{\theta \in \mathbb R^d} F(\theta) > - \infty$ satisfies the Polyak--\L{}ojasiewicz (PL) inequality with parameter $\alpha_{\mathrm{PL}} >0$ if, for all $\theta \in \mathbb R^d$:

    \begin{equation}\label{eq:pl_condition}
        \frac12 \|\nabla F(\theta)\|^2 \ge \alpha_{\mathrm{PL}}\left(F(\theta) -F(\theta^\star)\right)
    \end{equation}
\end{definition}

Functions satisfying the PL inequality~\eqref{eq:pl_condition} need not be convex, and their set of global minimizers need not be a singleton~\cite{karimi2016linear}, making it an ideal model for overparameterized deep learning~\cite{liu2022loss}.

\begin{theorem}[Linear Convergence under the PL Condition for Non-Convex Objectives]
\label{thm:pl_convergence}
Under the smoothness conditions of Assumption~\ref{hyp:smooth} (\textbf{without requiring convexity of $F$ or of any component $f_i$}) and Assumption~\ref{hyp:inter} with $F(\theta^\star) = \inf_{\theta \in \mathbb R^d}F(\theta) >-\infty$, assume that the global objective $F$ satisfies the PL condition~\eqref{eq:pl_condition} with parameter $\alpha_{\mathrm{PL}} > 0$.

Fix a mini-batch size $m \in \{1, \dots, n\}$, choose $\beta > 0$, and consider a step size:
\begin{equation}
    \gamma \le \frac{\alpha_{\mathrm{PL}}}{2 L \mathcal{L}(m)},
\end{equation}
where $\mathcal{L}(m)$ and $\tilde{c}_2(m)$ are defined in~\eqref{eq:const2}. 
Then, the iterates $(\theta_k)_{k \ge 1}$ generated by Mini-batch ZO-SGD (Algorithm~\ref{alg:mbzo-sgd}) satisfy, for all $k \ge 1$:

\begin{enumerate}
    \item With a constant smoothing parameter ($\mu_k = \mu > 0$):
    \begin{equation}
        \mathbb{E}[F(\theta_{k+1}) - F(\theta^\star)] \le \left(1 - \frac{\gamma \alpha_{\mathrm{PL}}}{2}\right)^k\mathbb E\left[F(\theta_1) - F(\theta^\star)\right] + \mu^2 \left( \frac{L^2}{\alpha_{\mathrm{PL}}} + \frac{\gamma L \tilde{c}_2(m)}{\alpha_{\mathrm{PL}}} \right).
    \end{equation}
    
    \item With an exponentially decaying smoothing schedule ($\mu_k = \mu_0 (1 - \gamma \alpha_{\mathrm{PL}})^{k/2}$):
    The suboptimality decays exactly to zero at a linear rate with the explicit non-asymptotic bound:
    \begin{equation}
        \mathbb{E}[F(\theta_{k+1}) - F(\theta^\star)] \le \left( \mathbb E\left[F(\theta_1) - F(\theta^\star)\right] + \mu_0^2 \left( \frac{L^2}{\alpha_{\mathrm{PL}}} + \frac{\gamma L \tilde{c}_2(m)}{\alpha_{\mathrm{PL}}} \right) \right) \left(1 - \frac{\gamma \alpha_{\mathrm{PL}}}{2}\right)^k.
    \end{equation}
    More generally, for any geometric schedule $\mu_k = \mu_0 \rho_0^{k/2}$ with decay parameter $\rho_0 < 1 - \frac{\gamma \alpha_{\mathrm{PL}}}{2}$, the iterates satisfy the explicit non-asymptotic bound:
    \begin{equation}
        \mathbb{E}[F(\theta_{k+1}) - F(\theta^\star)] \le \left( \mathbb E\left[F(\theta_1) - F(\theta^\star)\right] + \frac{\mu_0^2 \rho_0 \gamma L (L + \gamma \tilde{c}_2(m))}{2\left(1 - \frac{\gamma \alpha_{\mathrm{PL}}}{2} - \rho_0\right)} \right) \left(1 - \frac{\gamma \alpha_{\mathrm{PL}}}{2}\right)^k.
    \end{equation}
\end{enumerate}
\end{theorem}

\begin{corollary}[Optimal Contraction Rate under the PL Condition]
\label{cor:pl_optimal_step}
Under the same assumptions and notation as Theorem~\ref{thm:pl_convergence}, the step size that yields the optimal contraction rate is:
\begin{equation*}
    \gamma = \frac{\alpha_{\mathrm{PL}}}{2L\mathcal{L}(m)}.
\end{equation*}
By substituting this optimal step size into the upper bounds of Theorem~\ref{thm:pl_convergence}, the iterates satisfy:
\begin{enumerate}
    \item With a constant smoothing parameter ($\mu_k = \mu > 0$):
    \begin{equation}
        \mathbb{E}[F(\theta_{k+1}) - F(\theta^\star)] \le \left(1 - \frac{\alpha_{\mathrm{PL}}^2}{4L\mathcal{L}(m)}\right)^k \mathbb E\left[F(\theta_1) - F(\theta^\star)\right]+ \mu^2 \left( \frac{L^2}{\alpha_{\mathrm{PL}}} + \frac{\tilde{c}_2(m)}{2\mathcal{L}(m)} \right).
    \end{equation}
    \item With an exponentially decaying smoothing schedule ($\mu_k = \mu_0 (1 - \frac{\alpha_{\mathrm{PL}}^2}{2L\mathcal{L}(m)})^{k/2}$):
    \begin{equation}
        \mathbb{E}[F(\theta_{k+1}) - F(\theta^\star)] \le \left( \mathbb E\left[F(\theta_1) - F(\theta^\star)\right] + \mu_0^2 \left( \frac{L^2}{\alpha_{\mathrm{PL}}} + \frac{\tilde{c}_2(m)}{2\mathcal{L}(m)} \right) \right) \left(1 - \frac{\alpha_{\mathrm{PL}}^2}{4L\mathcal{L}(m)}\right)^k.
    \end{equation}
\end{enumerate}
\end{corollary}

\begin{remark}[Theoretical Exactness vs. Practical Numerical Limits]
\label{rem:numerical_limits}
While Corollary~\ref{cor_3} guarantees exact linear convergence to $\theta^\star$ using a decaying schedule $\mu_k \propto \rho^k$, this strategy is theoretical. In practice, an exponentially decaying $\mu_k$ can fall below machine precision (e.g., Float32 on GPUs). When $\mu_k$ becomes too small, the finite-difference evaluation $F(\theta + \mu U) - F(\theta - \mu U)$ suffers from numerical instability due to loss of precision. Therefore, maintaining a positive, constant $\mu > 0$ (as analyzed in Corollary~\ref{cor_2}) remains practically mandatory to ensure numerical stability, accepting convergence to a tight, user-controllable neighborhood in exchange for reliable optimization.
\end{remark}

\section{Query Complexity and Optimal Batch Size}
\label{query-complexity}

To evaluate the overall computational efficiency of zeroth-order optimization, we measure complexity in terms of the total Number of Function Evaluations (NFE). In our framework, using the two-point central-difference estimator~\eqref{eq:zo_estimator}, each iteration evaluates each of the $m$ sampled components at two perturbed points, requiring $2m$ function evaluations per iteration. Therefore, to achieve a target precision $\varepsilon > 0$ in $k_m$ iterations, the total query complexity is given by:
\begin{equation}
\label{eq:nfe_definition}
    \mathrm{NFE}(m, \varepsilon) \defeq 2m \times k_m.
\end{equation}

From our convergence guarantees established in Section~\ref{convergence}, driving the suboptimality below $\varepsilon$ directly yields the non-asymptotic query complexity across all three optimization landscapes:
\begin{align}
    \mathrm{NFE}_{\mathrm{cvx}}(m, \varepsilon) &= \frac{2m}{\varepsilon} \left[ 2\mathcal{L}(m) R^2 + \frac{\tilde{c}_2(m)}{2\mathcal{L}(m)}\|\mu\|_2^2 + 2L R \|\mu\|_1 \right], \label{eq:nfe_cvx_exact} \\
    \mathrm{NFE}_{\mathrm{sc}}(m, \varepsilon) &= 2 C_\varepsilon^{\mathrm{sc}} \Phi(a_{\mathrm{sc}}, m) = \frac{2m \log\left(\frac{2\mathbb{E}\|\theta_1 - \theta^\star\|^2}{\varepsilon}\right)}{-\log\left(1 - \frac{\alpha}{2\mathcal{L}(m)}\right)}, \label{eq:nfe_sc_exact} \\
    \mathrm{NFE}_{\mathrm{PL}}(m, \varepsilon) &= 2 C_\varepsilon^{\mathrm{PL}} \Phi(a_{\mathrm{PL}}, m) = \frac{2m \log\left(\frac{2\mathbb{E}[F(\theta_1) - F(\theta^\star)]}{\varepsilon}\right)}{-\log\left(1 - \frac{\alpha_{\mathrm{PL}}^2}{4L\mathcal{L}(m)}\right)}, \label{eq:nfe_pl_exact}
\end{align}
where the batch size $m$ enters only through the affine quantity:
\begin{equation}
\label{eq:affine_mLm}
    S_m \defeq m\mathcal{L}(m) = D \Les + (m - 1)B, \qquad \text{with } D = 1 + (1+\beta)(d-1) \quad \text{and} \quad B = \frac{nL - \Les}{n-1} \ge 0,
\end{equation}
$C_\varepsilon^{\mathrm{sc}} \defeq \log\left(\frac{2\mathbb{E}\left[\|\theta_1 - \theta^\star\|^2\right]}{\varepsilon}\right)$ and $C_\varepsilon^{\mathrm{PL}} \defeq \log\left(\frac{2\mathbb{E}[F(\theta_1) - F(\theta^\star)]}{\varepsilon}\right)$, and the geometric contraction across both strongly convex and PL landscapes is governed by this query function
\begin{equation}
\label{eq:phi_def}
    \Phi(a, t) = -\frac{t}{\log\left(1 - \dfrac{a}{\mathcal{L}(t)}\right)}, 
    \quad \forall (a, t) \in \left(0, \frac{L}{2}\right] \times [1, n],
\end{equation}
with effective condition number $\kappa_a \defeq \frac{L}{2a} \ge 1$, $a_{\mathrm{sc}} = \frac{\alpha}{2}$ ($\kappa_{a_{\mathrm{sc}}} = \kappa = \frac{L}{\alpha}$) and $a_{\mathrm{PL}} = \frac{\alpha_{\mathrm{PL}}^2}{4L}$ ($\kappa_{a_{\mathrm{PL}}} = \kappa_{\mathrm{PL}} \defeq \frac{2L^2}{\alpha_{\mathrm{PL}}^2}$). These expressions use the bounds of Corollaries~\ref{cor_2} and~\ref{cor:pl_optimal_step}, where $\mu$ is kept constant. In the strongly convex case, decreasing $\mu$ geometrically as in Corollary~\ref{cor_3} improves the contraction factor to $1 - \alpha/\mathcal{L}(m)$. This roughly halves $\mathrm{NFE}_{\mathrm{sc}}$, but its dependence on $m$, through $m\mathcal{L}(m)$, is unchanged. The numerical constants given below, such as $7/6$, are stated for a constant $\mu$.

The strongly convex and PL expressions assume, as in their proofs, that $\mu$ is small enough for the residual terms in $\mu^2$ to be at most $\varepsilon/2$; the value of $\mu$ does not affect the number of function evaluations. They also treat the number of iterations $k_m$ as a real number, and assume that $\varepsilon$ is smaller than twice the initial error, so that $C_\varepsilon^{\mathrm{sc}}$ and $C_\varepsilon^{\mathrm{PL}}$ are positive.

\subsection{The Single-Sample Rule across Optimization Landscapes}
\begin{theorem}[Optimal Query Complexity and the Single-Sample Rule across Landscapes]
\label{thm:query_complexity}
Let $\mathrm{NFE}(m, \varepsilon)$ denote the number of function evaluations of Algorithm~\ref{alg:mbzo-sgd} that our upper bounds (Corollaries~\ref{cor_1}, \ref{cor_2} and~\ref{cor:pl_optimal_step}) guarantee to be sufficient to reach an $\varepsilon$-accurate solution, as given in~\eqref{eq:nfe_cvx_exact}--\eqref{eq:nfe_pl_exact}. The query complexity function $m \mapsto \mathrm{NFE}(m, \varepsilon)$ satisfies the following:
\begin{enumerate}
    \item Convex Regime: Under Assumptions~\ref{hyp:bounded}-\ref{hyp:inter}, the query complexity $m \mapsto \mathrm{NFE}_{\mathrm{cvx}}(m, \varepsilon)$ is increasing on $\{1, \dots, n\}$, so that
    \begin{equation*}
        m^\star = \operatorname*{arg\,min}_{m \in \{1, \dots, n\}} \mathrm{NFE}_{\mathrm{cvx}}(m,\varepsilon) = 1.
    \end{equation*}
    \item Strongly Convex Regime: Under Assumptions~\ref{hyp:smooth} and~\ref{hyp:inter} and $\alpha$-strong convexity of $F$, let $\kappa = L/\alpha$. The query complexity~$m \mapsto \mathrm{NFE}_{\mathrm{sc}}(m, \varepsilon)$ is quasi-concave and admits no interior local minimum on $(1, n)$, so that
    \begin{equation*}
        \operatorname*{arg\,min}_{m \in \{1, \dots, n\}} \mathrm{NFE}_{\mathrm{sc}}(m,\varepsilon) \subset \{1,n\}.
    \end{equation*}
    Furthermore, the optimal mini-batch size is uniquely attained at $m^\star = 1$ for the query complexity bound whenever
    \begin{equation}
    \label{eq:m1_condition_main}
        \frac{\Les}{nL} \le 1 - \frac{n - 1}{4n\kappa}\left(1 + \frac{n}{(n - 1)(2 D \kappa - 1)}\right).
    \end{equation}
        Conversely, whenever $\frac{\Les}{nL} \ge 1 - \frac{n-1}{4n\kappa}$ (equivalently $B \le \alpha/4$), $\mathrm{NFE}_{\mathrm{sc}}(m, \varepsilon)$ is decreasing on $\{1, \dots, n\}$ and $m^\star = n$. In the remaining window, of width $\frac{1}{4\kappa(2D\kappa - 1)} = \mathcal{O}\left(\frac{1}{d\kappa^2}\right)$, one has $m^\star \in \{1, n\}$, decided by the sign of $\mathrm{NFE}_{\mathrm{sc}}(n, \varepsilon) - \mathrm{NFE}_{\mathrm{sc}}(1, \varepsilon)$.
    \item Non-Convex Polyak--\L{}ojasiewicz (PL) Regime: Under Assumptions~\ref{hyp:smooth} and~\ref{hyp:inter} (without requiring convexity of $F$ or of any component $f_i$) and the $\alpha_{\mathrm{PL}}$-PL condition, whenever $nL \ge \Les$ (so that $B \ge 0$), the query complexity~$m \mapsto \mathrm{NFE}_{\mathrm{PL}}(m,\varepsilon)$ is quasi-concave and admits no interior local minimum on $(1, n)$, so that
    \begin{equation*}
        \operatorname*{arg\,min}_{m \in \{1, \dots, n\}} \mathrm{NFE}_{\mathrm{PL}}(m, \varepsilon) \subset \{1, n\}.
    \end{equation*}
    Furthermore, the optimal mini-batch size is uniquely attained at $m^\star = 1$ for the query complexity bound whenever
    \begin{equation}
    \label{eq:m1_condition_pl}
        \frac{\Les}{nL} \le 1 - \frac{n - 1}{4n\kappa_{\mathrm{PL}}}\left(1 + \frac{n}{(n - 1)(2 D \kappa_{\mathrm{PL}} - 1)}\right).
    \end{equation}
        Conversely, whenever $\frac{\Les}{nL} \ge 1 - \frac{n-1}{4n\kappa_{\mathrm{PL}}}$ (equivalently $B \le \frac{\alpha_{\mathrm{PL}}^2}{8L}$), $\mathrm{NFE}_{\mathrm{PL}}(m, \varepsilon)$ is decreasing on $\{1, \dots, n\}$ and $m^\star = n$. In the remaining window, of width $\frac{1}{4\kappa_{\mathrm{PL}}(2D\kappa_{\mathrm{PL}} - 1)}$, one has $m^\star \in \{1, n\}$, decided by the sign of $\mathrm{NFE}_{\mathrm{PL}}(n, \varepsilon) - \mathrm{NFE}_{\mathrm{PL}}(1, \varepsilon)$.
\end{enumerate}
\end{theorem}

Since $D\kappa \ge 2$, we have $\frac{n-1}{n} + \frac{1}{2D\kappa - 1} \le \frac43$, so that~\eqref{eq:m1_condition_main} (resp.~\eqref{eq:m1_condition_pl}) holds as soon as $\frac{\Les}{nL} \le 1 - \frac{1}{3\kappa}$ (resp.~$1 - \frac{1}{3\kappa_{\mathrm{PL}}}$).

Theorem~\ref{thm:query_complexity} shows that $m = 1$ minimizes our bound in the convex case. In the strongly convex and PL cases, the minimizer is $1$ or $n$, and $m = 1$ is optimal except under strong heterogeneity of the components. We now quantify the cost of choosing the wrong one.

\begin{proposition}[Asymmetric Cost of the Batch-Size Choice]\label{prop:asymmetry-regret}
    Let $F$ be either an $\alpha$-strongly convex function (with condition number $\kappa_{\mathrm{obj}} = \kappa = L/\alpha$) or an $L$-smooth function satisfying the $\alpha_{\mathrm{PL}}$-PL condition (with $\kappa_{\mathrm{obj}} = \kappa_{\mathrm{PL}} = 2L^2/\alpha_{\mathrm{PL}}^2$ and, in this case, $\Les \le nL$).
Let $a \defeq \frac{L}{2\kobj}$ (that is, $a = a_{\mathrm{sc}} = \frac{\alpha}{2}$, resp.\ $a = a_{\mathrm{PL}} = \frac{\alpha_{\mathrm{PL}}^2}{4L}$) and let $c\defeq\frac{a}{DL} = \frac{1}{2D\kobj}.$
The following assertions hold.
\begin{enumerate}
    \item The relative query complexity of the
single-sample choice satisfies
\begin{equation}
\label{eq:finite_n_bound}
    \frac{\NFE(1,\varepsilon)}
    {\displaystyle\min_{1\le m\le n}
    \NFE(m,\varepsilon)}
    \le
    \frac{-\log(1-c)}
    {-n\log(1-c/n)}.
\end{equation}
\item This bound is sharp for every $n\ge2$.
\item The right-hand side of
\eqref{eq:finite_n_bound} admits the expansion
\begin{equation}
\label{eq:expansion}
    1+\frac{n-1}{4nD\kobj}
    +\mathcal O\left(
        \frac{1}{D^2\kobj^2}
    \right) \leq 1+ \frac{1}{4d} + \mathcal{O}\left(\frac{1}{d^2}\right),
\end{equation}
and, in any case, is at most $1 + \frac{1}{2(2D\kobj - 1)} \le 1 + \frac{1}{4d-2}$.
\end{enumerate}

On the other hand, for every instance, the cost of choosing $m = n$ instead of $m = 1$ satisfies
\begin{equation}\label{eq:regret_ratio_mn}
    \frac{\mathrm{NFE}(n,\varepsilon)}{\mathrm{NFE}(1,\varepsilon)} \ge \frac{1 + \chi}{1 + \upsilon} = 1 + \frac{\chi - \upsilon}{1 + \upsilon}, \qquad \text{where } \chi \defeq \frac{(n-1)B}{D \Les} = \frac{nL - \Les}{D \Les}, \quad \upsilon \defeq \frac{1}{2(2\kappa_{\mathrm{obj}} - 1)}.
\end{equation}
In particular, if $\chi \ge 2\upsilon$, the full batch costs at least a factor $1 + \frac{\chi}{3}$ more, which is $1 + \Omega\left(\frac{n}{d}\cdot\frac{L}{\Les}\right)$ when moreover $\Les \le \frac{nL}{2}$.
\end{proposition}

\begin{proposition}[The Single-Sample Rule when $B<0$]
\label{prop:negative_B}
Let $F$ be an $L$-smooth function and $\alpha_{\mathrm{PL}}$-PL (hence we can drop the convexity assumption). Assume that $\Les>nL$, so that
\[
    B=\frac{nL-\Les}{n-1}<0.
\]
Let $a \defeq \frac{L}{2\kobj}$ be as in Proposition~\ref{prop:asymmetry-regret}, and recall that
\[
    S_m\defeq m\mathcal L(m)
    =D\Les+(m-1)B,
    \qquad
    \Phi(a,m)
    =-\frac{m}{\log(1-am/S_m)}.
\]
Then the following statements hold:
\begin{enumerate}
    \item The function $m\mapsto\Phi(a,m)$ is
    strictly decreasing on $[1,n]$. In particular,
    the full batch $m=n$ is the unique optimal
    batch size.

    \item The single-sample choice satisfies
    \begin{equation}
    \label{eq:negative_B_single_sample}
        1<
        \frac{\Phi(a,1)}
        {\min_{m\in\{1,\dots,n\}}\Phi(a,m)}
        =
        \frac{\Phi(a,1)}{\Phi(a,n)}
        <
        \frac{D}{D-1} = 1+ \frac{1}{D} + \mathcal{O}\Big(\frac{1}{D^2}\Big).
    \end{equation}
    In particular, since $D\ge d$, its relative
    overhead is at most $\mathcal O(1/d)$.

    \item The constant $D/(D-1)$ is sharp
    uniformly over $\Les>nL$ at the level of
    the query-complexity function.
\end{enumerate}
\end{proposition}

Propositions~\ref{prop:asymmetry-regret} and~\ref{prop:negative_B} establish the \emph{Single-Sample Rule} as a robust, safe default, whose price decreases with the dimension. When $\Les \le nL$, choosing $m = 1$ when the full batch is optimal costs at most a factor $1 + \frac{1}{4d} + \mathcal{O}(1/d^2)$, and in any case at most $1 + \frac{1}{4d-2} \le \frac76$. When $\Les > nL$, the full batch is the unique optimal batch size, but $m = 1$ remains within a factor $\frac{D}{D-1} \le \frac{d}{d-1}$ of it, and this constant cannot be improved. Conversely, choosing $m = n$ when $m = 1$ is optimal can cost a factor $1 + \Omega\big(\frac{n}{d}\cdot\frac{L}{\Les}\big)$ by~\eqref{eq:regret_ratio_mn}, which grows with $n$. All these factors compare our guarantees, and not the actual numbers of function evaluations.

\begin{corollary}[Critical Batch Size]
\label{cor:critical_batch}
In the setting of Theorem~\ref{thm:query_complexity} (strongly convex or PL regime, with $\kappa_{\mathrm{obj}}$ as in Proposition~\ref{prop:asymmetry-regret}), assume $B > 0$ and let $m_{\mathrm{crit}} \defeq \frac{D \Les}{B}$ (using the convention $1/0 = +\infty$). Then, for every $m \in \{1, \dots, n\}$,
\begin{equation*}
    \left(1 - \frac{1}{3\kappa_{\mathrm{obj}}}\right)\left(1 + \frac{m-1}{m_{\mathrm{crit}}}\right)
    \le \frac{\mathrm{NFE}(m,\varepsilon)}{\mathrm{NFE}(1,\varepsilon)} \le
    1 + \frac{m-1}{m_{\mathrm{crit}}}.
\end{equation*}
In particular, $\mathrm{NFE}(m,\varepsilon) \le 2\,\mathrm{NFE}(1,\varepsilon)$ whenever $m \le 1 + m_{\mathrm{crit}}$, while, for all $m$, we have $\mathrm{NFE}(m,\varepsilon) \ge \frac23\,\frac{m-1}{m_{\mathrm{crit}}}\,\mathrm{NFE}(1,\varepsilon)$.
\end{corollary}
The critical batch size $m_{\mathrm{crit}}$ is the zeroth-order counterpart of the critical mini-batch size of first-order SGD under interpolation~\cite{ma2018powerinterpolationunderstandingeffectiveness}. The proof is deferred to Appendix~\ref{sec:opt_query_complexity_proofs}. The same critical batch size governs the convex case: by~\eqref{eq:nfe_cvx_exact} and~\eqref{eq:affine_mLm}, the leading term of $\mathrm{NFE}_{\mathrm{cvx}}(m, \varepsilon)$ is $\frac{4R^2}{\varepsilon}\left(D\Les + (m-1)B\right)$, whose ratio to its value at $m = 1$ is exactly $1 + \frac{m-1}{m_{\mathrm{crit}}}$. The remaining terms, in $\mu$, increase with $m$ and vanish as $\mu \to 0$. The critical batch size and the Single-Sample Rule are two readings of the same affine function $D\Les + (m-1)B$, and they do not compete: $m = 1$ minimizes the guaranteed number of function evaluations, up to a factor $7/6$ (Proposition~\ref{prop:asymmetry-regret}), while $m_{\mathrm{crit}}$ tells how far the batch size can be increased, for instance to evaluate the components of a mini-batch in parallel, which divides the number of iterations by about $m$, without paying for it in guaranteed function evaluations. This comparison counts the cost of an iteration as its number of function evaluations. With one direction per sampled component, the $2m$ evaluations of an iteration are made at $2m$ different parameter vectors; with a shared direction, as in MeZO, they are made at two parameter vectors and can be computed as two batched forward passes. When a batched pass is much cheaper than $m$ separate ones, this advantage must be weighed against the larger critical batch size of independent directions (Remark~\ref{rem:shared}).

\begin{remark}[Independent versus Shared Directions]
\label{rem:shared}
The estimator of MeZO~\cite{malladi2023mezo} instead uses a single direction for the whole mini-batch $v$. Written with our sampling on the sphere (MeZO samples a Gaussian direction), it reads
\begin{equation*}
    g^\mu_{v,\mathrm{sh}}(\theta) = \frac{d}{2\mu m}\sum_{i\in v}\left[f_i(\theta + \mu U) - f_i(\theta - \mu U)\right]U, \qquad U \sim \mathcal{U}(\mathbb{S}^{d-1}),
\end{equation*}
which also costs $2m$ function evaluations. By Lemma~\ref{lem:5shared} in Appendix~\ref{sec:shared}, this estimator satisfies $\mathbb{E}\left[g^\mu_{v,\mathrm{sh}}(\theta)\right] = \nabla F^\mu(\theta)$, as in Lemma~\ref{lem:1}, and the second-moment bound of Lemma~\ref{lem:5} with $\mathcal{L}(m)$ replaced by $\mathcal{L}_{\mathrm{sh}}(m) \defeq D\,c_1(m)$ and $\tilde{c}_2(m)$ by $c_2(m) + (1 + \frac1\beta)\frac{d^2L_{\max}^2}{4}$. Since our convergence proofs use the estimator only through these two properties, all our guarantees hold for $g^\mu_{v,\mathrm{sh}}$ with these constants, and
\begin{equation*}
    m\mathcal{L}_{\mathrm{sh}}(m) = D\left(\Les + (m-1)B\right) \ge D\Les + (m-1)B = m\mathcal{L}(m),
\end{equation*}
with equality for $m = 1$. Hence, for the same number of function evaluations, the leading terms of the guarantees of the shared-direction estimator coincide with ours for $m = 1$ and are never better for $m \ge 2$, and Proposition~\ref{prop:shared} in Appendix~\ref{sec:shared} shows that its critical batch size is $\Les/B = m_{\mathrm{crit}}/D$ and that $m = 1$ remains within a factor $7/6$ of its best batch size: sharing a direction prevents the averaging of the directional noise, so that batching only reduces the sampling noise of the data. This comparison concerns our guarantees under interpolation: we do not prove a lower bound for the shared-direction estimator. Without interpolation, the ranking may change: as $\mu \to 0$, the noise of the shared-direction estimator at $\theta^\star$ vanishes for the full batch, unlike that of independent directions.
\end{remark}

\subsection{Worst-Case Lower Bound for ZO-SGD under Constant Step Size}
\label{sec:inuition_zosgd_lb}

\paragraph{Motivation for a lower bound.}
The optimality of $m^\star = 1$ up to a constant established above relies on minimizing the query complexity bounds derived from our upper-bound analysis in Section~\ref{convergence}. One may ask whether the \emph{Single-Sample Rule} is only an artifact of the step size condition $\gamma \le 1/\mathcal{L}(m)$, and whether a larger step size would let larger mini-batches reach the target accuracy with fewer function evaluations. It is not: we prove a worst-case lower bound, matching our upper bound, that holds for every constant step size $\gamma > 0$.

\paragraph{Setting.}
Fix an initial point $\theta_1 \in \mathbb{R}^d$ and a radius $r > 0$. Let $\mathcal{F}_{n,d}(\alpha, L, L_{\max})$ be the class of finite-sum objectives $F(\theta) = \frac{1}{n}\sum_{i=1}^n f_i(\theta)$ on $\mathbb{R}^d$ that satisfy Assumptions~\ref{hyp:smooth} and~\ref{hyp:inter} and such that $F$ is $\alpha$-strongly convex and $L$-smooth, each $f_i$ is convex and $L_i$-smooth with $\max_{i} L_i = L_{\max}$, and the minimizer $\theta^\star$ of $F$ satisfies $\|\theta_1 - \theta^\star\| = r$. Without this last normalization, the worst-case complexity below would be infinite.

For a mini-batch size $m \in \{1, \dots, n\}$, a constant step size $\gamma > 0$ and an instance $\mathcal{I} = (f_i)_{i=1}^n \in \mathcal{F}_{n,d}(\alpha, L, L_{\max})$, let $K_\varepsilon(m, \gamma; \mathcal{I}) = \inf\{k \ge 1 : \mathbb{E}[\|\theta_k - \theta^\star\|^2] \le \varepsilon\}$, with $\inf \emptyset = +\infty$, be the first iteration of Algorithm~\ref{alg:mbzo-sgd} at which accuracy $\varepsilon$ is reached, and let
\begin{equation*}
    N_\varepsilon(m, \gamma; \mathcal{I}) \defeq m\,\left(K_\varepsilon(m, \gamma; \mathcal{I}) - 1\right)
\end{equation*}
be the corresponding number of directional oracle queries. The hard instance below is quadratic, and central differences are exact on quadratics, so the iterates do not depend on the smoothing schedule $(\mu_k)_{k \ge 1}$. The lower bound of Proposition~\ref{prop:zo-batching} therefore holds for every smoothing schedule.

We define the worst-case query complexity of mini-batch ZO-SGD with batch size $m$ as
\begin{equation}
\label{eq:worst-case_game}
    N_\varepsilon^{\mathrm{wc}}(m) \defeq \sup_{\mathcal{I} \in \mathcal{F}_{n,d}(\alpha, L, L_{\max})} \inf_{\gamma > 0} N_\varepsilon(m, \gamma; \mathcal{I}).
\end{equation}
This is a zero-sum game: an adversary picks an instance in the class, and the algorithm designer, who knows the instance, then picks the constant step size that minimizes the number of queries. A lower bound on $N_\varepsilon^{\mathrm{wc}}(m)$ thus holds even when $\gamma$ is tuned to the instance.

\paragraph{Hard instance.}
Fix $\alpha > 0$, an integer $s \in \{1, \dots, n\}$, and a stiffness constant $\Lambda \ge 4n\alpha/s$. Let $\theta^\star \in \mathbb{R}^d$. We define the quadratic components $f_i(\theta) = \frac{1}{2}(\theta - \theta^\star)^\top H_i (\theta - \theta^\star)$ by their diagonal Hessians:
\begin{equation}
\label{eq:hard_instance_def}
    H_i = \begin{cases}
        \mathrm{diag}(\alpha, \Lambda, \dots, \Lambda), & \text{for } 1 \le i \le s, \\[1ex]
        \mathrm{diag}(\alpha, 0, \dots, 0), & \text{for } s < i \le n.
    \end{cases}
\end{equation}
This instance models a finite-sum problem where all components share a slow direction along the first coordinate (curvature $\alpha$), while the remaining $(d - 1)$ coordinates form a stiff subspace where only $s$ out of $n$ samples carry high curvature $\Lambda$. The global Hessian is $H = \frac{1}{n}\sum_{i=1}^n H_i = \mathrm{diag}(\alpha, \frac{s\Lambda}{n}, \dots, \frac{s\Lambda}{n}) \succeq \alpha I_d$, so $F$ is $\alpha$-strongly convex, $L$-smooth with $L = \frac{s\Lambda}{n} \ge 4\alpha$, and $L_{\max} = \Lambda$. Exact interpolation holds since $\nabla f_i(\theta^\star) = 0$ for all $i$. Moreover, $\Les = L_{\max} = \Lambda$ on this instance (Lemma~\ref{lem:hard_es} in Appendix~\ref{proof}), so that the constant $B$ defined below coincides with the one of~\eqref{eq:affine_mLm}.

\begin{proposition}[Query Complexity Lower Bound for Mini-batch ZO-SGD]
\label{prop:zo-batching}
Let $d \ge 2$, $s \in \{1, \dots, n\}$, and $\Lambda \ge 4n\alpha/s$. On the hard instance~\eqref{eq:hard_instance_def}, define the effective stiffness parameter:
\begin{equation}
\label{eq:Dm_def}
    \underline{S}_m \defeq \frac{d+1}{2}L_{\max} + (m-1)B, \qquad \text{where } B = \frac{nL - L_{\max}}{n-1}.
\end{equation}
If the initialization satisfies $\langle \theta_1 - \theta^\star, e_1 \rangle^2 = \frac{1}{2}\|\theta_1 - \theta^\star\|^2$, then for any constant step size $\gamma > 0$, reaching accuracy $\mathbb{E}\left[\|\theta_k - \theta^\star\|^2 \right] \le \varepsilon$ with $\varepsilon < \frac{1}{2}\|\theta_1 - \theta^\star\|^2$ requires at least
\begin{equation}
\label{eq:lower_bound_directional}
    N_\varepsilon(m, \gamma; \mathcal{I}) \ge \frac{\underline{S}_m}{8\alpha} \log\left(\frac{\|\theta_1-\theta^\star\|^2}{2\varepsilon}\right) \ge \frac{(d+1)L_{\max} + (m-1)B}{16\alpha} \log\left(\frac{\|\theta_1-\theta^\star\|^2}{2\varepsilon}\right)
\end{equation}
directional oracle queries, corresponding to at least $\mathrm{NFE}(m, \varepsilon) \ge \frac{(d+1)L_{\max} + (m-1)B}{8\alpha} \log\left(\frac{\|\theta_1-\theta^\star\|^2}{2\varepsilon}\right)$ function evaluations.
\end{proposition}

The proof (Appendix~\ref{sec:lower_bound_proofs}) shows where the bound comes from. In the $(d-1)$-dimensional stiff subspace, the variance of the zeroth-order estimator contributes a term proportional to $\gamma^2 L \underline{S}_m/m$. If $\gamma > \gamma_{\mathrm{crit}} = 2m/\underline{S}_m$, this term dominates and the iterates diverge exponentially in that subspace: $\mathbb{E}[V_{k+1}] \ge \tau\mathbb{E}[V_k]$ for some $\tau > 1$. Stability therefore requires $\gamma \le \gamma_{\mathrm{crit}}$, and this constraint limits progress along the slow direction, which gives the lower bound~\eqref{eq:lower_bound_directional}.

We now confront our upper bounds from Section~\ref{convergence} with the lower bound of Proposition~\ref{prop:zo-batching} in the strongly convex and PL regimes.

\begin{corollary}[Tightness for Mini-batch ZO-SGD in the Strongly Convex Regime]
\label{cor:tightness_sc}
Let $\beta = 1$ in $\mathcal{L}(m)$ (so $D = 2d - 1$) and consider the optimal step size $\gamma = \frac{1}{\mathcal{L}(m)}$. Comparing the upper bound~\eqref{eq:nfe_sc_exact} guaranteed by Theorem~\ref{thm:query_complexity} against the lower bound of Proposition~\ref{prop:zo-batching}, with $B = \frac{nL - L_{\max}}{n-1}$ as in~\eqref{eq:Dm_def}:
\begin{multline*}
    \frac{(d+1)L_{\max}+(m-1)B}{16\alpha} \log\left(\frac{\|\theta_1-\theta^\star\|^2}{2\varepsilon}\right) \le N_\varepsilon^{\mathrm{wc}}(m) \\
    \le \frac{2\left((2d-1)L_{\max}+(m-1)B\right)}{\alpha} \log\left(\frac{2\|\theta_1-\theta^\star\|^2}{\varepsilon}\right) + m.
\end{multline*}
Since $(2d-1)L_{\max} + (m-1)B \le 2\left((d+1)L_{\max} + (m-1)B\right)$, the ratio of the two bounds is at most $32 \times 2 = 64$ as $\varepsilon \to 0$: the query complexity of Mini-batch ZO-SGD is tight up to a universal constant factor of $64$, uniformly in $m \in \{1, \dots, n\}$, $d \ge 2$ and $n$, for every $(\kappa, L_{\max}/L)$ realized by the hard instance (\emph{i.e.}, $\kappa \ge 4$ and $L_{\max}/L \in \{n/s : 1 \le s \le n\}$), for mini-batch ZO-SGD with any constant step size.
\end{corollary}

Both bounds of Corollary~\ref{cor:tightness_sc} are affine in $m$: the lower bound becomes linear in $m$ beyond $m \approx (d+1)L_{\max}/B$, and the upper bound beyond $m_{\mathrm{crit}} = (2d-1)L_{\max}/B$, its value on the hard instance, where $\Les = L_{\max}$. In the worst case, the critical batch size of constant-step ZO-SGD is therefore $\Theta(dL_{\max}/B)$, which is the order of $m_{\mathrm{crit}}$. The thresholds of the two bounds differ by a factor $\frac{2d-1}{d+1} < 2$ but, since the bounds themselves differ by a constant factor, they only determine the order of magnitude of the critical batch size. The experiments of Section~\ref{numexp} are consistent with it.

\begin{corollary}[Tightness under the Polyak--\L{}ojasiewicz (PL) Condition]
\label{cor:tightness_pl}
Let $\beta = 1$ in $\mathcal{L}(m)$ and consider the step size $\gamma = \frac{\alpha_{\mathrm{PL}}}{2L\mathcal{L}(m)}$. The hard instance~\eqref{eq:hard_instance_def} satisfies the PL condition with $\alpha_{\mathrm{PL}} = \alpha$, and for any constant step size $\gamma > 0$, reaching $\mathbb{E}[F(\theta_k) - F(\theta^\star)] \le \varepsilon$ with $\varepsilon < \frac{\alpha_{\mathrm{PL}}}{4}\|\theta_1 - \theta^\star\|^2$ on this instance requires
\begin{equation*}
    \mathrm{NFE}(m, \varepsilon) \ge \frac{(d+1)L_{\max} + (m-1)B}{8\alpha_{\mathrm{PL}}} \log\left(\frac{\alpha_{\mathrm{PL}}\|\theta_1-\theta^\star\|^2}{4\varepsilon}\right).
\end{equation*}
Comparing with the upper bound~\eqref{eq:nfe_pl_exact}, with $\bar\kappa \defeq L/\alpha_{\mathrm{PL}}$ (so that $\kappa_{\mathrm{PL}} = 2\bar\kappa^2$):
\begin{itemize}
    \item The dependence on the mini-batch size $m$ and dimension $d$ matches the lower bound within a factor of $2$ uniformly in $m \in \{1, \dots, n\}$ and $d \ge 2$;
    \item The overall query complexity matches within a factor of $128\bar\kappa$ as $\varepsilon \to 0$.
\end{itemize}
\end{corollary}
In the strongly convex case, since the upper and lower bounds coincide up to a constant, a large mini-batch cannot reduce the worst-case number of queries by more than a constant factor under interpolation. Under PL, the two bounds are a factor $\mathcal{O}(\bar\kappa)$ apart, so that $m_{\mathrm{crit}}$ describes our guarantee, and not necessarily the complexity over the whole PL class. The stable step size is limited by two terms. The first comes from the variance of the random directions: the batch divides it by $m$, which allows for a step size $m$ times larger and exactly offsets the $m$ additional queries per iteration. So we gain nothing, but we lose nothing either. The second term, $(m-1)B$, comes from the cross-component terms and does not decrease with the batch size. When it dominates, the step size plateaus around $2/B$, and the additional queries serve no purpose.

\section{Near-Interpolation}
\label{sec:noise}

Throughout this section, Assumption~\ref{hyp:smooth} holds, $F$ is $\alpha$-strongly convex with unique minimizer $\theta^\star$, and $\sigma_\star^2 \defeq \frac1n\sum_{i=1}^n \|\nabla f_i(\theta^\star)\|^2$. 

\begin{definition}[Expected Smoothness without Interpolation]
\label{def:Les_noise}
We denote by $\Les$ the smallest constant $C \ge L$ such that
\begin{equation}
\label{eq:es_noise}
    \frac1n\sum_{i=1}^n \|\nabla f_i(\theta) - \nabla f_i(\theta^\star)\|^2 \le 2C\left(F(\theta) - F(\theta^\star)\right) \qquad \text{for all } \theta \in \mathbb{R}^d.
\end{equation}
\end{definition}

\begin{theorem}\label{thm:noise_conv}
    Let $F$ be $\alpha$-strongly convex and satisfy Assumption~\ref{hyp:smooth} and let $\sigma_\star \ge 0$. Take a constant smoothing parameter $\mu > 0$, $\beta > 0$ and $\lambda > 0$ (or $\lambda = 0$ if $\sigma_\star = 0$, with the convention $\sigma_m^2/\lambda = 0$). Then the iterates $(\theta_k)_{k\ge 1}$ of~Algorithm~\ref{alg:mbzo-sgd} satisfy:

    For any step size $\gamma \in \left(0,\frac{1}{(1+\lambda)\mathcal L(m)}\right]$,
    \begin{equation}\label{eq:noise_conv}
        \mathbb{E}[\|\theta_{k+1} - \theta^\star\|^2] \le \left(1 - \frac{\alpha\gamma}{2}\right)^k\mathbb{E}[\|\theta_1 - \theta^\star\|^2] + \frac{4 L^2\mu^2}{\alpha^2} + \frac{2\gamma}{\alpha} \left((1+\lambda)\tilde c_2(m) \mu^2 + (1 +\frac{1}{\lambda})\sigma_m^2\right).
    \end{equation}

\end{theorem}

\begin{corollary}[Optimal Step Size without Interpolation]
\label{cor:noise_conv_opt}
Under the assumptions of Theorem~\ref{thm:noise_conv}, for a fixed $\lambda > 0$ (or $\lambda = 0$ if $\sigma_\star = 0$, with the convention $\sigma_m^2/\lambda = 0$), the step size that yields the optimal contraction rate in~\eqref{eq:noise_conv} is
\begin{equation*}
    \gamma = \frac{1}{(1+\lambda)\mathcal{L}(m)}.
\end{equation*}
With this step size, the iterates satisfy, for all $k \ge 1$,
\begin{equation*}
    \mathbb{E}\left[\|\theta_{k+1} - \theta^\star\|^2\right] \le \Big(1 - \frac{\alpha}{2(1+\lambda)\mathcal{L}(m)}\Big)^k \mathbb{E}\left[\|\theta_1 - \theta^\star\|^2\right] + \frac{4L^2}{\alpha^2}\mu^2 + \frac{2\tilde{c}_2(m)}{\alpha\mathcal{L}(m)}\mu^2 + \frac{2\sigma_m^2}{\lambda\,\alpha\mathcal{L}(m)}.
\end{equation*}
\end{corollary}
Now, we want to study the optimal and critical batch sizes in a \emph{near}-interpolation setting. To do so, we suppose $\sigma_\star^2>0$ to be small. We can also remark that if we have $\sigma_\star^2 = 0$, we set $\lambda=0$ and we recover the \emph{exact} interpolation, well studied in the previous part of this paper. We run Algorithm~\ref{alg:mbzo-sgd} for a fixed precision $\varepsilon >0$.

From this, we can now characterize the \emph{near}-interpolation regime, which is whenever:
\begin{equation}\label{eq:nearinter}
    \sigma_\star^2 < \frac{(n-1)B\alpha \varepsilon}{8}
\end{equation}
holds.

\begin{theorem}[Query Complexity and Optimal Batch Size without Interpolation]
\label{thm:noise_nfe}
Under the assumptions of this subsection, fix $\beta > 0$, $\varepsilon \in \left(0, 2\mathbb{E}\left[\|\theta_1 - \theta^\star\|^2\right]\right)$ and $m \in \{1, \dots, n\}$, and run Algorithm~\ref{alg:mbzo-sgd}.

For a smoothing parameter $\mu > 0$ such that $\left(\frac{4L^2}{\alpha^2} + \frac{2\tilde{c}_2(m)}{\alpha\mathcal{L}(m)}\right)\mu^2 \le \frac\varepsilon4$, 
let the step size and the Young parameter ($\lambda$) be:
\begin{equation*}
    \gamma = \frac{m}{D\Les + (m-1)B + \frac{8\sigma_\star^2\left(d-\frac{m-1}{n-1}\right)}{\alpha \varepsilon}}
    \qquad\text{and}\qquad
    \lambda = \frac{8\sigma_\star^2\left(d-\frac{m-1}{n-1}\right)}{\alpha \varepsilon \left(D\Les + (m-1)B\right)}.
\end{equation*}

Then $\mathbb{E}\left[\|\theta_{k+1} - \theta^\star\|^2\right] \le \varepsilon$ as soon as the number $2mk$ of function evaluations is at least
\begin{equation}
\label{eq:nfe_noise_exact}
    \mathrm{NFE}_\sigma(m, \varepsilon) \defeq \frac{2mC_\varepsilon^{\mathrm{sc}}}{-\log\left(1 - \frac{\alpha}{2(1+\lambda)\mathcal{L}(m)}\right)},
\end{equation}
the counterpart of~\eqref{eq:nfe_sc_exact}, in which the batch size enters through the affine function
\begin{equation}
\label{eq:noise_affine}
    m(1+\lambda)\mathcal{L}(m) = D\Les + \frac{8d\,\sigma_\star^2}{\alpha\varepsilon} + (m-1)\left(B - \frac{8\sigma_\star^2}{(n-1)\alpha\varepsilon}\right).
\end{equation}
The query complexity $m \mapsto \mathrm{NFE}_\sigma(m, \varepsilon)$ is quasi-concave and admits no interior local minimum on $(1, n)$, so that
\begin{equation*}
    \operatorname*{arg min}_{m \in \{1, \dots, n\}} \mathrm{NFE}_\sigma(m, \varepsilon) \subset \{1, n\}.
\end{equation*}
Furthermore, letting $\kappa = L/\alpha$, the optimal batch size is uniquely attained at $m^\star = 1$ whenever
\begin{equation}
\label{eq:m1_condition_noise}
    \frac{\Les + \frac{8\sigma_\star^2}{\alpha\varepsilon}}{nL} \le 1 - \frac{n-1}{4n\kappa}\left(1 + \frac{n}{(n-1)\left(\max\{d, 2\kappa\} - 1\right)}\right).
\end{equation}
Conversely, whenever $\frac{\Les + 8\sigma_\star^2/(\alpha\varepsilon)}{nL} \ge 1 - \frac{n-1}{4n\kappa}$ (equivalently $B - \frac{8\sigma_\star^2}{(n-1)\alpha\varepsilon} \le \frac\alpha4$), $\mathrm{NFE}_\sigma(\cdot, \varepsilon)$ is decreasing on $\{1, \dots, n\}$ and $m^\star = n$. In the remaining window, of width $\frac{1}{4\kappa(\max\{d, 2\kappa\} - 1)}$, one has $m^\star \in \{1, n\}$, decided by the sign of $\mathrm{NFE}_\sigma(n, \varepsilon) - \mathrm{NFE}_\sigma(1, \varepsilon)$.
\end{theorem}

\begin{corollary}[Single-Sample Rule and Critical Batch Size without Interpolation]
\label{cor:noise_batch}
In the setting of Theorem~\ref{thm:noise_nfe}, if~\eqref{eq:nearinter} holds, the critical batch size is given by $m_{\mathrm{crit}}(\sigma_\star, \varepsilon) = \frac{D\Les + \frac{8d\sigma_\star^2}{\alpha\varepsilon}}{B - \frac{8\sigma_\star^2}{(n-1)\alpha\varepsilon}} \ge m_{\mathrm{crit}}$.

Furthermore, for any $\kappa \ge 1$, $d \ge 2$ and $n \ge 2$, we have

\begin{equation*}
    \mathrm{NFE}_\sigma(1,\varepsilon) \le \frac{d}{d-1}\mathrm{NFE}_\sigma(n,\varepsilon),
\end{equation*}
which holds without assuming~\eqref{eq:nearinter}.
\end{corollary}

\section{Numerical Experiments}
\label{numexp}

We illustrate Theorem~\ref{thm:query_complexity}, Corollary~\ref{cor:critical_batch} and Remark~\ref{rem:shared} on three synthetic problems that satisfy the assumptions of the corresponding results: a least-squares problem and the hard instance~\eqref{eq:hard_instance_def}, whose constants are known exactly, and a non-convex PL objective. Implementation details are given in Appendix~\ref{sec:exp_details}.

\paragraph{Setup.} We consider $n = 5000$, $d = 10$ and $f_i(\theta) = \frac12\left(x_i^\top(\theta - \theta^\star)\right)^2$, where $x_i = r_i \zeta_i$, $\zeta_i \sim \mathcal{N}(0, I_d)$ and $\log r_i \sim \mathcal{U}([-1, 1])$. Each $f_i$ is convex and minimized at $\theta^\star$, $F$ is $\alpha$-strongly convex since $n \gg d$, and $L$, $\alpha$ and $\Les$ are computed exactly: with $H = \frac1n\sum_{i=1}^n x_ix_i^\top$ and $M = \frac1n\sum_{i=1}^n \|x_i\|^2 x_ix_i^\top$, one has $\frac1n\sum_{i=1}^n\|\nabla f_i(\theta)\|^2 = (\theta - \theta^\star)^\top M (\theta - \theta^\star)$ and $2\left(F(\theta) - F(\theta^\star)\right) = (\theta - \theta^\star)^\top H (\theta - \theta^\star)$, so that $\Les = \max\{L, \lambda_{\max}(H^{-1/2}MH^{-1/2})\}$. Here $L \approx 2.0$, $\alpha \approx 1.66$ (so that $\kappa \approx 1.21$), $\Les \approx 49.1$ and $L_{\max} = \max_i \|x_i\|^2 \approx 177.6$. We report the first NFE at which the empirical mean of $\|\theta_k - \theta^\star\|^2$ over $16$ independent runs falls below $10^{-4}\|\theta_1 - \theta^\star\|^2$. For each batch size $m$, ZO-SGD (Algorithm~\ref{alg:mbzo-sgd}) is run with the step size $\gamma = 1/\mathcal{L}(m)$ of Corollary~\ref{cor_2} (with $\beta = 1$) and $\mu = 10^{-4}$; since the central-difference estimator is exact on quadratic functions, the value of $\mu$ is immaterial.

\begin{figure}[t]
    \centering
    \includegraphics[width=0.6\textwidth]{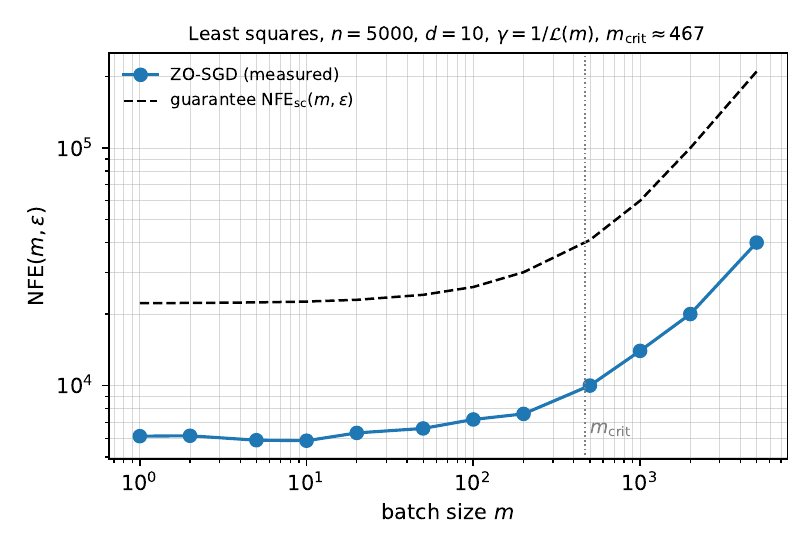}
    \caption{\textbf{Critical batch size.} ZO-SGD with step size $1/\mathcal{L}(m)$ on an interpolating least-squares problem ($n = 5000$, $d = 10$). Measured number of function evaluations to reach the target accuracy, and guaranteed value $\mathrm{NFE}_{\mathrm{sc}}(m,\varepsilon)$ of~\eqref{eq:nfe_sc_exact}; the dotted line marks $m_{\mathrm{crit}} = D \Les/B$ of Corollary~\ref{cor:critical_batch}. Empirical mean over $16$ runs.}
    \label{fig:critical_batch}
\end{figure}

\paragraph{Results.} Figure~\ref{fig:critical_batch} reports, for each batch size $m$, the measured number of function evaluations needed to reach the target accuracy, together with the guaranteed value $\mathrm{NFE}_{\mathrm{sc}}(m,\varepsilon)$ of~\eqref{eq:nfe_sc_exact}. For every batch size, the measured NFE lies below the guarantee, consistently with Corollary~\ref{cor_2}, which bounds the expected error. The guarantee is essentially flat for $m \ll m_{\mathrm{crit}} \approx 467$ and grows linearly beyond, as quantified by Corollary~\ref{cor:critical_batch}, and the measured NFE follows the same profile: it stays within $18\%$ of its value at $m = 1$ for $m \le 100$, and is multiplied by $1.6$, $2.3$ and $6.5$ at $m = 500$, $1000$ and $5000$, against $1.8$, $2.7$ and $9.4$ for the guarantee.

\begin{figure}[!t]
    \centering
    \begin{subfigure}{0.49\textwidth}
        \centering
        \includegraphics[width=\linewidth]{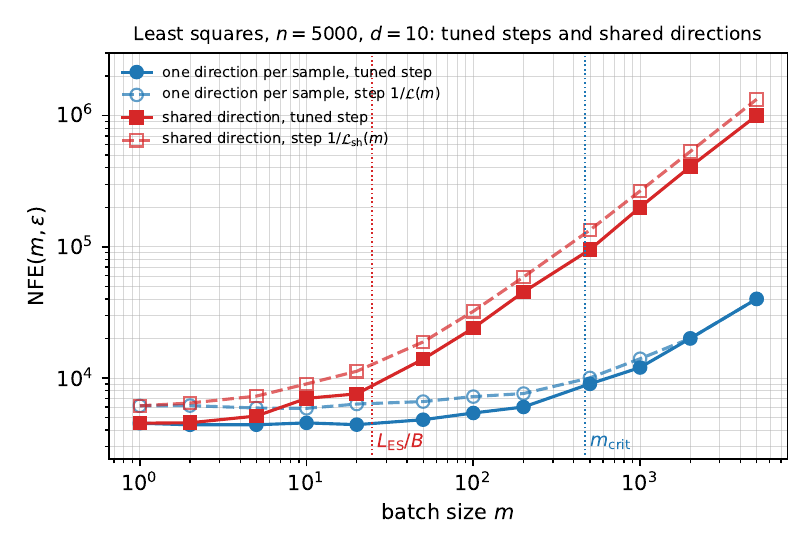}
        \caption{Least squares of Figure~\ref{fig:critical_batch}.}
        \label{fig:tuned_shared}
    \end{subfigure}\hfill
    \begin{subfigure}{0.49\textwidth}
        \centering
        \includegraphics[width=\linewidth]{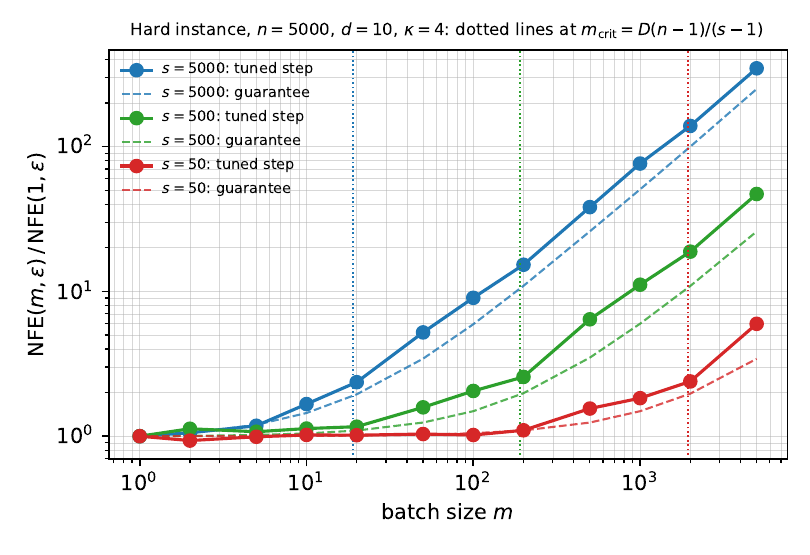}
        \caption{Hard instance~\eqref{eq:hard_instance_def}, tuned step sizes.}
        \label{fig:heterogeneity}
    \end{subfigure}
    \caption{\textbf{Tuned step sizes, shared directions and heterogeneity.} (a) NFE of ZO-SGD with one direction per sampled component (Algorithm~\ref{alg:mbzo-sgd}) and with a direction shared by the mini-batch (Remark~\ref{rem:shared}), with the step sizes of their guarantees and with tuned step sizes; the dotted lines mark $m_{\mathrm{crit}} = D\Les/B$ and $\Les/B$. (b) NFE with tuned step sizes on the hard instance with $s$ stiff components, normalized by its value at $m = 1$, and the same ratio for our guarantee; the dotted lines mark $m_{\mathrm{crit}} = D(n-1)/(s-1)$. Empirical mean over $16$ runs.}
    \label{fig:extended}
\end{figure}

\paragraph{Tuned step sizes and shared directions.} Figure~\ref{fig:tuned_shared} compares, on the same problem, Algorithm~\ref{alg:mbzo-sgd} with the shared-direction estimator of Remark~\ref{rem:shared}, each run with the step size of its guarantee, $1/\mathcal{L}(m)$ or $1/\mathcal{L}_{\mathrm{sh}}(m)$, and with a tuned step size, the best of the grid $\gamma = c_\gamma\,\gamma_{\mathrm{th}}$, $c_\gamma \in \{2^{j/2} : -2 \le j \le 8\}$, where $\gamma_{\mathrm{th}}$ is the step size of the guarantee; the best value of $c_\gamma$ always lies strictly inside this grid. Tuning reduces the NFE of Algorithm~\ref{alg:mbzo-sgd} by a factor at most $1.44$ and does not move its critical batch size: the tuned NFE stays within $7\%$ of its value at $m = 1$ for $m \le 50$, doubles at $m = 500 \approx m_{\mathrm{crit}}$, and grows linearly beyond. The two estimators coincide for $m = 1$, but, with a shared direction, the tuned NFE is already multiplied by $1.55$ at $m = 10$ and by $3.1$ at $m = 50$, in line with the critical batch size $\Les/B \approx 24.6$ of Remark~\ref{rem:shared}; at $m = 5000$, it is $25$ times larger than with one direction per component.

\paragraph{Heterogeneity.} To vary the critical batch size, we run ZO-SGD with tuned step sizes on the hard instance~\eqref{eq:hard_instance_def} with $n = 5000$, $d = 10$, $\alpha = 1$, $L = 4$ and $s \in \{5000, 500, 50\}$ stiff components, that is, $\Lambda = nL/s$, from the initialization of Proposition~\ref{prop:zo-batching}. Then $\Les = L_{\max} = \Lambda$ and, with $\beta = 1$ ($D = 19$) as above, $m_{\mathrm{crit}} = D(n-1)/(s-1) \approx 19$, $190$ and $1938$: for $s = n$, all components coincide and $m_{\mathrm{crit}} = D$, and the fewer the stiff components, the more heterogeneous the problem and the larger the critical batch size. Figure~\ref{fig:heterogeneity} is consistent with this prediction, up to a factor of about $2$: the first tested batch size at which the tuned NFE doubles is $20$, $100$ and $2000$, respectively. On all these runs, the tuned NFE lies between the lower bound of Proposition~\ref{prop:zo-batching} and our guarantee, consistently with these two results, which concern the expected error.

\begin{figure}[!t]
    \centering
    \includegraphics[width=0.6\textwidth]{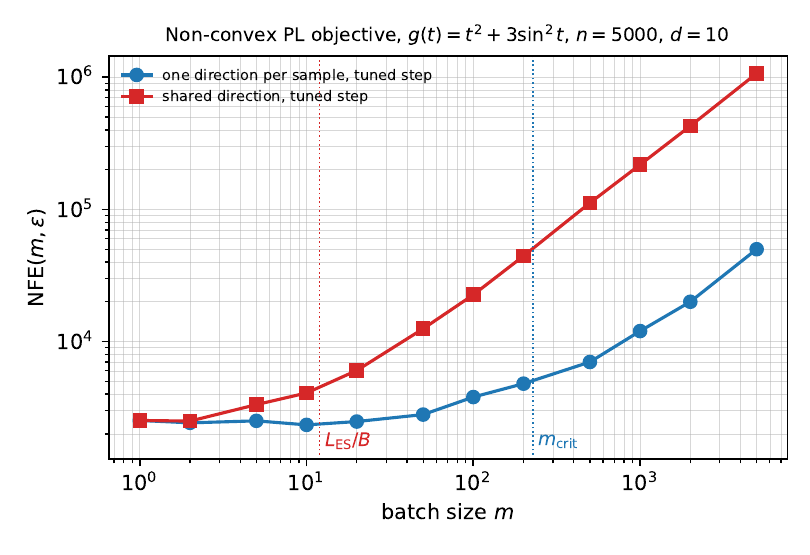}
    \caption{\textbf{Non-convex PL objective.} NFE of ZO-SGD with tuned step sizes, with one direction per sampled component and with a direction shared by the mini-batch, on $f_i(\theta) = \phi\left(x_i^\top(\theta - \theta^\star)\right)$, $\phi(t) = t^2 + 3\sin^2 t$ ($n = 5000$, $d = 10$); the dotted lines mark $m_{\mathrm{crit}} = D\Les/B$ and $\Les/B$. Empirical mean over $16$ runs.}
    \label{fig:pl}
\end{figure}

\paragraph{Non-convex PL objective.} We finally consider $f_i(\theta) = \phi\left(x_i^\top(\theta - \theta^\star)\right)$ with $\phi(t) = t^2 + 3\sin^2 t$, the non-convex PL function of~\cite{karimi2016linear}, $n = 5000$, $d = 10$ and $x_i \sim \mathcal{N}(0, I_d)$. Each $f_i$ is non-convex and minimized at $\theta^\star$, and so is $F$, whose Hessian has eigenvalues as low as $-0.83$ on random points. Since $\phi'' \in [-4, 8]$ and $\phi''(0) = 8$, $F$ is $L$-smooth with $L = 8\lambda_{\max}(H) \approx 8.47$, where $H = \frac1n\sum_{i=1}^n x_ix_i^\top$. It satisfies the PL condition with $\alpha_{\mathrm{PL}} \ge \frac{c_\phi^2}{2}\lambda_{\min}(H) \approx 0.115$, where $c_\phi = \inf_{t \ne 0}\frac{t\phi'(t)}{\phi(t)} \approx 0.496$: indeed, $\langle \nabla F(\theta), \theta - \theta^\star\rangle \ge c_\phi\left(F(\theta) - F(\theta^\star)\right)$ and, since $\phi(t) \ge t^2$, $F(\theta) - F(\theta^\star) \ge \lambda_{\min}(H)\|\theta - \theta^\star\|^2$, so that the Cauchy--Schwarz inequality gives $\|\nabla F(\theta)\|^2 \ge c_\phi^2\lambda_{\min}(H)\left(F(\theta) - F(\theta^\star)\right)$. The ratio that defines $\Les$ tends to $8\lambda_{\max}(H^{-1/2}MH^{-1/2}) \approx 101$, with $M = \frac1n\sum_{i=1}^n\|x_i\|^2x_ix_i^\top$, as $\theta \to \theta^\star$ along the worst direction, and stays below this value on random points; with $\Les \approx 101$ and $\beta = 1$ ($D = 19$), we get $m_{\mathrm{crit}} \approx 227$ and $\Les/B \approx 12$. This value of $\Les$ is only checked numerically. Lemma~\ref{lem:Les} gives the rigorous bound $\Les \le L_{\max} = 8\max_i\|x_i\|^2 \approx 270$, and, since~\eqref{eq:es} holds with any constant larger than $\Les$, our guarantees remain valid with $\Les$ replaced by any value in $[\Les, L_{\max}]$. As the step size $\alpha_{\mathrm{PL}}/(2L\mathcal{L}(m))$ of the PL guarantee is very conservative here, we only use tuned step sizes, on the grid $\gamma = c_\gamma/\mathcal{L}(m)$ (or $c_\gamma/\mathcal{L}_{\mathrm{sh}}(m)$), $c_\gamma \in \{2^{j/2} : -2 \le j \le 8\}$, and report the first NFE at which the empirical mean of $F(\theta_k) - F(\theta^\star)$ over $16$ runs falls below $10^{-4}$ times its initial value. Figure~\ref{fig:pl} shows the same behavior as in the quadratic case: with one direction per component, the tuned NFE stays within $11\%$ of its value at $m = 1$ for $m \le 50$, is multiplied by $1.9$ at $m = 200 \approx m_{\mathrm{crit}}$, and grows linearly beyond; with a shared direction, it is already multiplied by $1.6$ at $m = 10$ and by $2.4$ at $m = 20$, in line with $\Les/B \approx 12$, and is $21$ times larger at $m = 5000$.

\section{Limitations and Open Questions}
\label{sec:limitations}

Our results assume a constant step size, and, except in Section~\ref{sec:noise}, exact interpolation; our convex analysis also relies on the almost-sure boundedness of the iterates (Assumption~\ref{hyp:bounded}), which a projection step enforces: if $\theta_1 \in K$ and each iterate is projected onto a closed convex set $K$ with $\theta^\star \in K \subset \mathbb{B}(\theta^\star, R)$, then, since $\|\Pi_K(x) - \theta^\star\| \le \|x - \theta^\star\|$ for all $x \in \mathbb{R}^d$, the proof of Theorem~\ref{th1} applies verbatim. Our experiments are restricted to synthetic problems with $n \gg d$; the overparameterized regime $d \gg n$ and real fine-tuning tasks are left for future work. Our critical batch size comes from a worst-case guarantee that involves the ambient dimension $d$, and may overestimate the actual one when the effective dimension of the problem is small. The NFE also ignores the benefit of batched evaluations, and we do not prove a lower bound for the shared-direction estimator. Without interpolation, we only provide upper bounds in the strongly convex case: matching lower bounds, as well as the convex and PL cases, are left for future work. Another natural direction is to extend the batch-size analysis to accelerated zeroth-order methods~\cite{lobanov2024acceleratedzeroordersgdmethod, zhang2024zerothorderkatyushaacceleratedderivativefree}.

\section{Conclusion}
\label{conclusion}

In this paper, we showed that, under interpolation, plain ZO-SGD with a constant step size converges at the first-order interpolation rates up to a factor $d$, for convex, strongly convex and PL objectives, without any explicit variance reduction. To the best of our knowledge, the worst-case lower bound that matches, up to a constant factor, our guarantee for every batch size in the strongly convex case is new.

Our analysis shows that, for strongly convex and PL objectives satisfying $\Les\le nL$, our guarantees depend on the batch size, up to a constant factor, only through the affine quantity $D \Les + (m-1)B$. This yields a critical batch size $m_{\mathrm{crit}} = D \Les/B \ge D \Les/L$: below it, the guaranteed NFE is essentially independent of $m$, so that the batch size can be chosen for parallelism or memory reasons. Above it, the guaranteed NFE grows linearly with $m$. The \emph{Single-Sample Rule} follows as a safe default: $m = 1$ is never more than a factor $7/6$ above the best guarantee over all batch sizes, and a matching worst-case lower bound shows that the penalty beyond $m_{\mathrm{crit}}$ is intrinsic to constant-step ZO-SGD in the strongly convex case, up to a constant factor. When $n \le D$, every batch size lies below $m_{\mathrm{crit}}$, and our guarantee for any batch size is at most $2$ times the one for $m = 1$. These conclusions concern estimators that assign to each sampled component its own direction. For the shared-direction estimator of MeZO~\cite{malladi2023mezo}, the same analysis gives a critical batch size $\Les/B$, a factor $D$ smaller. Our experiments on synthetic problems, including a non-convex PL objective, are consistent with these predictions, with tuned step sizes as well. Without interpolation, in the strongly convex case, the gradient noise at the optimum adds to our guarantee a term that batching reduces by at most a factor $d/(d-1)$, so that the Single-Sample Rule persists, while the critical batch size grows with $\sigma_\star^2/\varepsilon$. Matching lower bounds in this regime are the natural next step.

\noindent\textbf{Acknowledgements.} This paper has been
funded by the Agence Nationale de la Recherche under grant ANR-17-EURE-0010 (Investissements d’Avenir program).

\bibliographystyle{alpha} 
\bibliography{biblio}

\newpage
\appendix

\section{Proofs}
\label{proof}

We refer to the construction of the central-difference estimator $g_v^\mu$ as defined in~\eqref{mini-batch-forward-estimator}, and $g^\mu$ is the full-batch central-difference estimator.

\subsection{Lemmas}\label{sec:lemma}

\begin{lemma}
\label{lem:Les}
Assume that each $f_i$ is $L_i$-smooth, that $F$ is $L$-smooth, and that Assumption~\ref{hyp:inter} holds. Then $\Les$ is well defined and $L \le \Les \le L_{\max}$. In particular, $\Les \le nL$ under Assumption~\ref{hyp:smooth}.
\end{lemma}
\begin{proof}[\textbf{Proof of Lemma~\ref{lem:Les}}]
Since $\nabla F = \frac1n\sum_{i=1}^n \nabla f_i$ is $\frac1n\sum_{i=1}^n L_i$-Lipschitz, $L \le L_{\max}$. Fix $i$ and $\theta$. Since $f_i$ is $L_i$-smooth and $f_i(\theta^\star) = \inf f_i$ (Assumption~\ref{hyp:inter}; in the convex case this follows from $\nabla f_i(\theta^\star) = 0$), the descent lemma at $\theta - \nabla f_i(\theta)/L_i$ gives
\begin{equation*}
    f_i(\theta^\star) \le f_i\left(\theta - \frac{\nabla f_i(\theta)}{L_i}\right) \le f_i(\theta) - \frac{\|\nabla f_i(\theta)\|^2}{2L_i},
    \qquad\text{i.e.}\qquad \|\nabla f_i(\theta)\|^2 \le 2L_i\left(f_i(\theta) - f_i(\theta^\star)\right).
\end{equation*}
Averaging over $i$ and using $L_i \le L_{\max}$ and $f_i(\theta) - f_i(\theta^\star) \ge 0$, we get $\frac1n\sum_{i=1}^n\|\nabla f_i(\theta)\|^2 \le 2L_{\max}\left(F(\theta) - F(\theta^\star)\right)$, so that $C = L_{\max} \ge L$ satisfies~\eqref{eq:es}. For each $\theta$, the set of constants $C$ satisfying the inequality of~\eqref{eq:es} at $\theta$ is a closed half-line, since $F(\theta) - F(\theta^\star) \ge 0$.

Hence the set of constants $C \ge L$ satisfying~\eqref{eq:es} is a nonempty closed half-line, and its minimum $\Les$ exists and satisfies $L \le \Les \le L_{\max}$. The last claim follows from $L_{\max} \le nL$, proved in Appendix~\ref{A}.
\end{proof}

\begin{lemma}
\label{lem:1}
Let $(U_i)_{i=1}^n$ be \emph{i.i.d.} uniform on $\mathbb S^{d-1}$, independent of $v \sim \mathcal{U}(\mathcal{V}_m)$. We have for any $\theta \in \mathbb{R}^d$,
    \[
    \mathbb{E}_{v \sim \mathcal{U}(\mathcal{V}_m)} \left[ g^\mu_v(\theta) | (U_i)_{i=1}^n\right] = g^\mu(\theta), \quad \text{ and } \quad \mathbb E\left[g_v^\mu(\theta)\right] = \nabla F^\mu(\theta),
    \]
where $\displaystyle F^\mu(\theta) = \frac1n\sum_{i=1}^n \mathbb E_{W \sim \mathcal U(\mathbb B^d)}\left[f_i(\theta + \mu W)\right]$.
\end{lemma}

\begin{proof}

Let $\theta \in \mathbb{R}^d$. Since $\mathbb P(i \in v) = \frac mn$,

\begin{equation*}
    \mathbb{E}_{v \sim \mathcal{U}(\mathcal{V}_m)} \left[ g^\mu_v(\theta) | (U_i)_{i=1}^n\right] = \frac 1m\sum_{i =1}^n \frac mn g_i^\mu (\theta) = g^\mu(\theta)
\end{equation*}

For the second identity, recall that $-U \overset{(d)}{=} U$ with $U \sim \mathcal U(\mathbb S^{d-1})$, hence:

\begin{align*}
    \mathbb E_{U_i\sim \mathcal U(\mathbb S^{d-1})}\left[g_i^\mu(\theta)\right] &= \mathbb E_{U_i\sim \mathcal U(\mathbb S^{d-1})}\left[\frac{d}{2\mu}\left[f_i(\theta +\mu U_i) -f_i(\theta -\mu U_i)\right]U_i\right]\\
    &= \mathbb E_{W_i\sim \mathcal U(\mathbb B^{d})}\left[\nabla_\theta f_i(\theta +\mu W_i)\right]\\
    &= \nabla f_i^\mu(\theta)
\end{align*}
by Stokes' Theorem.

Taking expectation over the mini-batch gives $\mathbb E\left[g_v^\mu(\theta)\right] = \nabla F^\mu(\theta)$.
\end{proof}

\begin{lemma}\label{lem:2}
Let $\psi:\mathbb R^d\to\mathbb R$ be $L_\psi$-smooth, $\mu>0$, and
$\psi^\mu(\theta)=\mathbb E_W[\psi(\theta+\mu W)]$ with $W$ uniform on the unit ball. For $U$
uniform on $\mathbb S^{d-1}$, let
$ g^{\mu,\psi}(\theta)=\frac{d}{2\mu}\left[\psi(\theta+\mu U)-\psi(\theta-\mu U)\right]U$.
Then, for any $\theta\in\mathbb R^d$,
\begin{equation*}
    \mathbb E_U\left[g^{\mu,\psi}(\theta)\right]=\nabla \psi^\mu(\theta)
    \qquad\text{and}\qquad
    \left\|\nabla \psi^\mu(\theta)-\nabla \psi(\theta)\right\|\le L_\psi\mu.
\end{equation*}
In particular, for the full-batch estimator,
$\left\|\mathbb E\left[g^\mu(\theta)\right]-\nabla F(\theta)\right\|
=\left\|\nabla F^\mu(\theta)-\nabla F(\theta)\right\|\le L\mu$.
\end{lemma}

\begin{proof}
The first identity follows from Lemma~\ref{lem:1}. For the second, differentiating under
the integral gives $\nabla \psi^\mu(\theta)=\mathbb E_W[\nabla \psi(\theta+\mu W)]$, hence
\begin{equation*}
    \left\|\nabla \psi^\mu(\theta)-\nabla \psi(\theta)\right\|
    \le\mathbb E_W\left[\left\|\nabla \psi(\theta+\mu W)-\nabla \psi(\theta)\right\|\right]
    \le L_\psi\mu\,\mathbb E_W\|W\|=\frac{d}{d+1}L_\psi\mu\le L_\psi\mu.
\end{equation*}
For the last claim, Lemma~\ref{lem:1} gives
$\mathbb E\left[g^\mu(\theta)\right]=\frac1n\sum_{i=1}^n\nabla f_i^\mu(\theta) =\nabla F^\mu(\theta)$, where $F^\mu=\frac1n\sum_{i=1}^nf_i^\mu$ is the ball-smoothing of
$F$; since $F$ is $L$-smooth, the second claim applied to $\psi=F$ concludes.
\end{proof}

\begin{lemma}
\label{lem:4}
Assume that $F$ is $L$-smooth and that Assumption~\ref{hyp:inter} holds, and let $\Les$ be as in Definition~\ref{def:Les}. For $m \in \{1, \dots, n\}$, let $v$ be a uniformly random subset of $\{1, \dots, n\}$ of size $m$, and $f_v = \frac1m\sum_{i \in v} f_i$. Then, for all $\theta \in \mathbb{R}^d$,
\begin{equation}
\label{eq:es_minibatch}
    \mathbb{E}_v\left[\|\nabla f_v(\theta)\|^2\right] \le 2c_1(m)\left(F(\theta) - F(\theta^\star)\right),
\end{equation}
with $c_1(m)$ as in~\eqref{eq:constants}. In particular, $\|\nabla F(\theta)\|^2 \le 2L\left(F(\theta) - F(\theta^\star)\right)$ (case $m = n$, since $c_1(n) = L$), and $\frac1n\sum_{i=1}^n\|\nabla f_i(\theta)\|^2 \le 2\Les\left(F(\theta) - F(\theta^\star)\right)$ (case $m = 1$, since $c_1(1) = \Les$).
\end{lemma}
\begin{proof}
By Assumption~\ref{hyp:inter}, $\theta^\star$ minimizes every $f_i$, hence $F(\theta^\star) = \inf F$. Since $F$ is $L$-smooth, the descent lemma at $\theta - \nabla F(\theta)/L$ gives
\begin{equation*}
    F(\theta^\star) \le F\Big(\theta - \frac{\nabla F(\theta)}{L}\Big) \le F(\theta) - \frac{\|\nabla F(\theta)\|^2}{2L},
    \qquad\text{i.e.}\qquad \|\nabla F(\theta)\|^2 \le 2L\left(F(\theta) - F(\theta^\star)\right),
\end{equation*}
which requires no convexity. Applying the finite-population identity~\cite[proof of Lemma 4]{Konecny_2016} to the vectors $\nabla f_i(\theta)$, whose average is $\nabla F(\theta)$,
\begin{multline*}
    \mathbb{E}_v\left[\|\nabla f_v(\theta)\|^2\right] = \frac{n(m-1)}{m(n-1)}\|\nabla F(\theta)\|^2 \\
    + \frac{n-m}{m(n-1)}\,\frac1n\sum_{i=1}^n\|\nabla f_i(\theta)\|^2.
\end{multline*}
Bounding the first term with the previous display and the second with~\eqref{eq:es} gives
\begin{equation*}
    \mathbb{E}_v\left[\|\nabla f_v(\theta)\|^2\right] \le 2\,\frac{Ln(m-1) + \Les(n-m)}{m(n-1)}\left(F(\theta) - F(\theta^\star)\right) = 2c_1(m)\left(F(\theta) - F(\theta^\star)\right).
\end{equation*}
\end{proof}

\begin{lemma}\label{lem:5}
Under Assumption~\ref{hyp:inter}, assume that each component $f_i : \mathbb{R}^d \to \mathbb{R}$ is $L_i$-smooth with $f_i(\theta^\star) = \inf f_i > -\infty$ (\textbf{not necessarily convex}) with $L_{\max} = \max_i L_i$, that the global objective $F$ is $L$-smooth, and let $\Les$ be as in Definition~\ref{def:Les}. Then, the mini-batch central-difference estimator $g^{\mu_k}_{v_k}(\theta_k)$, constructed with independent directions $U_{i,k} \sim \mathcal{U}(\mathbb{S}^{d-1})$, satisfies for every $\beta > 0$:
\begin{multline*}
\mathbb{E}_k \left[\|g^{\mu_k}_{v_k}(\theta_k)\|^2\right] \le 2\left(c_1(m) + \frac{(1+\beta)(d-1)\Les}{m}\right)\left(F(\theta_k)-F(\theta^\star)\right) \\
+ \mu_k^2\left(c_2(m)+(1+\beta^{-1})\frac{d^2L_{\max}^2}{4m}\right).
\end{multline*}

Moreover, $mc_1(m) +(1+\beta)(d-1)\Les = (1 + (1+\beta)(d-1))\Les + (m-1)\frac{nL-\Les}{n-1}$.
\end{lemma}
\begin{proof}

Let $v=v_k$, $\mu=\mu_k$, and for each $i\in v$, let $g_i^\mu(\theta_k)$ denote the individual zeroth-order estimator.

By Lemma~\ref{lem:2}, $\mathbb E_U[g_i^\mu]=\nabla f_i^\mu(\theta_k)$. Conditionally on $v$, the estimators $g_i^\mu(\theta_k)$, $i\in v$, are independent; hence, denoting by $\mathrm{Tr}$ the trace operator,

\begin{equation}\label{eq:lem5_bias_variance}
    \mathbb E_U\left[\|g^\mu_v(\theta_k)\|^2\,\middle|\,v\right]
    =\Big\|\frac1m\sum_{i\in v}\nabla f_i^\mu(\theta_k)\Big\|^2
    +\frac1{m^2}\sum_{i\in v}\mathrm{Tr}\mathrm{Cov}_U(g_i^\mu).
\end{equation}

We repeatedly use the following elementary fact: for any square-integrable random vector
$X$ and any deterministic vector $c$,
\begin{equation}\label{eq:shift}
    \mathbb E\left[\|X-c\|^2\right]=\mathbb E\left[\|X-\mathbb E\left[X\right]\|^2\right]+\|\mathbb E\left[X-c\right]\|^2,
    \qquad\text{where }\ \mathbb E\left[\|X-\mathbb E\left[X\right]\|^2\right]=\mathrm{Tr}\,\mathrm{Cov}(X),
\end{equation}
which follows by expanding $X-c=(X-\mathbb E[X])+(\mathbb E[X]-c)$, the cross term having zero
mean. In particular, $\mathrm{Tr}\mathrm{Cov}(X)\le\mathbb E\left[\|X-c\|^2\right]$ for every $c$.
Applying~\eqref{eq:shift} with $c=0$ to $g^\mu_v(\theta_k)=\frac1m\sum_{i\in v}g_i^\mu(\theta_k)$, conditionally on $v$, and using that the centered vectors $g_i^\mu(\theta_k)-\mathbb E_U[g_i^\mu(\theta_k)]$,
$i\in v$, are independent, so that all cross terms vanish, yields
\eqref{eq:lem5_bias_variance}.

Let $\psi$ be $L_\psi$-smooth and $\psi^\mu(\theta) = \mathbb E_W\left[\psi(\theta +\mu W)\right]$. By the descent lemma, and since $\mathbb E_W [W] = 0$ and $\mathbb E_W [\|W\|^2] \le 1$, we get

\begin{align*}
    \psi(\theta+\mu W) &\le \psi(\theta) +\mu\langle \nabla \psi(\theta),W\rangle + \frac{L_\psi\mu^2}{2}\|W\|^2\\
    \mathbb E_W\left[\psi(\theta+\mu W)\right] &\le \psi(\theta) +\frac{L_\psi\mu^2}{2}\mathbb E_W\left[\|W\|^2\right]\\
    \psi^\mu(\theta) &\le \psi(\theta) + \frac{L_\psi\mu^2}{2}.
\end{align*}

Since $\nabla F^\mu(\theta) = \mathbb E_W[\nabla F(\theta + \mu W)]$ and $\nabla f_i^\mu(\theta) = \mathbb E_W[\nabla f_i(\theta + \mu W)]$, Jensen's inequality gives
\begin{equation*}
    \|\nabla F^\mu(\theta_k)\|^2 \le \mathbb E_W\left[\|\nabla F(\theta_k + \mu W)\|^2\right], \qquad
    \frac1n\sum_{i=1}^n\|\nabla f_i^\mu(\theta_k)\|^2 \le \mathbb E_W\Big[\frac1n\sum_{i=1}^n\|\nabla f_i(\theta_k + \mu W)\|^2\Big].
\end{equation*}
By Lemma~\ref{lem:4} with $m = n$ and $m = 1$, $\|\nabla F(\theta)\|^2 \le 2L(F(\theta) - F(\theta^\star))$ and $\frac1n\sum_{i=1}^n\|\nabla f_i(\theta)\|^2 \le 2\Les(F(\theta) - F(\theta^\star))$ for all $\theta$. Applying both inequalities at $\theta = \theta_k + \mu W$, averaging over $W$, and using $F^\mu(\theta_k) \le F(\theta_k) + \frac{L\mu^2}{2}$ (the display above with $\psi = F$), we obtain
\begin{align*}
    \|\nabla F^\mu(\theta_k)\|^2 &\le 2L\left(F(\theta_k) - F(\theta^\star)\right) + L^2\mu^2, \\
    \frac1n\sum_{i=1}^n\|\nabla f_i^\mu(\theta_k)\|^2 &\le 2\Les\left(F(\theta_k) - F(\theta^\star)\right) + \Les L\mu^2.
\end{align*}

Applying the finite-population identity~\cite[proof of Lemma 4]{Konecny_2016} to the fixed vectors
$\nabla f_i^\mu(\theta_k)$, whose average is $\nabla F^\mu(\theta_k)$,
\begin{align*}
    \mathbb E_v\left\|\frac1m\sum_{i\in v}\nabla f_i^\mu(\theta_k)\right\|^2
    &=\frac{n(m-1)}{m(n-1)}\|\nabla F^\mu(\theta_k)\|^2
    +\frac{n-m}{m(n-1)}\frac1n\sum_{i=1}^n\|\nabla f_i^\mu(\theta_k)\|^2\\
    &\le2c_1(m)\left(F(\theta_k)-F(\theta^\star)\right)+\mu^2c_2(m).
\end{align*}

Write $g_i^\mu = z_i + \xi_i$, with $z_i=d\langle\nabla f_i(\theta_k),U_{i,k}\rangle U_{i,k}$ and
\begin{equation*}
    \xi_i=\frac{d}{2\mu}\left[f_i(\theta_k+\mu U_{i,k})-f_i(\theta_k-\mu U_{i,k})
    -2\mu\langle\nabla f_i(\theta_k),U_{i,k}\rangle\right]U_{i,k},
\end{equation*}
which satisfies $\|\xi_i\|\le\frac{dL_i\mu}{2}$ by $L_i$-smoothness. Since $\mathbb E_U[z_i]=\nabla f_i(\theta_k)$ and $\mathbb E_U\left[\|z_i\|^2\right]=d\|\nabla f_i(\theta_k)\|^2$, we have $\mathbb E_U\left[\|z_i-\nabla f_i(\theta_k)\|^2\right]=(d-1)\|\nabla f_i(\theta_k)\|^2$.

Young's inequality gives

\begin{equation*}
    \mathrm{Tr}\mathrm{Cov}_U(g_i^\mu)\le\mathbb E_U\left[\|g_i^\mu-\nabla f_i(\theta_k)\|^2\right]
    \le(1+\beta)(d-1)\|\nabla f_i(\theta_k)\|^2+\Big(1+\frac1\beta\Big)
    \frac{d^2L_i^2\mu^2}{4}.
\end{equation*}

Since $\mathbb P(i \in v) = \frac mn $ and $\displaystyle \frac 1n \sum_{i = 1}^n \|\nabla f_i(\theta_k)\|^2 \le 2\Les(F(\theta_k) - F(\theta^\star))$ by~\eqref{eq:es}, and $L_i \le L_{\max}$,

\begin{equation*}
    \mathbb E_v\left[\frac{1}{m^2}\sum_{i \in v}\mathrm{Tr}\,\mathrm{Cov}_U(g_i^\mu)\right] \le \frac{2(1+\beta)(d-1)\Les}{m}(F(\theta_k) - F(\theta^\star)) +(1 +\beta^{-1})\frac{d^2\mu^2L_{\max}^2}{4m}
\end{equation*}

Summing the two terms in~\eqref{eq:lem5_bias_variance} concludes the proof.
 
\end{proof}

\subsection{Proofs of Convergence Analysis}

\begin{proof}[\textbf{Proof of Theorem~\ref{th1}}]
\label{proofth1}

Following the notations in Section~\ref{notations}, let $\mathbb{E}_k$ denote the conditional expectation with respect to all information available up to step $k$. For any $k \ge 1$, we have
\begin{align*}
\mathbb E_k\left[\|\theta_{k+1} - \theta^\star\|^2 \right]
&= \|\theta_k - \theta^\star\|^2 - 2\gamma \langle \theta_k - \theta^\star, \mathbb E_k[g^{\mu_k}(\theta_k)] \rangle 
+ \gamma^2 \mathbb{E}_k \left[\|g^{\mu_k}_{v_k}(\theta_k)\|^2\right] \text{ by Lemma}~\ref{lem:1} \\[2ex]
&= \|\theta_k - \theta^\star\|^2 - 2\gamma \langle \theta_k - \theta^\star, \mathbb E_k\left[g^{\mu_k}(\theta_k) - \nabla F(\theta_k) + \nabla F(\theta_k)\right] \rangle \\
&\quad+ \gamma^2 \mathbb{E}_k \left[\|g^{\mu_k}_{v_k}(\theta_k)\|^2\right] \\[2ex]
&= \|\theta_k - \theta^\star\|^2 + 2\gamma \langle \theta^\star - \theta_k, \mathbb E_k \left[ g^{\mu_k}(\theta_k) - \nabla F(\theta_k) \right] \rangle \\ 
&\quad + 2\gamma \langle \theta^\star - \theta_k,\nabla F(\theta_k) \rangle 
+ \gamma^2\mathbb{E}_k \left[\|g^{\mu_k}_{v_k}(\theta_k)\|^2\right] \\[2ex]
&= \|\theta_k - \theta^\star\|^2 + 2\gamma \langle \theta^\star - \theta_k,\nabla F(\theta_k)\rangle + 2\gamma \langle\theta^\star - \theta_k, \mathbb{E}_k[g^{\mu_k}(\theta_k) - \nabla F(\theta_k)] \rangle  \\ & \quad + \gamma^2 \mathbb{E}_k \left[\|g^{\mu_k}_{v_k}(\theta_k)\|^2\right] \\[2ex]
&\leq \|\theta_k - \theta^\star\|^2 + 2\gamma[F(\theta^\star) - F(\theta_k)] 
+ \gamma^2 \mathbb{E}_k \left[\|g^{\mu_k}_{v_k}(\theta_k)\|^2\right] \\& \quad + 2\gamma \| \mathbb{E}_k[g^{\mu_k}(\theta_k) - \nabla F(\theta_k)]\|\| \theta^\star - \theta_k \|,
\end{align*}
by convexity of $F$ and the Cauchy-Schwarz inequality.
Applying Lemma~\ref{lem:5}, we can bound the expected squared norm of the estimator:
\begin{equation*}
\mathbb{E}_k \left[\|g^{\mu_k}_{v_k}(\theta_k)\|^2\right] \leq 2\mathcal{L}(m)\left(F(\theta_k) - F(\theta^\star)\right) + \mu_k^2\tilde{c}_2(m),
\end{equation*}
where we define $\mathcal{L}$ and $\tilde c_2$ according to~\eqref{eq:const2}.

We now use Lemma~\ref{lem:2} to control the term $\| \mathbb{E}_k[g^{\mu_k}(\theta_k) - \nabla F(\theta_k)]\|\| \theta^\star - \theta_k \|$ to get:

\begin{equation*}
\left\| \mathbb{E}_k[g^{\mu_k}(\theta_k) - \nabla F(\theta_k)]\right\|\left\| \theta^\star - \theta_k \right\| \leq \mu_k L\left\| \theta^\star - \theta_k \right\|.
\end{equation*}
Since $\left\|\theta_k - \theta^\star\right\| \le R$ for all $k \ge 1$, it follows that:
\begin{align*}
\mathbb{E}_k \left[\left\|\theta_{k+1} - \theta^\star\right\|^2 \right]
&\leq \|\theta_k - \theta^\star\|^2 + 2\gamma\left[F(\theta^\star) - F(\theta_k)\right] 
+ \gamma^2 \mathbb{E}_k \left[\left\|g^{\mu_k}_{v_k}(\theta_k)\right\|^2\right] + 2\gamma \mu_k L R \\[2ex]
&\leq \|\theta_k - \theta^\star\|^2 + 2\gamma[F(\theta^\star) - F(\theta_k)] +2\gamma^2 \mathcal L(m)[F(\theta_k) - F(\theta^\star)]  \\ & \quad + \gamma^2\mu_k^2 \tilde c_2(m) + 2\gamma \mu_k L R \\[2ex]
&\leq \|\theta_k - \theta^\star\|^2 
+ 2\gamma[F(\theta_k) - F(\theta^\star)](\gamma \mathcal L(m) - 1)+ \gamma^2\mu_k^2 \tilde c_2(m) + 2\gamma \mu_k L R.
\end{align*}

Let $\eta = 2\gamma(1 -\gamma \mathcal L(m))$. The condition $\gamma < \frac{1}{\mathcal L(m)}$ ensures that $\eta > 0$. We therefore have:
\begin{equation*}
    \eta \mathbb{E}[F(\theta_{k}) - F(\theta^\star)] \le \mathbb{E}\left[\left\|\theta_k - \theta^\star\right\|^2\right] - \mathbb{E}\left[\left\|\theta_{k+1} - \theta^\star\right\|^2\right] + \gamma^2 \mu_k^2 \tilde c_2(m) + 2\gamma \mu_k L R.
\end{equation*}
Summing from $s=1$ to $k$, by telescoping argument, using the convexity of $F$ and using the definition of $\hat{\theta}_k$:
\begin{align*}
    \mathbb{E}[F( \hat{\theta}_{k} ) - F(\theta^\star) ] &\leq \frac{ \mathbb{E} \left[\left\|\theta_{1} - \theta^\star\right\|^2\right]}{\eta k} + \frac{\gamma^2\tilde c_2(m) }{ \eta}\frac{\|\mu\|_2^2}{k} + \frac{2\gamma LR}{\eta}\frac{\|\mu\|_1}{k}.
\end{align*}
Substituting $\eta = 2\gamma(1 - \gamma\mathcal{L}(m))$ concludes the proof.

\end{proof}

\begin{proof}[\textbf{Proof of Corollary~\ref{cor_1}}]
    The coefficient $\eta(\gamma) = 2\gamma(1 - \gamma\mathcal{L}(m))$ is strictly concave on $(0, 1/\mathcal{L}(m))$ and maximized at $\gamma = \frac{1}{2\mathcal{L}(m)}$, where:
    \begin{equation*}
        \eta = 2\left(\frac{1}{2\mathcal{L}(m)}\right)\left(1 - \frac{1}{2}\right) = \frac{1}{2\mathcal{L}(m)} = \gamma.
    \end{equation*}
    Substituting $\eta = \gamma = \frac{1}{2\mathcal{L}(m)}$ and $\mathbb{E}[\|\theta_1 - \theta^\star\|^2] \le R^2$ into the bound established in Theorem~\ref{th1}, we have $\frac{1}{\eta} = 2\mathcal{L}(m)$, $\frac{\gamma^2}{\eta} = \gamma = \frac{1}{2\mathcal{L}(m)}$, and $\frac{\gamma LR}{\eta} = LR$, which yields:
    \begin{align*}
        \mathbb{E}[F(\hat{\theta}_{k}) - F(\theta^\star)]
        &\leq \frac{2\mathcal{L}(m) R^2}{k} + \frac{c_2(m) + \left(1 + \frac1\beta\right)\frac{d^2L_{\max}^2}{4m}}{2\mathcal{L}(m) k} \|\mu\|_2^2 + \frac{2LR}{k} \|\mu\|_1.
    \end{align*}
\end{proof}

\begin{proof}[\textbf{Proof of Theorem~\ref{thm:linear_conv}}]
This proof follows the same steps as the previous one, but also aims to show an exponential convergence rate for $\mathbb{E}\left[\left\| \theta_k - \theta^\star\right\|^2\right]$.
\begin{align*}
    \mathbb{E}_k\left[\left\|\theta_{k+1} - \theta^\star\right\|^2\right] &= \mathbb{E}_k \left[\left\|\theta_k - \theta^\star\right\|^2\right] - 2\gamma \langle \theta_k - \theta^\star, \mathbb{E}_k [g^{\mu_k}_{v_k}(\theta_k) ]\rangle \\ & \quad + \gamma^2 \mathbb{E}_k \left[\|g^{\mu_k}_{v_k}(\theta_k)\|^2\right] \\[2ex]
    &= \|\theta_k - \theta^\star\|^2 + 2\gamma \langle \theta^\star - \theta_k,\nabla F(\theta_k)\rangle \\ & \quad + 2\gamma \langle\theta^\star - \theta_k, \mathbb{E}_k[g^{\mu_k}(\theta_k) - \nabla F(\theta_k)] \rangle + \gamma^2 \mathbb{E}_k \left[\|g^{\mu_k}_{v_k}(\theta_k)\|^2\right] \\[2ex]
    &\leq  \|\theta_k - \theta^\star\|^2 - 2\gamma \langle \theta^\star - \theta_k,\nabla F(\theta^\star) - \nabla F(\theta_k)\rangle \\ & \quad + 2\gamma \|\mathbb{E}_k[g^{\mu_k}(\theta_k) - \nabla F(\theta_k)]\|\|\theta_k - \theta^\star\| + \gamma^2 \mathbb{E}_k \left[\|g^{\mu_k}_{v_k}(\theta_k)\|^2\right] \\[2ex]
    &\leq (1 - \gamma \alpha) \|\theta_k - \theta^\star\|^2 - 2\gamma \left[  F(\theta_k) -  F(\theta^\star) \right] + 2\gamma \mu_k L \|\theta_k - \theta^\star\| \\ & \quad + \gamma^2  \mathbb{E}_k \left[\|g^{\mu_k}_{v_k}(\theta_k)\|^2\right] \\
    & \text{by strong convexity and Lemma~\ref{lem:2}}\\[2ex]
    &\leq (1 - \gamma \alpha) \|\theta_k - \theta^\star\|^2 - 2\gamma \left[  F(\theta_k) -  F(\theta^\star) \right] + 2\gamma \mu_k L \|\theta_k - \theta^\star\| \\ 
    &\quad+ 2 \gamma^2 \mathcal{L}(m)\left(F(\theta_k) - F(\theta^\star)\right) + \gamma^2\mu_k^2\tilde{c}_2(m) \text{ by Lemma~\ref{lem:5}}.\\
\end{align*}

where $\mathcal L(m)$, $\tilde c_2(m)$ are defined in~\eqref{eq:const2}. Let $\gamma \in \left(0, \frac{1}{\mathcal L(m)} \right]$. This choice of step size ensures that $- 2\gamma  +  2 \gamma^2 \mathcal L(m) \leq 0$. Since $F(\theta_k) - F(\theta^\star) \geq 0$, it follows that:

\begin{equation*}
    - 2\gamma \left[  F(\theta_k) -  F(\theta^\star) \right] + 2 \gamma^2 \mathcal L(m)[F(\theta_k) - F(\theta^\star)] \leq 0.
\end{equation*}

Set $a_k = \mathbb{E} \left[\|\theta_k - \theta^\star\|^2\right]$. By taking the expectation on both sides and by the tower property, and applying Jensen's inequality ($\mathbb{E}\left[\|\theta_k - \theta^\star\|\right] \le \sqrt{\mathbb{E}\left[\|\theta_k - \theta^\star\|^2\right]} = \sqrt{a_k}$), we have the following

\begin{equation}
\label{eq_lin_conv_proof}
    a_{k+1} \leq (1 - \alpha\gamma) a_k + 2\gamma \mu_k L \sqrt{a_k} + \gamma^2\mu_k^2\tilde{c}_2(m).
\end{equation}

The previous calculations hold for both parts of Theorem~\ref{thm:linear_conv}. 
We therefore provide a two-part analysis: the first with $\mu_k = \mu_0(1-\alpha \gamma)^k$ for $k \geq 1$, and the second with a constant $\mu > 0$.

Define the contraction rate $\rho \defeq 1 - \alpha\gamma$ and set $\forall k \ge1, \mu_k = \mu_0 \rho^k$.

\begin{equation*}
a_{k+1} \le \rho a_k + 2\gamma L\sqrt{a_k}\rho^{k}\mu_0 + \gamma^2\tilde{c}_2(m)\rho^{2k}\mu_0^2.
\end{equation*}

Multiplying both sides by $\rho^{-(k+1)}$, we obtain

\begin{equation*}
    \rho^{-(k+1)} a_{k+1} \le \rho^{-k}a_k + 2\gamma L\sqrt{a_k}\rho^{-1}\mu_0 +\tilde{c}_2(m)(\gamma\mu_0)^2 \rho^{k-1}.
\end{equation*}

For ease, set $u_k = \rho^{-k}a_k$ for all $k\ge 1$. The inequality rewrites as:
\begin{equation*}
    u_{k+1} \le u_k + 2\gamma L\mu_0 \rho^{\frac{k}{2}-1} \sqrt{u_k} + \tilde{c}_2(m)(\gamma\mu_0)^2 \rho^{k-1}.
\end{equation*}

Summing this inequality from $1$ to $k$ gives, with
\begin{equation*}
    p \defeq 2\gamma L\mu_0\rho^{-1}\sum_{t\ge1}\rho^{t/2} \qquad\text{and}\qquad q \defeq u_1 + \tilde c_2(m)(\gamma\mu_0)^2\rho^{-1}\sum_{t\ge1}\rho^{t},
\end{equation*}
the bound $u_{k+1} \le q + p\max_{1\le t\le k}\sqrt{u_t}$. Let $M_k \defeq \max_{1 \le t \le k} u_t$. Since $u_1 \le q$, every $u_t$ with $t \le k$ is at most $q + p\sqrt{M_k}$, hence $M_k \le q + p\sqrt{M_k}$ for all $k \ge 1$. Solving this quadratic inequality in $\sqrt{M_k}$ gives $\sqrt{M_k} \le \frac{p + \sqrt{p^2 + 4q}}{2}$, hence $M_k \le p^2 + 2q \defeq \ell$. Therefore, for all $k \ge 1$,
\begin{equation*}
    \mathbb E\left[\|\theta_{k+1}-\theta^\star\|^2\right] = \rho^{k+1}u_{k+1} \le \ell\rho^{k+1} \le \ell\,(1-\alpha\gamma)^k.
\end{equation*}
This concludes the proof for the first part of the theorem, establishing the convergence rate under an exponentially decreasing smoothing parameter schedule.

We now turn our attention to the case of a constant smoothing parameter sequence $\mu_k = \mu > 0$ for all $k \ge 1$. We come back to equation~\eqref{eq_lin_conv_proof}.
Applying Young's inequality $2\gamma L\mu\sqrt{a_k} \le \frac{\alpha\gamma}{2}a_k + \frac{1}{2\alpha\gamma}(2\gamma L\mu)^2$ to the cross term, with $a_k = \mathbb E\left[\left\|\theta_k - \theta^\star\right\|^2\right]$ as above, we obtain:
\begin{align*}
    a_{k+1} &\leq (1 - \alpha\gamma) a_k + \left( \frac{\alpha\gamma}{2} a_k + \frac{1}{2\alpha\gamma} (2\gamma L \mu)^2 \right) + \tilde{c}_2(m) \gamma^2 \mu^2\\
    &\leq \left( 1 - \frac{\alpha\gamma}{2} \right) a_k + \frac{2\gamma L^2}{\alpha} \mu^2 + \tilde{c}_2(m) \gamma^2 \mu^2.
\end{align*}

Defining the contraction rate $\rho_{1/2} := 1 - \frac{\alpha\gamma}{2}$ and the constant term $E := \frac{\gamma 2L^2}{\alpha} \mu^2 + \tilde{c}_2(m) \gamma^2 \mu^2$, the inequality simplifies to:
\begin{equation*}
    a_{k+1} \leq \rho_{1/2} a_k + E.
\end{equation*}

Unrolling this recurrence relation from iteration $k+1$ down to $1$ yields:
\begin{equation*}
    a_{k+1} \leq \rho_{1/2}^k a_1 + E \sum_{i=1}^{k} \rho_{1/2}^{k-i}.
\end{equation*}

The summation reduces to a geometric series:
\begin{align*}
    a_{k+1} &\leq \rho_{1/2}^k a_1 + E \sum_{i=1}^{k} \rho_{1/2}^{k-i} \\
    &= \rho_{1/2}^k a_1 + E \frac{1 - \rho_{1/2}^k}{1 - \rho_{1/2}}\\
    &\le \rho_{1/2}^k a_1 + \frac{E}{1-\rho_{1/2}}.
\end{align*}

Substituting back $1 - \rho_{1/2} = \frac{\alpha\gamma}{2}$ and the explicit expression for $E$, we conclude that the sequence converges linearly to a neighborhood of the optimum:
\begin{align*}
    a_{k+1} &\leq \left(1 - \frac{\alpha\gamma}{2}\right)^k a_1 + \frac{2}{\alpha\gamma} \left( \frac{2\gamma L^2}{\alpha} \mu^2 +\tilde{c}_2(m) \gamma^2 \mu^2\right) \\
    &= \left(1 - \frac{\alpha\gamma}{2}\right)^k a_1 + \frac{4L^2}{\alpha^2} \mu^2 + \frac{2\tilde{c}_2(m)}{\alpha} \gamma \mu^2.
\end{align*}

This completes the proof.
\end{proof}

\begin{proof}[\textbf{Proof of Corollary~\ref{cor_2}}]
    This result follows directly from substituting the optimal step size $\gamma = \frac{1}{\mathcal{L}(m)}$ into the upper bound established in Theorem~\ref{thm:linear_conv}. The contraction factor simplifies to $1 - \frac{\alpha \gamma}{2} = 1 - \frac{\alpha}{2\mathcal{L}(m)}$, and the residual term updates accordingly, yielding the desired inequality.
\end{proof}

\begin{proof}[\textbf{Proof of Corollary~\ref{cor_3}}]
By the proof of Theorem~\ref{thm:linear_conv}, $\ell = p^2 + 2q$ with $p = 2\gamma L\mu_0\rho^{-1}\Sigma_{1/2}$ and $q = u_1 + \tilde c_2(m)\gamma^2\mu_0^2\rho^{-1}\Sigma_1$, where $\Sigma_{1/2} \defeq \sum_{t\ge1}\rho^{t/2}$ and $\Sigma_1 \defeq \sum_{t \ge 1}\rho^t$. It remains to compute these quantities.

We take $\gamma=\frac1{\mathcal L(m)}$, which maximizes the per-iteration contraction, and set $\rho=1-\alpha\gamma=1-\frac{\alpha}{\mathcal L(m)}$. Since $d \ge 2$, we have $\mathcal L(m) > c_1(m) \ge L \ge \alpha$, so that $\rho\in(0,1)$. 

We have $\Sigma_{1/2}=\sum_{t=1}^\infty\rho^{t/2}=\frac{\rho^{1/2}}{1-\rho^{1/2}}$ and $\Sigma_1=\sum_{t=1}^\infty\rho^t=\frac{\rho}{1-\rho}$. Then

\begin{equation*}
    \rho^{-1}\Sigma_1=\frac1{1-\rho}=\frac{\mathcal L(m)}{\alpha}.
\end{equation*}
Multiplying by the conjugate quantity,
\begin{align*}
    \rho^{-1}\Sigma_{1/2}
    &=\frac{1}{\sqrt{1-\alpha\gamma}\left(1-\sqrt{1-\alpha\gamma}\right)}
    =\frac{1}{\alpha\gamma}\left(1+\frac{1}{\sqrt{1-\alpha\gamma}}\right)\\
    &=\frac{\mathcal L(m)}{\alpha}\left(1+\frac{1}{\sqrt{1-\alpha/\mathcal L(m)}}\right)
    = C_m\,\frac{\mathcal L(m)}{\alpha},
    \qquad C_m \defeq 1 + \Big(1 - \frac{\alpha}{\mathcal L(m)}\Big)^{-1/2}.
\end{align*}
If $\kappa > 1$, then $\frac{\alpha}{\mathcal L(m)} \le \frac1\kappa$ gives $C_m \le 1 + \sqrt{\frac{\kappa}{\kappa-1}}$, which is at most $1 + \sqrt2$ for $\kappa \ge 2$ and tends to $2$ as $\kappa \to \infty$.
We define

\begin{equation*}
    p=2\gamma L\mu_0\rho^{-1}\Sigma_{1/2}=\frac{2C_m L\mu_0}{\alpha}.
\end{equation*}

Moreover, $q = u_1 + \tilde{c}_2(m)\gamma^2\mu_0^2 \rho^{-1} \Sigma_1 = \rho^{-1} \mathbb{E}[\|\theta_1 - \theta^\star\|^2] + \frac{\tilde{c}_2(m)\mu_0^2}{\alpha \mathcal{L}(m)}$. Hence, with $\gamma=\frac1{\mathcal L(m)}$,

\begin{equation*}
    \ell\le\frac{4C_m^2L^2\mu_0^2}{\alpha^2}
    +2\rho^{-1}\mathbb E\left[\|\theta_1-\theta^\star\|^2\right]
    +\frac{2\tilde c_2(m)\,\mu_0^2}{\alpha \mathcal L(m)}.
\end{equation*}

Multiplying back by $\rho^k=\left(1-\frac{\alpha}{\mathcal L(m)}\right)^k$ gives the bound stated in the corollary.
\end{proof}

\begin{proof}[\textbf{Proof of Theorem~\ref{thm:pl_convergence}}]
By $L$-smoothness of the global objective $F$, the standard descent lemma yields, for the update $\theta_{k+1} = \theta_k - \gamma g_{v_k}^{\mu_k}(\theta_k)$:

\begin{align*}
    F(\theta_{k+1}) &\le F(\theta_k) + \langle \nabla F(\theta_k), \theta_{k+1} - \theta_k\rangle + \frac L2 \|\theta_{k+1} - \theta_k\|^2\\
    &=  F(\theta_k) - \gamma\langle\nabla F(\theta_k),g_{v_k}^{\mu_k}(\theta_k)\rangle + \frac{L\gamma^2}{2}\|g_{v_k}^{\mu_k}(\theta_k)\|^2.
\end{align*}

Taking conditional expectation on both sides:
\begin{equation}\label{eq:pl_cond_exp}
    \mathbb E_k \left[F(\theta_{k+1})\right] \le F(\theta_k) -\gamma\langle \nabla F(\theta_k), \mathbb E_k \left[g_{v_k}^{\mu_k}(\theta_k)\right]\rangle + \frac{L\gamma^2}{2}\mathbb E_k \left[\|g_{v_k}^{\mu_k}(\theta_k)\|^2\right].
\end{equation}

By Lemma~\ref{lem:1}, we have $\mathbb E_k \left[g_{v_k}^{\mu_k}(\theta_k)\right] = \nabla F^{\mu_k}(\theta_k) $. We decompose the inner product as

\begin{equation*}
    \langle \nabla F(\theta_k), \nabla F^{\mu_k}(\theta_k)\rangle = \frac 12 \|\nabla F(\theta_k)\|^2 + \frac 12\|\nabla F^{\mu_k}(\theta_k)\|^2 -\frac 12\|\nabla F(\theta_k) - \nabla F^{\mu_k}(\theta_k)\|^2.
\end{equation*}

Dropping the non-negative term $\frac 12\|\nabla F^{\mu_k}(\theta_k)\|^2$ and applying Lemma~\ref{lem:2} $(\|\nabla F(\theta_k) - \nabla F^{\mu_k}(\theta_k)\| \le \mu_kL)$, we obtain:

\begin{equation*}
    -\langle \nabla F(\theta_k), \nabla F^{\mu_k}(\theta_k)\rangle \le -\frac 12 \|\nabla F(\theta_k)\|^2 +\frac{L^2\mu_k^2}{2}.
\end{equation*}

Applying the (PL) inequality~\eqref{eq:pl_condition} gives 

\begin{equation}\label{eq:pl_first_order_final}
    -\gamma\langle \nabla F(\theta_k), \mathbb E_k \left[g_{v_k}^{\mu_k}(\theta_k)\right]\rangle \le -\gamma \alpha_{\mathrm{PL}}\left(F(\theta_k) - F(\theta^\star)\right) +\gamma\frac{L^2\mu_k^2}{2}.
\end{equation}

By Lemma~\ref{lem:5}, the expected squared norm of the mini-batch central-difference estimator is bounded by:

\begin{equation*}
    \mathbb E_k \left[\|g_{v_k}^{\mu_k}(\theta_k)\|^2\right] \le 2\mathcal L(m)(F(\theta_k)-F(\theta^\star)) + \mu_k^2\tilde c_2(m).
\end{equation*}

Multiplying by $\frac{L\gamma^2}{2}$:
\begin{equation}\label{eq:pl_second_order_final}
\frac{L\gamma^2}{2}\mathbb E_k \left[\|g_{v_k}^{\mu_k}(\theta_k)\|^2\right] \le L\gamma^2\mathcal L(m)(F(\theta_k)-F(\theta^\star)) +\frac{L\gamma^2}{2} \mu_k^2\tilde c_2(m).
\end{equation}

Substituting~\eqref{eq:pl_first_order_final} and~\eqref{eq:pl_second_order_final} into~\eqref{eq:pl_cond_exp}, and subtracting $F(\theta^\star)$ from both sides, yields:

\begin{equation*}
    \mathbb E_k \left[F(\theta_{k+1}) - F(\theta^\star)\right] \le \left(1 - \gamma \alpha_{\mathrm{PL}} + L\gamma^2\mathcal L(m)\right) (F(\theta_k)-F(\theta^\star)) + \frac{\gamma L\mu_k^2}{2}(L+\gamma \tilde c_2(m)).
\end{equation*}

Since we have $\gamma \le \frac{\alpha_\mathrm{PL}}{2L\mathcal L(m)}$, we have $L\gamma^2\mathcal L(m) \le \frac{\gamma\alpha_{\mathrm{PL}}}{2}$, so that the contraction factor satisfies:

\begin{equation*}
    \rho_{\mathrm{PL}}(\gamma) \defeq 1 - \gamma \alpha_{\mathrm{PL}} + L\gamma^2\mathcal L(m) \le 1 - \frac{\gamma\alpha_{\mathrm{PL}}}{2} < 1
\end{equation*}

We write $\rho_{\mathrm{PL}} \defeq \rho_{\mathrm{PL}}(\gamma)$.

Taking the total expectation on both sides and defining $\Delta_k \defeq \mathbb E \left[F(\theta_k) - F(\theta^\star)\right]$:

\begin{equation*}
    \Delta_{k+1} \le \rho_{\mathrm{PL}}\Delta_k + E_k, \quad \text{where } \quad E_k \defeq \mu_k^2\frac{\gamma L}{2}(L+\gamma \tilde c_2(m)).
\end{equation*}

Unrolling from iteration $k+1$ down to $1$:
\begin{equation*}
    \Delta_{k+1} \le \rho_{\mathrm{PL}}^k\Delta_1 + \sum_{j=1}^k\rho_{\mathrm{PL}}^{k-j}E_j.
\end{equation*}

For a constant smoothing parameter $\mu_k =\mu >0$ for all $k\ge 1$, the residual $E = \mu^2\frac{\gamma L}{2}(L+\gamma \tilde c_2(m))$ is constant, and the geometric sum evaluates to $\displaystyle \sum_{j=1}^k\rho_{\mathrm{PL}}^{k-j}E \le \frac{E}{1 -\rho_{\mathrm{PL}}}$. Since $1-\rho_{\mathrm{PL}} \ge \frac{\gamma\alpha_{\mathrm{PL}}}{2}$, the asymptotic residual is bounded by:

\begin{equation*}
    \frac{E}{1-\rho_{\mathrm{PL}}} \le \frac{\mu^2\frac{\gamma L}{2}(L+\gamma \tilde c_2(m))}{\frac{\gamma\alpha_{\mathrm{PL}}}{2}} = \mu^2\left(\frac{L^2}{\alpha_{\mathrm{PL}}} +\frac{\gamma L\tilde c_2(m)}{\alpha_{\mathrm{PL}}}\right)
\end{equation*}

This gives the bound for general step size $\gamma$ with constant smoothing parameter.

For any geometric schedule $\mu_k = \mu_0\rho_0^{k/2}$, with $\rho_0 < \bar \rho \defeq 1 - \frac{\gamma \alpha_{\mathrm{PL}}}{2}$, the total expectation unrolls as:

\begin{equation}\label{eq:unroll_exp}
    \Delta_{k+1} \le \bar \rho^k\Delta_1 + \sum_{j=1}^k\bar\rho^{k-j}E_j.
\end{equation}

Bounding the geometric series $\sum_{j=1}^k(\frac{\rho_0}{\bar \rho})^j \le \frac{\rho_0}{\bar \rho - \rho_0}$ yields:

\begin{equation*}
    \sum_{j=1}^k \bar{\rho}^{k-j} E_j = \mu_0^2 \frac{\gamma L(L + \gamma \tilde{c}_2(m))}{2} \bar{\rho}^k \sum_{j=1}^k \left(\frac{\rho_0}{\bar{\rho}}\right)^j \le \frac{\mu_0^2 \rho_0 \gamma L(L + \gamma \tilde{c}_2(m))}{2(\bar{\rho} - \rho_0)} \bar{\rho}^k.
\end{equation*}

Under the canonical schedule $\rho_0 = 1 - \gamma \alpha_{\mathrm{PL}}$, the denominator is precisely $\bar{\rho} - \rho_0 = \frac{\gamma \alpha_{\mathrm{PL}}}{2}$, which cancels the factor $\frac{\gamma}{2}$ in the numerator:
\begin{equation*}
    \frac{\mu_0^2 \rho_0 \gamma L(L + \gamma \tilde{c}_2(m))}{2(\bar{\rho} - \rho_0)} = (1 - \gamma \alpha_{\mathrm{PL}}) \mu_0^2 \left( \frac{L^2}{\alpha_{\mathrm{PL}}} + \frac{\gamma L \tilde{c}_2(m)}{\alpha_{\mathrm{PL}}} \right) \le \mu_0^2 \left( \frac{L^2}{\alpha_{\mathrm{PL}}} + \frac{\gamma L \tilde{c}_2(m)}{\alpha_{\mathrm{PL}}} \right).
\end{equation*}

Applying this bound in~\eqref{eq:unroll_exp} gives

\begin{equation*}
\mathbb E\left[F(\theta_{k+1}) - F(\theta^\star)\right] \le \left(\mathbb E\left[F(\theta_1) - F(\theta^\star)\right] + \mu_0^2\left(\frac{L^2}{\alpha_{\mathrm{PL}}} + \frac{\gamma L \tilde c_2(m)}{\alpha_{\mathrm{PL}}}\right)\right)\bigl(1 - \frac{\gamma \alpha_{\mathrm{PL}}}{2}\bigr)^k
\end{equation*}
\end{proof}

\begin{proof}[\textbf{Proof of Corollary~\ref{cor:pl_optimal_step}}]
The optimal step size $\gamma = \frac{\alpha_{\mathrm{PL}}}{2L\mathcal{L}(m)}$ minimizes the quadratic contraction factor $\gamma \mapsto 1 - \gamma \alpha_{\mathrm{PL}} + L\gamma^2\mathcal{L}(m)$, yielding the optimal contraction rate $1 - \frac{\alpha_{\mathrm{PL}}^2}{4L\mathcal{L}(m)}$.

Substituting $\gamma = \frac{\alpha_{\mathrm{PL}}}{2L\mathcal{L}(m)}$ into the noise coefficient appearing in Theorem~\ref{thm:pl_convergence}, we observe that:
\begin{equation*}
    \frac{\gamma L \tilde{c}_2(m)}{\alpha_{\mathrm{PL}}} = \frac{\alpha_{\mathrm{PL}}}{2L\mathcal{L}(m)} \cdot \frac{L \tilde{c}_2(m)}{\alpha_{\mathrm{PL}}} = \frac{\tilde{c}_2(m)}{2\mathcal{L}(m)}.
\end{equation*}
Injecting this into the bounds for constant $\mu$ and decaying $\mu_k$ of Theorem~\ref{thm:pl_convergence} directly yields the stated results.
\end{proof}

\subsection{Optimal Query Complexity across Optimization Landscapes}
\label{sec:opt_query_complexity_proofs}

We prove Theorem~\ref{thm:query_complexity} separately for convex objectives and, through a common lemma, for strongly convex and PL objectives.

\begin{proof}[\textbf{Proof of Theorem~\ref{thm:query_complexity} for Convex Functions}]
\label{query_cvx_function}

From Corollary~\ref{cor_1}, the required number of iterations $k_m$ to reach an $\varepsilon$-precision ($\varepsilon > 0$) is given by:
\begin{equation*}
    k_m = \frac{1}{\varepsilon} \left[2\mathcal{L}(m) R^2 + \frac{\tilde{c}_2(m)}{2\mathcal{L}(m)} \|\mu\|_2^2 + 2L R \|\mu\|_1 \right],
\end{equation*}
where $\mathcal{L}(m) = c_1(m) + \frac{(1+\beta)(d-1)\Les}{m}$ and $\tilde{c}_2(m) = c_2(m) + \frac{K_2}{m}$ with $K_2 \defeq \left(1 + \frac{1}{\beta}\right)\frac{d^2 L_{\max}^2}{4} > 0$.

In order to minimize the total query complexity $\mathrm{NFE}(m, \varepsilon) = 2m k_m$, we seek the optimal batch size $\displaystyle m^\star = \operatorname*{arg\,min}_{m \in \{1, \dots, n\}} (m \times k_m)$. Multiplying $k_m$ by $m$ and using $m\mathcal{L}(m) = D\Les + (m-1)\frac{nL - \Les}{n-1}$ (Lemma~\ref{lem:5}) yields the exact expression:
\begin{align*}
    m k_m &= \frac{1}{\varepsilon}\left[2 m \mathcal{L}(m) R^2 + 2m L R \|\mu\|_1 + \frac{\|\mu\|_2^2}{2}\frac{m \tilde{c}_2(m)}{\mathcal{L}(m)}\right] \\[1ex]
    &= \frac{1}{\varepsilon}\Biggl[2\frac{n(\Les - L)}{n - 1}R^2 + 2(1+\beta)(d-1)\Les R^2 \\
    &\qquad + 2\frac{R^2}{n - 1}m(nL - \Les) + 2m L R \|\mu\|_1 + \frac{\|\mu\|_2^2}{2}P(m)\Biggr],
\end{align*}
where $P(m) \defeq \frac{m \tilde{c}_2(m)}{\mathcal{L}(m)}$. We decompose the bracketed expression as $\text{(a)} + \text{(b)} + \text{(c)}$, where:
\[
\begin{cases}
\text{(a)} := 2\dfrac{n}{n-1}(\Les - L)R^2 + 2(1+\beta)(d-1)\Les R^2, \\[2ex]
\text{(b)} := 2\dfrac{R^2}{n-1} m(nL - \Les) + 2m L R \|\mu\|_1, \\[2ex]
\text{(c)} := \dfrac{\|\mu\|^2_2}{2}P(m), \quad \text{with } P(m) = \dfrac{A m^2 + B_0 m}{C m + D_0}.
\end{cases}
\]
Indeed, $m\tilde{c}_2(m) = \frac{\Les L(n-m) + L^2n(m-1)}{n-1} + K_2 = \frac{Am + B_0}{n-1}$ and $m\mathcal{L}(m) = \frac{Cm + D_0}{n-1}$, with
\begin{align*}
    A &= L(nL - \Les), & B_0 &= nL(\Les - L) + (n - 1)K_2, \\
    C &= nL - \Les, & D_0 &= n(\Les - L) + (n - 1)(1+\beta)(d-1)\Les.
\end{align*}
By Lemma~\ref{lem:Les}, $L \le \Les \le nL$, so that $A \ge 0$, $C \ge 0$, $B_0 > 0$ and, since $d \ge 2$, $D_0 > 0$.

Term (a) is independent of $m$. Term (b) is a linear function of $m$ with slope $2\frac{R^2}{n-1}(nL - \Les) + 2 L R \|\mu\|_1 > 0$, hence it is strictly increasing on $[1, n]$. Finally,
\begin{equation*}
    P'(m) = \frac{(2Am + B_0)(Cm + D_0) - (Am^2 + B_0 m)C}{(Cm + D_0)^2} = \frac{A C m^2 + 2 A D_0 m + B_0 D_0}{(Cm + D_0)^2} > 0
\end{equation*}
for all $m \in [1, n]$, since $A, C \ge 0$ and $B_0 D_0 > 0$. Hence term (c) is strictly increasing as well, and so is $\mathrm{NFE}_{\mathrm{cvx}}(\cdot, \varepsilon) = \frac{2}{\varepsilon}\left[\text{(a)} + \text{(b)} + \text{(c)}\right]$ on $[1, n]$. Its minimum over $\{1, \dots, n\}$ is therefore uniquely attained at $m^\star = 1$.
\end{proof}

In both the strongly convex and non-convex Polyak--\L{}ojasiewicz (PL) regimes, the iteration complexity is governed by a geometric contraction factor $1 - \frac{a}{\mathcal{L}(m)}$, where $a > 0$ is a landscape-dependent curvature constant satisfying $a \le \frac{L}{2} \le \frac{\mathcal{L}(m)}{2}$. Rather than repeating the analytical study for each landscape, we first establish a unified lemma characterizing the parametric query function:
\begin{equation*}
    \Phi : (a, m) \longmapsto \Phi(a, m) \defeq \frac{m}{-\log\left(1 - \frac{a}{\mathcal{L}(m)}\right)},
\end{equation*}
and then deduce both Theorem~\ref{thm:query_complexity} (Parts~2 and~3) and Proposition~\ref{prop:asymmetry-regret} by applying it at $a = a_{\mathrm{sc}}$ and $a = a_{\mathrm{PL}}$ respectively.

\begin{lemma}[Parametric Analysis of the Query Function $\Phi$]
\label{lem:master_phi}
Fix $n \ge 2$, $d \ge 2$, $\beta > 0$, and smoothness constants $0 < L \le \Les \le nL$. Recall that for $t \in [1, n]$,
\begin{equation*}
    \mathcal{L}(t) = B + \frac{D \Les - B}{t}, \qquad \text{with } D \defeq 1 + (1+\beta)(d-1) > 1 \quad \text{and} \quad B \defeq \frac{nL - \Les}{n-1} \in [0, L].
\end{equation*}
For any contraction parameter $a \in (0, L/2]$, define the effective condition number $\kappa_a \defeq \frac{L}{2a} \ge 1$ and the query function:
\begin{equation}
\label{eq:phi_master_lemma}
    \Phi : (0, L/2] \times [1, n] \longrightarrow (0, +\infty), \qquad (a, t) \longmapsto \Phi(a, t) \defeq \frac{t}{-\log\left(1 - \frac{a}{\mathcal{L}(t)}\right)}.
\end{equation}
Then, for every fixed $a \in (0, L/2]$, the function $t \mapsto \Phi(a, t)$ satisfies the following properties:
\begin{enumerate}
    \item \emph{Two-sided bounds.} For every $m \in \{1, \dots, n\}$, letting $X_m(a) \defeq \frac{a}{\mathcal{L}(m)} \in (0, 1/2]$ and $S_m = D \Les + (m - 1)B$ as in~\eqref{eq:affine_mLm}, we have:
    \begin{equation}
    \label{eq:phi_sandwich_lemma}
        \frac{S_m}{a} - \frac{m}{2 - X_m(a)} \le \Phi(a, m) \le \frac{S_m}{a} - \frac{m}{2} < \frac{S_m}{a}.
    \end{equation}
    \item \emph{Minimum at the boundary.} The function $t \mapsto \Phi(a, t)$ is quasi-concave on $[1, n]$ and admits no interior local minimum on $(1, n)$. Consequently, its discrete global minimum over $\{1, \dots, n\}$ is always attained at the boundary:
    \begin{equation*}
        \operatorname*{arg\,min}_{m \in \{1, \dots, n\}} \Phi(a, m) \subset \{1, n\}.
    \end{equation*}
    \item \emph{Thresholds.}
    \begin{enumerate}
        \item[(a)] The inequality $\Phi(a, 1) < \Phi(a, n)$ (so that, by item~(2), $m^\star = 1$ is the unique minimizer) holds whenever
        \begin{equation}
        \label{eq:phi_m1_threshold_lemma}
            \frac{\Les}{nL} \le 1 - \frac{n - 1}{4n\kappa_a}\left(1 + \frac{n}{(n - 1)(2 D \kappa_a - 1)}\right).
        \end{equation}
        \item[(b)] If $B \le \frac{a}{2}$, equivalently $\frac{\Les}{nL} \ge 1 - \frac{n-1}{4n\kappa_a}$, then $t \mapsto \Phi(a, t)$ is decreasing on $[1, n]$; in particular $\operatorname*{arg\,min}_{m \in \{1,\dots,n\}} \Phi(a, m) = \{n\}$.
    \end{enumerate}
    \item \emph{Overhead of $m = n$.} For all $L \le \Les \le nL$,
    \begin{equation}
    \label{eq:phi_regret_mn_lemma}
        \frac{\Phi(a, n)}{\Phi(a, 1)} \ge \left(1 + \frac{(n - 1)B}{D \Les}\right)\left(1 + \frac{1}{2(2\kappa_a - 1)}\right)^{-1}.
    \end{equation}
\end{enumerate}
\end{lemma}

\begin{proof}[\textbf{Proof of Lemma~\ref{lem:master_phi}}]
Fix $a \in (0, L/2]$ and $\kappa_a = \frac{L}{2a} \ge 1$. Since $\mathcal{L}(t) \ge c_1(n) = L$, we have $X_t(a) \defeq \frac{a}{\mathcal{L}(t)} \le \frac{a}{L} = \frac{1}{2\kappa_a} \le \frac{1}{2}$ for all $t \in [1, n]$.

For any $X \in (0, 1)$, comparing the power series $-\log(1 - X) = \sum_{k=1}^{\infty} \frac{X^k}{k}$ term by term with $\frac{1}{2^{k-1}} \le \frac{1}{k} \le \frac{1}{2}$ for all $k \ge 2$ gives $\frac{2X}{2 - X} \le -\log(1 - X) \le \frac{X(2 - X)}{2(1 - X)}$. Taking reciprocals yields
\begin{equation*}
    \frac{1}{X} - \frac{1}{2 - X} = \frac{2(1 - X)}{X(2 - X)} \le \frac{1}{-\log(1 - X)} \le \frac{2 - X}{2X} = \frac{1}{X} - \frac{1}{2} < \frac{1}{X}.
\end{equation*}
Multiplying this double inequality at $X = X_m(a) = \frac{a}{\mathcal{L}(m)}$ by $m$ and using $\frac{m}{X_m(a)} = \frac{m\mathcal{L}(m)}{a} = \frac{D \Les + (m - 1)B}{a}$ yields~\eqref{eq:phi_sandwich_lemma}.

Write $\mathcal{L}(t) = B + \frac{\tilde{a}}{t}$ with $\tilde{a} = D \Les - B = \frac{n(\Les - L)}{n - 1} + (1+\beta)(d-1)\Les > 0$, and let $u(t) \defeq \log(1 - X_t(a)) < 0$, so that $\Phi(a, t) = -\frac{t}{u(t)}$. Differentiating with respect to $t \in [1, n]$ gives
\begin{equation*}
    \partial_t \Phi(a, t) = -\frac{u(t) - t u'(t)}{u(t)^2}, \qquad \text{where} \qquad u(t) - t u'(t) = \log(1 - X_t(a)) + X_t(a)\frac{1 - \frac{B}{a}X_t(a)}{1 - X_t(a)}.
\end{equation*}
Let $\bar c \defeq \frac{B}{a}$ and $h(X) \defeq \log(1 - X) + X\frac{1 - \bar c X}{1 - X}$, so that $u(t) - tu'(t) = h(X_t(a))$. Its derivative $h'(X) = \frac{X(1 - 2\bar c + \bar c X)}{(1 - X)^2}$ changes sign at most once on $(0, 1)$, from negative to positive. Since $h(0) = 0$, $h$ itself changes sign at most once on $(0,1)$, from negative to positive. As $t \mapsto X_t(a)$ is increasing, $\partial_t \Phi(a, t)$ can change sign at most once on $[1, n]$, from positive to negative. Consequently, $t \mapsto \Phi(a, t)$ is quasi-concave on $[1, n]$ and admits no interior local minimum on $(1, n)$, which implies $\arg\min_{m \in \{1, \dots, n\}} \Phi(a, m) \subset \{1, n\}$.

If moreover $\bar c \le \frac12$, then $1 - 2\bar c + \bar cX > 0$ for all $X \in (0, 1)$, so that $h$ is increasing on $(0,1)$; since $h(0) = 0$, we get $h > 0$ on $(0,1)$, hence $\partial_t \Phi(a, t) = -h(X_t(a))/u(t)^2 < 0$ on $[1, n]$, which proves item~(3b). The equivalence in~(3b) follows from $B \le \frac a2 \iff nL - \Les \le \frac{(n-1)a}{2}$ and $\frac{a}{2L} = \frac{1}{4\kappa_a}$.

We now prove the single-sample optimality threshold, item~(3a). By item~(2), $\Phi(a, 1) \le \Phi(a, n)$ (and thus $m^\star = 1$) holds if and only if
\begin{equation*}
    n\log\left(1 - \frac{a}{\mathcal{L}(1)}\right) \le \log\left(1 - \frac{a}{\mathcal{L}(n)}\right).
\end{equation*}
Setting $\nu_n \defeq \frac{(1+\beta)(d-1)\Les}{n} = \frac{(D - 1)\Les}{n} > 0$ (so $n\nu_n = (D - 1)\Les$, $\mathcal{L}(1) = n\nu_n + \Les = D \Les$, and $\mathcal{L}(n) = \nu_n + L$), this condition is equivalent to
\begin{equation*}
    n\nu_n\log\left(1 - \frac{a}{n\nu_n + \Les}\right) \le \nu_n\log\left(1 - \frac{a}{\nu_n + L}\right).
\end{equation*}
For any constant $c > a$, define $\psi_c(u) \defeq u\log\left(1 - \frac{a}{u + c}\right)$ for $u \ge 0$, and let $\varphi(u) \defeq \psi_L(u)$. Differentiating twice gives
\begin{equation*}
    \psi_c'(u) = \log\left(1 - \frac{a}{u + c}\right) + \frac{au}{(u + c)(u + c - a)}, \qquad
    \psi_c''(u) = \frac{a\left[(2c - a)u + 2c(c - a)\right]}{(u + c)^2(u + c - a)^2} > 0.
\end{equation*}
Since $\psi_c$ is strictly convex on $\mathbb{R}_+$ and $\lim_{u \to +\infty} \psi_c'(u) = 0$, we have $\psi_c'(u) < 0$ for all $u \ge 0$, so $u \mapsto \psi_c(u)$ is decreasing on $\mathbb{R}_+$ from $0$ to $-a$. Therefore:
\begin{itemize}
    \item The left-hand side $\Gamma(\Les) \defeq \psi_{\Les}(n\nu_n) = (D - 1)\Les\log\left(1 - \frac{a}{D \Les}\right) < 0$ is constant in $n$;
    \item Since $n \mapsto \nu_n = \frac{(D - 1)\Les}{n}$ is decreasing and $\varphi$ is decreasing, the right-hand side $\tilde{\varphi}(n) \defeq \varphi(\nu_n)$ is increasing in $n$, with $\lim_{n \to +\infty} \tilde{\varphi}(n) = 0$ and $\tilde{\varphi}\left(\frac{\Les}{L}\right) = (D - 1)L\log\left(1 - \frac{a}{D L}\right) = \Gamma(L) \le \Gamma(\Les)$.
\end{itemize}
When $\Les = L$, $\tilde{\varphi}(1) = \Gamma(L) = \Gamma(\Les)$, so $\psi_{\Les}(n\nu_n) \le \tilde{\varphi}(n)$ for all $n \ge 1$. When $\Les > L$, since $z \mapsto \Gamma(z)$ is increasing, there exists a unique threshold $n^\star > \frac{\Les}{L}$ such that $\tilde{\varphi}(n^\star) = \Gamma(\Les)$, and $\Phi(a, 1) \le \Phi(a, n)$ holds if and only if $n \ge n^\star$.

To obtain an explicit sufficient condition for $n \ge n^\star$, we apply the standard two-sided logarithmic inequality $-z - \frac{z^2}{2(1 - z)} < \log(1 - z) < -z - \frac{z^2}{2}$ ($z \in (0, 1)$), whose inequalities are strict, to $\psi_{\Les}(n\nu_n)$ at $z_1 = \frac{a}{n\nu_n + \Les}$ and to $\tilde{\varphi}(n)$ at $z_2 = \frac{a}{\nu_n + L}$:
\begin{align*}
    \psi_{\Les}(n\nu_n) &< -\frac{an\nu_n}{n\nu_n + \Les} - \frac{a^2 n\nu_n}{2(n\nu_n + \Les)^2}, \\
    \tilde{\varphi}(n) &> -\frac{a\nu_n}{\nu_n + L} - \frac{a^2 \nu_n}{2(\nu_n + L)(\nu_n + L - a)}.
\end{align*}
Hence the strict inequality $\psi_{\Les}(n\nu_n) < \tilde{\varphi}(n)$ holds as soon as the right-hand side of the first line is at most that of the second, which, after dividing by $a\nu_n > 0$ and multiplying by $(n\nu_n + \Les)(\nu_n + L) > 0$, reads
\begin{equation}
\label{eq:suff_cond_nL_proof}
    nL - \Les \ge \frac{a}{2}\left(\frac{n\nu_n + \Les}{\nu_n + L - a} - \frac{n(\nu_n + L)}{n\nu_n + \Les}\right).
\end{equation}
Since $nL \ge \Les$, we have $-\frac{n(\nu_n + L)}{n\nu_n + \Les} \le -1$. Moreover, using $a = \frac{L}{2\kappa_a}$ and $\kappa_a \ge 1$, we have $L - a = \left(1 - \frac{1}{2\kappa_a}\right)L \ge \left(1 - \frac{1}{2\kappa_a}\right)\frac{\Les}{n}$, so that
\begin{equation*}
    \nu_n + L - a \ge \frac{\Les}{n}\left(D - \frac{1}{2\kappa_a}\right) > 0 \implies \frac{n\nu_n + \Les}{\nu_n + L - a} \le \frac{n D}{D - \frac{1}{2\kappa_a}} = n\left(1 + \frac{1}{2 D \kappa_a - 1}\right).
\end{equation*}
Substituting these two bounds into~\eqref{eq:suff_cond_nL_proof} shows that $\Phi(a, 1) < \Phi(a, n)$ holds whenever
\begin{equation*}
    nL - \Les \ge \frac{a}{2}(n - 1)\left(1 + \frac{n}{(n - 1)(2 D \kappa_a - 1)}\right),
\end{equation*}
which rearrangements in $n$ and division by $nL$ (with $\frac{a}{2L} = \frac{1}{4\kappa_a}$) show to be equivalent to~\eqref{eq:phi_m1_threshold_lemma}.

We now prove item~(4). Multiplying numerator and denominator by $\nu_n = \frac{(D - 1)\Les}{n}$ gives $\frac{\Phi(a, n)}{\Phi(a, 1)} = \frac{-\Gamma(\Les)}{-\tilde{\varphi}(n)}$. Applying $-\log(1-u) > u$ at $u = \frac{a}{D\Les}$ gives $-\Gamma(\Les) > \frac{D - 1}{D}a$. Combining this lower bound with the upper bound $-\tilde{\varphi}(n) = -\nu_n\log\left(1 - \frac{a}{\nu_n + L}\right) \le \frac{a\nu_n}{\nu_n + L}\left(1 + \frac{a}{2(\nu_n + L - a)}\right) \le \frac{D - 1}{D - 1 + n\frac{L}{\Les}} a \left(1 + \frac{1}{2(2\kappa_a - 1)}\right)$ yields~\eqref{eq:phi_regret_mn_lemma} since $\frac{n\frac{L}{\Les} - 1}{D} = \frac{(n - 1)B}{D \Les}$.

\end{proof}

\paragraph{Part 2: Strongly Convex Functions.}
For $\alpha$-strongly convex functions (from Corollary~\ref{cor_2}), achieving an $\varepsilon$-precision requires bounding the entire error:
\begin{equation*}
    \left(1 - \frac{\alpha}{2\mathcal{L}(m)}\right)^{k_m} \mathbb{E}\left[\left\| \theta_1 - \theta^\star\right\|^2\right] + \frac{4L^2}{\alpha^2}\mu^2 + \frac{2\tilde{c}_2(m)}{\alpha \mathcal{L}(m)} \mu^2 \le \varepsilon.
\end{equation*}

\begin{proof}[\textbf{Proof of Theorem~\ref{thm:query_complexity} for Strongly Convex Functions}]
\label{query_sc}

For analyzing complexity, we ensure the total error is bounded by $\varepsilon$ by constraining both the contraction term and the residual neighborhood to be less than $\varepsilon/2$. 

By setting the smoothing parameter $\mu$ sufficiently small such that the residual term from Corollary~\ref{cor_2} satisfies $\mu^2\left[\frac{4L^2}{\alpha^2} + \frac{2\tilde{c}_2(m)}{\alpha \mathcal{L}(m)} \right] \le \varepsilon/2$, the required number of iterations $k_m$ is determined by driving the exponential decay term below $\varepsilon/2$:

\begin{equation*}
    \left(1 - \frac{\alpha}{2\mathcal L(m)}\right)^{k_m} \mathbb{E}\left[\left\| \theta_1 - \theta^\star\right\|^2\right] = \frac{\varepsilon}{2}
    \implies k_m = \frac{C_\varepsilon^{\mathrm{sc}}}{-\log\left(1 - \frac{\alpha}{2\mathcal{L}(m)}\right)},
\end{equation*}
where $C_\varepsilon^{\mathrm{sc}} \defeq \log\left(\frac{2\mathbb{E}\|\theta_1 - \theta^\star\|^2}{\varepsilon}\right) > 0$. Setting $a_{\mathrm{sc}} \defeq \frac{\alpha}{2} \in (0, L/2]$ (with $\kappa_{a_{\mathrm{sc}}} = \frac{L}{2a_{\mathrm{sc}}} = \frac{L}{\alpha} = \kappa \ge 1$), the total query complexity writes directly in terms of the query function~\eqref{eq:phi_master_lemma} of Lemma~\ref{lem:master_phi}:
\begin{equation*}
    \mathrm{NFE}_{\mathrm{sc}}(m, \varepsilon) = 2m k_m = 2 C_\varepsilon^{\mathrm{sc}} \, \Phi(a_{\mathrm{sc}}, m).
\end{equation*}
Applying Lemma~\ref{lem:master_phi} at $a = a_{\mathrm{sc}} = \frac{\alpha}{2}$ and $\kappa_a = \kappa$ immediately yields:
\begin{itemize}
    \item By Lemma~\ref{lem:master_phi}(1), the upper bound $\mathrm{NFE}_{\mathrm{sc}}(m, \varepsilon) \le \frac{4\left[D \Les + (m - 1)B\right]}{\alpha} C_\varepsilon^{\mathrm{sc}}$ on the query complexity~\eqref{eq:nfe_sc_exact};
    \item By Lemma~\ref{lem:master_phi}(2), the minimum at the boundaries $\arg\min_{m \in \{1, \dots, n\}} \mathrm{NFE}_{\mathrm{sc}}(m, \varepsilon) \subset \{1, n\}$;
    \item By Lemma~\ref{lem:master_phi}(3a), the single-sample optimality condition~\eqref{eq:m1_condition_main} guaranteeing $m^\star = 1$;
    \item By Lemma~\ref{lem:master_phi}(3b) at $a = \frac{\alpha}{2}$, the decrease of $\mathrm{NFE}_{\mathrm{sc}}(\cdot, \varepsilon)$ and $m^\star = n$ whenever $B \le \frac{\alpha}{4}$. \qedhere
\end{itemize}
\end{proof}

\paragraph{Part 3: Non-Convex Polyak--\L{}ojasiewicz (PL) Functions.}
We now establish the query complexity upper bound and batch-size optimality under the non-convex PL condition by applying Lemma~\ref{lem:master_phi} at $a = a_{\mathrm{PL}}$.

\begin{proof}[\textbf{Proof of Theorem~\ref{thm:query_complexity} for Non-Convex (PL) Functions}]
\label{query_pl}
By Corollary~\ref{cor:pl_optimal_step}, setting the constant smoothing parameter $\mu > 0$ sufficiently small such that the bias-induced residual satisfies $\mu^2 \left( \frac{L^2}{\alpha_{\mathrm{PL}}} + \frac{\tilde{c}_2(m)}{2\mathcal{L}(m)} \right) \le \frac{\varepsilon}{2}$, driving the expected suboptimality $\mathbb{E}[F(\theta_k) - F(\theta^\star)]$ below $\varepsilon$ reduces to driving the geometric contraction below $\varepsilon/2$:
\begin{equation*}
    \left(1 - \frac{\alpha_{\mathrm{PL}}^2}{4L\mathcal{L}(m)}\right)^{k_m} \mathbb{E}\left[F(\theta_1) - F(\theta^\star) \right] = \frac{\varepsilon}{2}
    \implies k_m = \frac{C_\varepsilon^{\mathrm{PL}}}{-\log\left(1 - \frac{\alpha_{\mathrm{PL}}^2}{4L\mathcal{L}(m)}\right)},
\end{equation*}
where $C_\varepsilon^{\mathrm{PL}} \defeq \log\left(\frac{2\mathbb{E}\left[F(\theta_1) - F(\theta^\star) \right]}{\varepsilon}\right) > 0$. Setting $a_{\mathrm{PL}} \defeq \frac{\alpha_{\mathrm{PL}}^2}{4L} \in (0, L/4] \subset (0, L/2]$ and $\kappa_{\mathrm{PL}} \defeq \kappa_{a_{\mathrm{PL}}} = \frac{L}{2a_{\mathrm{PL}}} = \frac{2L^2}{\alpha_{\mathrm{PL}}^2} \ge 2$, the query complexity is given by:
\begin{equation}
\label{eq:nfe_pl_exact_proof}
    \mathrm{NFE}_{\mathrm{PL}}(m, \varepsilon) = 2m k_m = \frac{2m C_\varepsilon^{\mathrm{PL}}}{-\log\left(1 - \frac{\alpha_{\mathrm{PL}}^2}{4L\mathcal{L}(m)}\right)} = 2 C_\varepsilon^{\mathrm{PL}} \, \Phi(a_{\mathrm{PL}}, m).
\end{equation}

Applying Lemma~\ref{lem:master_phi}(1) (Eq.~\eqref{eq:phi_sandwich_lemma}, which uses $-\log(1 - X) \ge X$ for $X = \frac{a_{\mathrm{PL}}}{\mathcal{L}(m)}$) at $a = a_{\mathrm{PL}} = \frac{\alpha_{\mathrm{PL}}^2}{4L}$ and multiplying by $2 C_\varepsilon^{\mathrm{PL}}$ immediately yields the following non-asymptotic upper bound on the query complexity~\eqref{eq:nfe_pl_exact}:
\begin{align*}
    \mathrm{NFE}_{\mathrm{PL}}(m, \varepsilon) &\le 2 C_\varepsilon^{\mathrm{PL}}\left(\frac{D \Les + (m - 1)B}{a_{\mathrm{PL}}} - \frac{m}{2}\right) \\
    &< \frac{8L\left[D \Les + (m - 1)B\right]}{\alpha_{\mathrm{PL}}^2}\log\left(\frac{2\mathbb E\left[F(\theta_1) - F(\theta^\star)\right]}{\varepsilon}\right).
\end{align*}

Since $a_{\mathrm{PL}} \in (0, L/2]$, Lemma~\ref{lem:master_phi} applies directly at $a = a_{\mathrm{PL}}$, with $\kappa_{a_{\mathrm{PL}}} = \kappa_{\mathrm{PL}}$, and establishes:
\begin{enumerate}
    \item The minimum at the boundaries: By Lemma~\ref{lem:master_phi}(2), $\arg\min_{m \in \{1, \dots, n\}} \mathrm{NFE}_{\mathrm{PL}}(m, \varepsilon) = \arg\min_{m} \Phi(a_{\mathrm{PL}}, m) \subset \{1, n\}$.
    \item Threshold: By Lemma~\ref{lem:master_phi}(3a), $\mathrm{NFE}_{\mathrm{PL}}(1, \varepsilon) \le \mathrm{NFE}_{\mathrm{PL}}(n, \varepsilon)$ (and thus $m^\star = 1$) holds whenever condition~\eqref{eq:phi_m1_threshold_lemma} holds at $\kappa_a = \kappa_{\mathrm{PL}}$, that is, whenever~\eqref{eq:m1_condition_pl} holds.
    \item Full batch: By Lemma~\ref{lem:master_phi}(3b) at $a = a_{\mathrm{PL}}$, $\mathrm{NFE}_{\mathrm{PL}}(\cdot, \varepsilon)$ is decreasing and $m^\star = n$ whenever $B \le \frac{a_{\mathrm{PL}}}{2} = \frac{\alpha_{\mathrm{PL}}^2}{8L}$.
\end{enumerate}
\end{proof}

\begin{proof}[\textbf{Proof of Proposition~\ref{prop:asymmetry-regret}}]
In items~1--3, we fix an arbitrary $a \in (0, L/2]$, let $\kappa_a \defeq \frac{L}{2a} \ge 1$ and $c \defeq \frac{a}{DL} = \frac{1}{2D\kappa_a}$, and prove the corresponding statements for the query function $\Phi(a, \cdot)$; we deduce the statements on the NFE at the end.

\begin{enumerate}
    \item Recall $S_m = m\mathcal{L}(m)$ and $m\mathcal L(m)=D\Les+(m-1)B.$ 
We have the following relation
\[
    (m-1)B-(mL-\Les)
    =\frac{n-m}{n-1}(\Les-L)\ge0,
\]
Moreover, since $B \geq 0$, we have, for every $t\in[0,1]$,
\[
    (m-1)B
    \ge\max\{0,mL-\Les\}
    \ge\frac{ta}{L}(mL-\Les).
\]
Since $c=a/(DL)$, it follows that
\[
    m\mathcal L(m)-tam
    \ge D\Les(1-tc).
\]
Define the increasing function
\[
    \psi(z)
    \defeq
    \frac{-\log(1-z)}{z}
    =
    \int_0^1\frac{dt}{1-tz},
    \qquad z\in(0,1).
\] 
For any $m \in \{1,\dots,n\}$, we have
\begin{align*}
    \Phi(a,m)
    &=
    -\frac{m}{\log\left(1-\frac{am}{S_m}\right)} =
    \left(a\int_0^1\frac{dt}{S_m-tam}\right)^{-1}.
\end{align*}
Now, using the relation $\Les\le nL$, we obtain
\begin{align*}
    \frac{\Phi(a,1)}{\Phi(a,m)} ~
    &= ~
    \frac{
        \displaystyle\int_0^1
        \frac{dt}{m\mathcal L(m)-tam}
    }{
        \displaystyle\int_0^1
        \frac{dt}{D\Les-ta}
    } ~\le~
    \frac{
        \displaystyle\int_0^1
        \frac{dt}{1-tc}
    }{
        \displaystyle\int_0^1
        \frac{dt}{1-tc/n}
    } ~=~
    \frac{-\log(1-c)}
    {-n\log(1-c/n)}.
\end{align*}
Taking the maximum over $m\in\{1,\dots,n\}$
yields
\begin{equation}
\label{eq:finite_n_bound_phi}
    \frac{\Phi(a,1)}
    {\displaystyle\min_{1\le m\le n}
    \Phi(a,m)}
    \le
    \frac{-\log(1-c)}
    {-n\log(1-c/n)}.
\end{equation}

\item (Sharpness) 
Consider the interpolating quadratic instance
\[
    f_1(\theta)
    =
    \frac n2
    (\theta-\theta^\star)^\top
    H(\theta-\theta^\star),
    \qquad
    f_i(\theta)=0,\quad i\ge2,
\]
where $H\in\mathbb{R}^{d\times d}$ is symmetric positive
definite with smallest eigenvalue $\alpha>0$
and largest eigenvalue $L$.

Then
\[
    F(\theta)
    =
    \frac12
    (\theta-\theta^\star)^\top
    H(\theta-\theta^\star)
\]
is $\alpha$-strongly convex and $L$-smooth.
Furthermore,
\[
    \Les
    =
    n\sup_{v\ne0}
    \frac{v^\top H^2v}{v^\top Hv}
    =
    nL.
\]
Hence $B=0$ and
\[
    \mathcal L(m)=\frac{DnL}{m}.
\]
Consequently,
\[
    \Phi(a,m)
    =
    \frac{m}{-\log(1-cm/n)}
    =
    \frac{n}{c\psi(cm/n)}.
\]
Since $\psi$ is strictly increasing,
$\Phi(a,m)$ is strictly decreasing in $m$.
Thus $m^\star=n$, and
\[
    \frac{\Phi(a,1)}{\Phi(a,n)}
    =
    \frac{\psi(c)}{\psi(c/n)}.
\]
Since $-\log(1-c)=c\,\psi(c)$ and $-n\log(1-c/n)=c\,\psi(c/n)$, this ratio coincides with the right-hand side of~\eqref{eq:finite_n_bound_phi}, so that equality holds in~\eqref{eq:finite_n_bound_phi}, for every $n \ge 2$ and every $a \in (0, L/2]$.

\item (Asymptotic expansion)
Using $\psi(z)
    =
    1+\frac z2
    +\mathcal O(z^2),$
we obtain
\[
    \frac{\psi(c)}{\psi(c/n)}
    =
    1+\frac{n-1}{2n}c
    +\mathcal O(c^2).
\]
Substituting $c=1/(2D\kappa_a)$ gives
\[
    \frac{\psi(c)}{\psi(c/n)}
    =
    1+\frac{n-1}{4nD\kappa_a}
    +\mathcal O\left(
        \frac{1}{D^2\kappa_a^2}
    \right).
\]
Finally, since $a \le \frac L2$ and $D \ge d$,
\begin{equation*}
    \frac{n-1}{4nD\kappa_a} \le \frac{c}{2} = \frac{a}{2DL} \le \frac{1}{4D} \le \frac{1}{4d}.
\end{equation*}

For the non-asymptotic bound, since $-\log(1-c) = \sum_{k\ge1}\frac{c^k}{k} \le c + \frac12\sum_{k\ge2}c^k = c + \frac{c^2}{2(1-c)}$, we have $\psi(c) \le 1 + \frac{c}{2(1-c)} = 1 + \frac{1}{2(2D\kappa_a-1)}$. Moreover, $\psi(c/n) \ge 1$, and the right-hand side of~\eqref{eq:finite_n_bound_phi} equals $\frac{\psi(c)}{\psi(c/n)}$, so it is at most $1 + \frac{1}{2(2D\kappa_a-1)}$. Finally, $D \ge d$ and $\kappa_a \ge 1$ give $2D\kappa_a - 1 \ge 2d - 1$.
\end{enumerate}
In particular, take $a = \frac{L}{2\kobj}$, that is, $a = a_{\mathrm{sc}}$ in the strongly convex case and $a = a_{\mathrm{PL}}$ in the PL case, so that $\kappa_a = \kobj$. By~\eqref{eq:nfe_sc_exact} (resp.~\eqref{eq:nfe_pl_exact}), $\NFE(m,\varepsilon) = 2C_\varepsilon\Phi(a,m)$, where $C_\varepsilon = C_\varepsilon^{\mathrm{sc}}$ (resp.~$C_\varepsilon^{\mathrm{PL}}$) does not depend on $m$, so that ratios of NFE are ratios of $\Phi(a,\cdot)$. Hence~\eqref{eq:finite_n_bound_phi} gives~\eqref{eq:finite_n_bound}, which proves item~1, and item~3 follows. For item~2, the instance above is $\alpha$-strongly convex, hence $\alpha$-PL, so that equality holds in~\eqref{eq:finite_n_bound} for every strongly convex condition number, and for the PL effective condition numbers realized by these quadratic instances.
Now, the cost of choosing $m = n$ when $m^\star = 1$ is given by Lemma~\ref{lem:master_phi}(4). The multiplicative ratio $\frac{\mathrm{NFE}(n, \varepsilon)}{\mathrm{NFE}(1, \varepsilon)} = \frac{\Phi(a, n)}{\Phi(a, 1)}$ satisfies~\eqref{eq:phi_regret_mn_lemma}, yielding~\eqref{eq:regret_ratio_mn}.
For the last claim, note that $\upsilon \le \frac12$ since $\kappa_{\mathrm{obj}} \ge 1$. If $\chi \le 1$, then $\upsilon \le \frac\chi2$ gives $\frac{1+\chi}{1+\upsilon} \ge \frac{1+\chi}{1+\chi/2} \ge 1 + \frac\chi3$, the last inequality being equivalent to $\chi \le 1$. If $\chi \ge 1$, then $\frac{1+\chi}{1+\upsilon} \ge \frac{2(1+\chi)}{3} \ge 1 + \frac\chi3$. Finally, if $\Les \le \frac{nL}{2}$, then $nL - \Les \ge \frac{nL}{2}$, so that $\chi \ge \frac{nL}{2D\Les}$, and $D \le (1+\beta)d$ gives $\chi = \Omega\left(\frac nd\cdot\frac{L}{\Les}\right)$.
\end{proof}

\begin{proof}[\textbf{Proof of Proposition~\ref{prop:negative_B}}]
Using the identity
\[
    -\log(1-x)
    =x\int_0^1\frac{dt}{1-tx},
    \qquad x\in(0,1),
\]
we obtain the integral representation
\[
    \frac{1}{\Phi(a,m)}
    =
    a\int_0^1\frac{dt}{S_m-tam}.
\]
Since $B<0$, the denominator
\[
    S_m-tam
    =D\Les-B+m(B-ta)
\]
is strictly decreasing in $m$ for every
$t\in[0,1]$. Consequently,
$m\mapsto 1/\Phi(a,m)$ is strictly increasing,
and hence $m\mapsto\Phi(a,m)$ is strictly
decreasing. This proves the first claim.

Furthermore, for every $t\in[0,1]$,
\[
    S_n-tan
    =(D-1)\Les+n(L-ta)
    >(D-1)\Les.
\]
It follows that
\[
    \frac{1}{\Phi(a,n)}
    <
    \frac{a}{(D-1)\Les}.
\]
On the other hand, using
$-\log(1-x)\ge x$, we have
\[
    \Phi(a,1)
    \le \frac{D\Les}{a}.
\]
Combining these two inequalities yields
\[
    \frac{\Phi(a,1)}{\Phi(a,n)}
    <
    \frac{D}{D-1},
\]
which proves the second claim.

Finally, fixing $n,D,L,a$ and letting
$\Les\to+\infty$, the asymptotic equivalence
$-\log(1-x)\sim x$ as $x\to0$ gives
\[
    \Phi(a,1)
    \sim\frac{D\Les}{a},
    \qquad
    \Phi(a,n)
    \sim\frac{(D-1)\Les+nL}{a}.
\]
Therefore,
\[
    \lim_{\Les\to+\infty}
    \frac{\Phi(a,1)}{\Phi(a,n)}
    =\frac{D}{D-1},
\]
establishing the sharpness of the constant.
\end{proof}

\begin{proof}[\textbf{Proof of Corollary~\ref{cor:critical_batch}}]
Recall from~\eqref{eq:affine_mLm} that $S_m = m\mathcal{L}(m) = D \Les + (m-1)B$, so that $\frac{S_m}{S_1} = 1 + \frac{m-1}{m_{\mathrm{crit}}}$ and $\mathrm{NFE}(m,\varepsilon) = 2C_\varepsilon\,\Phi(a,m)$ with $\kappa_a = \kappa_{\mathrm{obj}}$.

We begin with the lower bound. By Lemma~\ref{lem:master_phi}(1) and $X_m(a) \le \frac12$, $\Phi(a,m) \ge \frac{S_m}{a} - \frac{2m}{3}$. Since $\mathcal{L}(m) \ge L = 2\kappa_a a$, we have $S_m \ge 2\kappa_a a m$, hence $\frac{2m}{3} \le \frac{S_m}{3\kappa_a a}$ and $\Phi(a,m) \ge \frac{S_m}{a}\left(1 - \frac{1}{3\kappa_a}\right)$. Combined with $\Phi(a,1) \le \frac{S_1}{a}$, this gives the lower bound.

For the upper bound, let $\Psi(X) \defeq \frac{X}{-\log(1-X)}$ for $X \in (0,1)$. Since $\frac{-\log(1-X)}{X} = \sum_{k \ge 1}\frac{X^{k-1}}{k}$ is increasing, $\Psi$ is decreasing. As $\frac{m}{X_m(a)} = \frac{S_m}{a}$, we have $\Phi(a,m) = \frac{S_m}{a}\,\Psi\left(X_m(a)\right)$ with $X_m(a) = \frac{am}{S_m}$. The map $m \mapsto \frac{m}{S_m}$ is increasing, since $S_m - mB = D\Les - B > 0$. Hence $X_m(a) \ge X_1(a)$, $\Psi(X_m(a)) \le \Psi(X_1(a))$, and $\frac{\Phi(a,m)}{\Phi(a,1)} \le \frac{S_m}{S_1}$.

The particular cases follow from $1 - \frac{1}{3\kobj} \ge \frac23$ and from $1 + \frac{m-1}{m_{\mathrm{crit}}} \le 2$ when $m \le 1 + m_{\mathrm{crit}}$.
\end{proof}

\subsection{Proofs of the Lower Bound}
\label{sec:lower_bound_proofs}

\begin{lemma}\label{lem:hard_es}
On the hard instance~\eqref{eq:hard_instance_def}, $\Les = L_{\max} = \Lambda$.
\end{lemma}

\begin{proof}
Let $V = \sum_{j \ge 2} (\theta - \theta^\star)_j^2$. Since $\nabla f_i(\theta) = H_i(\theta - \theta^\star)$, we have $\frac1n\sum_{i=1}^n\|\nabla f_i(\theta)\|^2 = \alpha^2 (\theta - \theta^\star)_1^2 + \frac{s}{n}\Lambda^2 V$ and $2\left(F(\theta) - F(\theta^\star)\right) = (\theta - \theta^\star)^\top H (\theta - \theta^\star) = \alpha (\theta - \theta^\star)_1^2 + \frac{s\Lambda}{n} V$. As $\alpha \le \Lambda$, the first quantity is at most $\Lambda$ times the second, so that $C = \Lambda$ satisfies~\eqref{eq:es}; moreover $\Lambda \ge \frac{s\Lambda}{n} = L$. Conversely, for $\theta = \theta^\star + e_2$ the ratio of the two quantities equals $\Lambda$, so that no $C < \Lambda$ satisfies~\eqref{eq:es}. Hence $\Les = \Lambda = L_{\max}$.
\end{proof}

\begin{proof}[\textbf{Proof of Proposition~\ref{prop:zo-batching}}]

Since central differences are exact on quadratic functions, for all $\mu > 0$,
\begin{equation*}
    g_{i}^\mu(\theta_k) = d\langle \nabla f_i(\theta_k),U_{i,k}\rangle U_{i,k} = d\langle H_i(\theta_k-\theta^\star), U_{i,k} \rangle U_{i,k} \defeq w_i,
\end{equation*}
and $\mathbb E[g^\mu_{v_k}(\theta_k) \mid v_k] = \frac1m \sum_{i\in v_k}H_i(\theta_k-\theta^\star)$. During the proof, we use the notation for any $x \in \mathbb R^d, (x)_j = x_j$ where $x_j$ is the $j$-th coordinate of the vector.

Consider the quadratic instance. For coordinate $j \ge 2$, $(H (\theta_k -\theta^\star))_j = L (\theta_k -\theta^\star)_j$ where $L = \frac{s\Lambda}{n} \ge 4\alpha$. Let $V_k = \sum_{j=2}^d (\theta_k -\theta^\star)_j^2$. For each $i \in \{1, \dots, n\}$, let $\lambda_i$ denote the eigenvalue of $H_i$ along coordinates $j \ge 2$, so that $\lambda_i = \Lambda$ for $i \le s$ and $\lambda_i = 0$ for $i > s$. Then $\|H_i(\theta_k -\theta^\star)\|^2 \ge \lambda_i^2 V_k$.

Note that $\|g_{v_k}^\mu(\theta_k)\|^2 = \sum_{j=1}^{d} (g_{v_k}^\mu(\theta_k))_j^2$, and write $w_{i,j} \defeq (w_i)_j$.

For any $k\ge 1, j\in \{1,\dots, d\}$, we have $ (\theta_{k+1} -\theta^\star)_j^2 =  (\theta_k -\theta^\star)_j^2 - 2\gamma(\theta_k -\theta^\star)_j\left(\frac1m \sum_{i\in v_k} w_{i,j}\right) + \frac{\gamma^2}{m^2}\left(\sum_{i\in v_k} w_{i,j}\right)^2 $. 

Taking the conditional expectation with respect to $\mathcal F_k$ and summing from $j=2,\dots,d$ gives

\begin{equation}\label{eq:stiff_subspace_expansion}
\begin{aligned}
    \sum_{j=2}^d \mathbb E[(\theta_{k+1} -\theta^\star)_j^2 \mid \mathcal F_k] &= \sum_{j=2}^d (\theta_k -\theta^\star)_j^2  - 2\gamma \left[\sum_{j=2}^d (\theta_k -\theta^\star)_j\left(\frac1m \sum_{i\in v_k} \mathbb E\left[w_{i,j}\mid \mathcal F_k\right]\right)\right] \\
    &\quad+ \frac{\gamma^2}{m^2}\mathbb E\left[\sum_{j=2}^d\left(\sum_{i\in v_k} w_{i,j}\right)^2\mid \mathcal F_k\right].
\end{aligned}
\end{equation}

Since $\mathbb E[U_{i,k,l}U_{i,k,j}] = \frac{\delta_{lj}}{d}$, we have $\mathbb E[w_{i,j} \mid \mathcal F_k, v_k] = d\sum_{l=1}^d (\nabla f_i(\theta_k))_l\,\mathbb E[U_{i,k,l}U_{i,k,j}] = (\nabla f_i(\theta_k))_j$, and averaging over $v_k$ gives $\mathbb E\left[\frac1m\sum_{i \in v_k} w_{i,j} \mid \mathcal F_k\right] = (\nabla F(\theta_k))_j = (H(\theta_k - \theta^\star))_j$.

Evaluating the conditional expectation of the linear term yields:
\begin{align*}
    2\gamma \sum_{j=2}^d (\theta_k -\theta^\star)_j\,\mathbb E\left[\frac1m \sum_{i \in v_k} w_{i,j}\Big|\mathcal F_k\right] &= 2\gamma \sum_{j=2}^d (\theta_k-\theta^\star)_j(H(\theta_k-\theta^\star))_j \\
    &= 2\gamma L \sum_{j=2}^d (\theta_k-\theta^\star)_j^2\\
    &= 2\gamma LV_k
\end{align*}

We now evaluate the second moment of the estimator. We have 

\begin{equation}\label{eq:secmoment}
    \left(\sum_{i\in v_k}w_{i,j}\right)^2 = \sum_{i\in v_k}w_{i,j}^2 + \sum_{\substack{i,i' \in v_k \\ i\neq i'}}w_{i,j}w_{i',j}
\end{equation}

For the first term, we have:

\begin{equation*}
    \mathbb E \left[w_{i,j}^2 \right] = d^2\mathbb E \left[\left(\sum_{l=1}^d \left(\nabla f_i(\theta_k)\right)_l U_l \right)^2U_j^2\right] = d^2 \left(\left(\nabla f_i(\theta_k)\right)_j^2 \mathbb E [U_j^4] + \sum_{l\neq j} \nabla f_i(\theta_k)_l^2 \mathbb E[U_l^2U_j^2]\right)
\end{equation*}

We have the result of the moment of order 4 on the unit sphere:

\begin{equation*}
    \mathbb E[U_j^4] = \frac{3}{d(d+2)}, \quad \mathbb E[U_j^2U_l^2] = \frac{1}{d(d+2)} \quad (l\neq j).
\end{equation*}

Adding all these results gives:

\begin{equation*}
    \mathbb E[w_{i,j}^2] = \frac{d}{d+2} \left(\|\nabla f_i(\theta_k)\|^2 + 2(\nabla f_i(\theta_k))_j^2\right)
\end{equation*}

Evaluating the conditional expectation on the stiff coordinates $j \ge 2$:

\begin{align*}
    \sum_{j=2}^d \mathbb E[w_{i,j}^2] &= \frac{d}{d+2} \left(\sum_{j=2}^d\|\nabla f_i(\theta_k)\|^2 + 2\sum_{j=2}^d(\nabla f_i(\theta_k))_j^2\right)\\
    &= \frac{d}{d+2} \left((d-1)\|\nabla f_i(\theta_k)\|^2 + 2\sum_{j=2}^d(\nabla f_i(\theta_k))_j^2\right)\\
\end{align*}

On the stiff coordinates $j \ge 2$: $\displaystyle \sum_{j=2}^d (\nabla f_i(\theta_k))_j^2  =  \lambda_i^2 V_k$ and $\displaystyle \|\nabla f_i(\theta_k)\|^2 \ge \lambda_i^2 V_k$, hence:

\begin{equation*}
    \sum_{j=2}^d \mathbb E[w_{i,j}^2] \ge \frac{d}{d+2} \left((d-1)\lambda_i^2V_k + 2\lambda_i^2 V_k\right) = \frac{d(d+1)}{d+2}\lambda_i^2 V_k.
\end{equation*}

For the cross term in~\eqref{eq:secmoment}, we have by independence of the $U_{i,k}$ and $U_{i',k}$:

\begin{equation*}
    \mathbb E_U[w_{i,j}w_{i',j}\mid v_k] = \mathbb E_U[w_{i,j}]\mathbb E_U[w_{i',j}] = (\nabla f_i(\theta_k))_j(\nabla f_{i'}(\theta_k))_j.
\end{equation*}

Taking expectation on the mini batch without replacement gives:

\begin{equation}\label{eq:expandsecmoment}
    \mathbb E_{v_k} \left[\frac{1}{m^2}\sum_{i\neq i' \in v_k} \left(\nabla f_i(\theta_k)\right)_j\left(\nabla f_{i'}(\theta_k)\right)_j\right] = \frac{m-1}{m(n-1)}\left(\frac{1}{n} \sum_{i\neq i'}\left(\nabla f_i(\theta_k)\right)_j\left(\nabla f_{i'}(\theta_k)\right)_j\right)
\end{equation}

Using the identity $ \sum_{i\neq i'}\left(\nabla f_i(\theta_k)\right)_j\left(\nabla f_{i'}(\theta_k)\right)_j = \left(\sum_{i=1}^n \left(\nabla f_i(\theta_k)\right)_j\right)^2 - \sum_{i=1}^n \left(\nabla f_i(\theta_k)\right)_j^2 = n^2 (\nabla F(\theta_k))_j^2 - \sum_{i=1}^n \left(\nabla f_i(\theta_k)\right)_j^2$. Hence summing from $j=2,\dots,d$ gives:

\begin{equation*}
    \sum_{j=2}^d \left( n^2 (\nabla F(\theta_k))_j^2 - \sum_{i=1}^n \left(\nabla f_i(\theta_k)\right)_j^2 \right) = n^2L^2 V_k - \sum_{i=1}^n \lambda_i^2 V_k
\end{equation*}

Putting back this result in~\eqref{eq:expandsecmoment} gives:

\begin{equation*}
    \sum_{j=2}^d\mathbb E_{v_k} \left[\frac{1}{m^2}\sum_{i\neq i' \in v_k} \left(\nabla f_i(\theta_k)\right)_j\left(\nabla f_{i'}(\theta_k)\right)_j\right] = \frac{m-1}{m(n-1)}\left(nL^2 - \frac1n\sum_{i=1}^n\lambda_i^2\right)V_k
\end{equation*}

Combining all these results yields:

\begin{equation*}
    \sum_{j=2}^d\mathbb E\left[\left(\frac1m \sum_{i \in v_k}w_{i,j}\right)^2\right]
    \ge\frac{d(d+1)}{(d+2)m}\Big(\frac1n\sum_{i=1}^n\lambda_i^2\Big)V_k
      +\frac{m-1}{m(n-1)}\Big(nL^2-\frac1n\sum_{i=1}^n\lambda_i^2\Big)V_k
\end{equation*}

To express this sum in terms of $L,L_{\max}$, we have

\begin{equation*}
    \frac1n \sum_{i=1}^{n} \lambda_i^2 = \frac{s\Lambda^2}{n} =\frac{s\Lambda}{n} \Lambda = LL_{\max}
\end{equation*}

Hence we have $nL^2-\frac1n\sum_{i=1}^n\lambda_i^2 = L(nL - L_{\max}) = L(n-1)B$. Using $\frac{d(d+1)}{d+2} \ge \frac{d+1}{2}$ (valid for $d \ge 2$) gives:

\begin{align*}
    \sum_{j=2}^d\mathbb E\left[\left(\frac1m \sum_{i \in v_k}w_{i,j}\right)^2\right]
    &\ge\frac{d(d+1)}{(d+2)m}\Big(\frac1n\sum_{i=1}^n\lambda_i^2\Big)V_k
      +\frac{m-1}{m(n-1)}\Big(nL^2-\frac1n\sum_{i=1}^n\lambda_i^2\Big)V_k\\
      &= \frac{L}{m} \left(\frac{d(d+1)}{d+2}L_{\max} + (m-1)B\right)V_k\\
      &\ge \frac{L}{m} \left(\frac{d-1}{2}L_{\max} + mc_1(m)\right)V_k = \frac{L}{m} \underline{S}_m V_k
\end{align*}

where $\underline{S}_m \defeq m c_1(m) + \frac{d-1}{2}L_{\max} = \frac{d+1}{2}L_{\max} + (m-1)B$, using $(m-1)B + L_{\max} = m c_1(m)$.

Hence, the stiff subspace satisfies the recurrence~\eqref{eq:stiff_subspace_expansion}:
\begin{equation*}
    \mathbb E[V_{k+1}] \ge \tau \mathbb E[V_k], \qquad \text{with } \tau = (1 - \gamma L)^2 + \frac{\gamma^2 L}{m}(\underline{S}_m - mL).
\end{equation*}
Since $\underline{S}_m \ge L_{\max} + (m-1)B = m c_1(m) \ge mL$, the last inequality holding because $c_1(m)$ is a convex combination of $\Les$ and $L$, we have $\tau \ge 0$ unconditionally. If $\tau > 1$, then $\mathbb E\left[\|\theta_{k+1} - \theta^\star\|^2\right] \ge \mathbb E[V_{k+1}] \ge \tau^{k} V_1 > V_1 = \frac12\|\theta_1 - \theta^\star\|^2 > \varepsilon$ for all $k \ge 1$, meaning convergence to precision $\varepsilon$ is impossible. Therefore, convergence forces $\tau \le 1$, which requires:
\begin{equation*}
    -2\gamma L + \frac{\gamma^2 L \underline{S}_m}{m} \le 0 \implies \gamma \le \frac{2m}{\underline{S}_m}.
\end{equation*}

Along the first coordinate, $H_{i,11} = \alpha$ for all $i \in \{1, \dots, n\}$, so $\mathbb E\left[\left(g^{\mu}_{v_k}(\theta_k)\right)_1 | \mathcal F_k\right] = \alpha (\theta_{k}-\theta^\star)_1$. Thus, by Jensen's inequality:
\begin{equation*}
    \mathbb E[(\theta_{k+1} - \theta^\star)_1^2 | \mathcal F_k] \ge (1 - \gamma \alpha)^2 (\theta_k-\theta^\star)^2_1.
\end{equation*}
Setting $\omega \defeq \frac{2\alpha m}{\underline{S}_m}$, the step size constraint $\gamma \le 2m/\underline{S}_m$ implies $\gamma \alpha \le \omega$. Since $\underline{S}_m \ge mL \ge 4m\alpha$, we have $\omega \le \frac12$.
Therefore:
\begin{equation*}
    \mathbb E\left[\|\theta_{k+1} - \theta^\star\|^2\right] \ge \mathbb E\left[(\theta_{k+1} - \theta^\star)_1^2\right] \ge (1 - \omega)^{2k} (\theta_1 - \theta^\star)_1^2 = (1 - \omega)^{2k} \frac12\|\theta_1-\theta^\star\|^2.
\end{equation*}
Since $-\log(1-\omega) \le 2\omega$ for $\omega \in [0, 1/2]$, achieving $\mathbb E\left[\|\theta_{k+1} - \theta^\star\|^2\right] \le \varepsilon$ requires:
\begin{equation*}
    k\ge \frac{1}{4\omega} \log\left(\frac{\|\theta_1-\theta^\star\|^2}{2\varepsilon}\right) = \frac{\underline{S}_m}{8\alpha m} \log\left(\frac{\|\theta_1-\theta^\star\|^2}{2\varepsilon}\right).
\end{equation*}

Multiplying by the $m$ directional queries of an iteration yields the directional query complexity lower bound:
\begin{equation*}
    N_\varepsilon(m, \gamma; \mathcal{I}_{\mathrm{hard}}) = m k \ge \frac{\underline{S}_m}{8\alpha} \log\left(\frac{\|\theta_1-\theta^\star\|^2}{2\varepsilon}\right) \ge \frac{(d+1)L_{\max} + (m-1)B}{16\alpha} \log\left(\frac{\|\theta_1-\theta^\star\|^2}{2\varepsilon}\right).
\end{equation*}

Multiplying by $2$ function evaluations per direction yields the total query lower bound:
\begin{equation*}
    \mathrm{NFE}(m,\varepsilon) = 2mk\ge \frac{\underline{S}_m}{4\alpha} \log\left(\frac{\|\theta_1-\theta^\star\|^2}{2\varepsilon}\right) \ge \frac{(d+1)L_{\max} + (m-1)B}{8\alpha} \log\left(\frac{\|\theta_1-\theta^\star\|^2}{2\varepsilon}\right).
\end{equation*}

This completes the proof.
\end{proof}

\begin{proof}[{\textbf{Proof of Corollary~\ref{cor:tightness_sc}}}]
We prove that the query complexity upper bound of Mini-batch ZO-SGD in the strongly convex regime matches the worst-case lower bound on the hard interpolating quadratic instance $\mathcal{I}_{\mathrm{hard}}$ up to a universal constant factor.

We begin with the worst-case lower bound for strongly convex functions. Consider the hard quadratic instance $\mathcal{I}_{\mathrm{hard}} = (f_i)_{i=1}^n \in \mathcal{F}_{n,d}(\alpha, L, L_{\max})$ defined in~\eqref{eq:hard_instance_def}, with $\theta^\star \defeq \theta_1 - \frac{r}{\sqrt2}(e_1 + e_2)$, so that $\|\theta_1 - \theta^\star\| = r$, $\langle \theta_1 - \theta^\star, e_1\rangle^2 = \frac12\|\theta_1 - \theta^\star\|^2$ and $\mathcal{I}_{\mathrm{hard}} \in \mathcal{F}_{n,d}(\alpha, L, L_{\max})$. By Proposition~\ref{prop:zo-batching}, for any constant step size $\gamma > 0$ such that the algorithm does not diverge in the $(d-1)$-dimensional stiff subspace (which requires $\gamma \le \frac{2m}{\underline{S}_m}$ with $\underline{S}_m = \frac{d+1}{2}L_{\max} + (m-1)B$), the number of directional queries required to achieve an expected precision $\mathbb{E}\left[\|\theta_k - \theta^\star\|^2\right] \le \varepsilon$ is lower bounded by:
\begin{equation*}
    N_\varepsilon(m, \gamma; \mathcal{I}_{\mathrm{hard}}) \ge \frac{\underline{S}_m}{8\alpha} \log\left(\frac{\|\theta_1-\theta^\star\|^2}{2\varepsilon}\right) \ge \frac{(d+1)L_{\max} + (m-1)B}{16\alpha} \log\left(\frac{\|\theta_1-\theta^\star\|^2}{2\varepsilon}\right),
\end{equation*}
since $\underline{S}_m = \frac{d+1}{2}L_{\max} + (m-1)B \ge \frac{1}{2}\left((d+1)L_{\max} + (m-1)B\right)$. Under the central-difference estimator~\eqref{eq:zo_estimator}, each iteration performs $2m$ zeroth-order function evaluations ($2$ function evaluations per random direction), which yields the total NFE lower bound:

\begin{equation}
\label{eq:lower_bound_sc_proof}
    \mathrm{NFE}_{\mathrm{sc}}^{\mathrm{lower}}(m, \varepsilon) \ge \frac{(d+1)L_{\max} + (m-1)B}{8\alpha} \log\left(\frac{\|\theta_1-\theta^\star\|^2}{2\varepsilon}\right).
\end{equation}

We continue with the upper bound from Theorem~\ref{thm:query_complexity}. Under the assumptions of Theorem~\ref{thm:linear_conv} and Corollary~\ref{cor_2}, we set $\beta = 1$ in the mini-batch smoothness constant $\mathcal{L}(m)$ (so that $D = 1 + (1+\beta)(d-1) = 2d - 1$), yielding:

\begin{equation*}
    m\mathcal{L}(m) = (2d - 1)\Les + (m - 1)\frac{nL - \Les}{n-1} \le (2d - 1)L_{\max} + (m - 1)B, \qquad B = \frac{nL - L_{\max}}{n-1},
\end{equation*}
since the difference between the two sides equals $(\Les - L_{\max})\left(2d - 1 - \frac{m-1}{n-1}\right) \le 0$ by Lemma~\ref{lem:Les}. Using the optimal step size $\gamma = \frac{1}{\mathcal{L}(m)}$, the iterates satisfy the contraction inequality:

\begin{equation*}
    \mathbb{E}\left[\|\theta_{k_m+1} - \theta^\star\|^2\right] \le \left(1 - \frac{\alpha}{2\mathcal{L}(m)}\right)^{k_m} \mathbb{E}\left[\|\theta_1 - \theta^\star\|^2\right] + \mu^2 \left(\frac{4L^2}{\alpha^2} + \frac{2\tilde{c}_2(m)}{\alpha \mathcal{L}(m)}\right).
\end{equation*}

Choosing the constant smoothing parameter $\mu > 0$ sufficiently small such that the bias residual satisfies $\mu^2 \left(\frac{4L^2}{\alpha^2} + \frac{2\tilde{c}_2(m)}{\alpha \mathcal{L}(m)}\right) \le \frac{\varepsilon}{2}$, achieving $\mathbb{E}\left[\|\theta_{k_m+1} - \theta^\star\|^2\right] \le \varepsilon$ requires driving the contraction term below $\varepsilon/2$:

\begin{equation*}
    \left(1 - \frac{\alpha}{2\mathcal{L}(m)}\right)^{k_m} \mathbb{E}\left[\|\theta_1 - \theta^\star\|^2\right] \le \frac{\varepsilon}{2}.
\end{equation*}

Setting $X \defeq \frac{\alpha}{2\mathcal{L}(m)} \in (0, 1/2]$, the required iteration count is:

\begin{equation*}
    k_m = \left\lceil \frac{\log\left(\frac{2\mathbb{E}\left[\|\theta_1-\theta^\star\|^2\right]}{\varepsilon}\right)}{-\log\left(1 - \frac{\alpha}{2\mathcal{L}(m)}\right)} \right\rceil.
\end{equation*}

Using the inequality $-\log(1 - X) \ge X$ for all $X \in (0, 1)$, we obtain $\frac{1}{-\log(1 - X)} \le \frac{1}{X} = \frac{2\mathcal{L}(m)}{\alpha}$. Applying $\lceil x \rceil \le x + 1$, the directional query count $N_\varepsilon(m) = m k_m$ satisfies:
\begin{align*}
    N_\varepsilon(m) &\le \frac{2 m \mathcal{L}(m)}{\alpha} \log\left(\frac{2\mathbb{E}\left[\|\theta_1-\theta^\star\|^2\right]}{\varepsilon}\right) + m \\
    &\le \frac{2\left((2d-1)L_{\max} + (m-1)B\right)}{\alpha} \log\left(\frac{2\mathbb{E}\left[\|\theta_1-\theta^\star\|^2\right]}{\varepsilon}\right) + m.
\end{align*}
Multiplying by $2$ function evaluations per direction yields the exact NFE upper bound:
\begin{equation}
\label{eq:upper_bound_sc_proof}
    \mathrm{NFE}_{\mathrm{sc}}(m, \varepsilon) \le \frac{4\left((2d-1)L_{\max} + (m-1)B\right)}{\alpha} \log\left(\frac{2\mathbb{E}\left[\|\theta_1-\theta^\star\|^2\right]}{\varepsilon}\right) + 2m.
\end{equation}

We can compare the upper and lower bounds. Observe that for all $d \ge 2$, $m \in \{1, \dots, n\}$, and $B \ge 0$:

\begin{equation*}
    (2d - 1)L_{\max} + (m - 1)B \le 2\left((d+1)L_{\max} + (m-1)B\right).
\end{equation*}
Indeed, $2d - 1 \le 2(d+1)$ and $(m-1)B \le 2(m-1)B$. Therefore, denoting by $N^{\mathrm{up}}_\varepsilon(m)$ the upper bound on $N_\varepsilon(m)$ above and by $N^{\mathrm{low}}_\varepsilon(m)$ the right-hand side of~\eqref{eq:lower_bound_directional},

\begin{equation*}
    \limsup_{\varepsilon \to 0} \frac{N^{\mathrm{up}}_\varepsilon(m)}{N_\varepsilon^{\mathrm{low}}(m)} \le \frac{\frac{2}{\alpha}\left[(2d-1)L_{\max} + (m-1)B\right]}{\frac{1}{16\alpha}\left[(d+1)L_{\max} + (m-1)B\right]} \le 32 \times 2 = 64.
\end{equation*}

For the function evaluation complexity $\mathrm{NFE}(m, \varepsilon)$, the ratio of the leading coefficients is:
\begin{equation*}
    \frac{\frac{4}{\alpha}\left[(2d-1)L_{\max} + (m-1)B\right]}{\frac{1}{8\alpha}\left[(d+1)L_{\max} + (m-1)B\right]} \le 32 \times 2 = 64.
\end{equation*}
This establishes that the query complexity of Mini-batch ZO-SGD is tight up to a universal constant factor of $64$ (for both the directional-query and the function-evaluation complexities), uniformly in $m \in \{1, \dots, n\}$, $d \ge 2$ and $n$, for every $(\kappa, L_{\max}/L)$ realized by the hard instance.
\end{proof}

\begin{proof}[{\textbf{Proof of Corollary~\ref{cor:tightness_pl}}}]
Lower bound in function value. On the hard instance~\eqref{eq:hard_instance_def}, $H = \mathrm{diag}(\alpha, L, \dots, L)$, so that $F$ is $\alpha$-strongly convex, hence satisfies the PL condition with $\alpha_{\mathrm{PL}} = \alpha$, and, writing $V = \sum_{j \ge 2} (\theta - \theta^\star)_j^2$,
\begin{equation*}
    F(\theta) - F(\theta^\star) = \frac12\left(\alpha (\theta - \theta^\star)_1^2 + L V\right) \ge \max\left(\frac{\alpha}{2} (\theta - \theta^\star)_1^2, \frac{L}{2} V\right).
\end{equation*}

We reuse the two estimates of the proof of Proposition~\ref{prop:zo-batching}. If $\gamma > \frac{2m}{\underline{S}_m}$, then $\mathbb{E}[V_{k_m}] \ge V_1 = \frac12\|\theta_1 - \theta^\star\|^2$ for all $k$, hence $\mathbb{E}[F(\theta_{k_m+1}) - F(\theta^\star)] \ge \frac{L}{4}\|\theta_1-\theta^\star\|^2 > \varepsilon$ since $L \ge \alpha$: the target accuracy is never reached. If $\gamma \le \frac{2m}{\underline{S}_m}$, then $\mathbb{E}[(\theta_{k_m+1} - \theta^\star)_1^2] \ge (1 - \omega)^{2k_m}\frac12\|\theta_1 - \theta^\star\|^2$ with $\omega = \frac{2\alpha m}{\underline{S}_m} \le \frac12$, so that $\mathbb{E}[F(\theta_{k_m+1}) - F(\theta^\star)] \le \varepsilon$ requires $\frac{\alpha}{4}(1-\omega)^{2k_m}\|\theta_1-\theta^\star\|^2 \le \varepsilon$. Using $-\log(1-\omega) \le 2\omega$ as in Proposition~\ref{prop:zo-batching},
\begin{equation*}
    k_m \ge \frac{\underline{S}_m}{8\alpha m}\log\left(\frac{\alpha\|\theta_1-\theta^\star\|^2}{4\varepsilon}\right),
\end{equation*}
hence
\begin{equation*}
    \mathrm{NFE}(m,\varepsilon) = 2mk_m \ge \frac{(d+1)L_{\max} + (m-1)B}{8\alpha} \log\left(\frac{\alpha\|\theta_1-\theta^\star\|^2}{4\varepsilon}\right),
\end{equation*}
using $\underline{S}_m \ge \frac12\left((d+1)L_{\max} + (m-1)B\right)$. Since $\alpha_{\mathrm{PL}} = \alpha$ on this instance, this is the stated lower bound; as the hard instance belongs to the PL class with parameters $(\alpha_{\mathrm{PL}}, L, L_{\max})$, it is a worst-case lower bound over that class.

Upper bound under the PL condition.
From Corollary~\ref{cor:pl_optimal_step} and Theorem~\ref{thm:query_complexity} (Part 3), with optimal step size $\gamma = \frac{\alpha_{\mathrm{PL}}}{2L\mathcal{L}(m)}$ and $\beta = 1$ (so that $m\mathcal{L}(m) \le (2d-1)L_{\max} + (m-1)B$, as in the proof of Corollary~\ref{cor:tightness_sc}), driving the expected suboptimality $\mathbb{E}[F(\theta_k) - F(\theta^\star)]$ below $\varepsilon$ requires:
\begin{equation*}
    k_m = \left\lceil \frac{\log\left(\frac{2\mathbb{E}[F(\theta_1) - F(\theta^\star)]}{\varepsilon}\right)}{-\log\left(1 - \frac{\alpha_{\mathrm{PL}}^2}{4L\mathcal{L}(m)}\right)} \right\rceil \;\le\; \frac{4L\mathcal{L}(m)}{\alpha_{\mathrm{PL}}^2} \log\left(\frac{2\mathbb{E}[F(\theta_1) - F(\theta^\star)]}{\varepsilon}\right) + 1.
\end{equation*}
Multiplying by $2m$ function evaluations per iteration yields:
\begin{equation*}
    \mathrm{NFE}_{\mathrm{PL}}(m, \varepsilon) \le \frac{8L\left[(2d-1)L_{\max} + (m-1)B\right]}{\alpha_{\mathrm{PL}}^2} \log\left(\frac{2\mathbb{E}[F(\theta_1) - F(\theta^\star)]}{\varepsilon}\right) + 2m.
\end{equation*}

We compare the upper and lower bounds along two axes:
\begin{itemize}
    \item The structural dependence on $m$ and $d$ is entirely captured by the ratio:
    \begin{equation*}
        \frac{(2d - 1)L_{\max} + (m - 1)B}{(d + 1)L_{\max} + (m - 1)B} \in [1, 2],
    \end{equation*}
    which is bounded by $2$ uniformly for all $m \in \{1, \dots, n\}$ and all $d \ge 2$. Thus, the parametric scaling in batch size and dimension matches the lower bound within a factor of $2$.
    \item The condition number and universal constant: the ratio of the leading NFE coefficients is
    \begin{equation*}
        \frac{\frac{8L}{\alpha_{\mathrm{PL}}^2}}{\frac{1}{8\alpha_{\mathrm{PL}}}} \cdot \frac{(2d - 1)L_{\max} + (m - 1)B}{(d + 1)L_{\max} + (m - 1)B} \le 64\frac{L}{\alpha_{\mathrm{PL}}} \cdot 2 = 128\bar\kappa,
    \end{equation*}
    while the ratio of the logarithms tends to $1$ as $\varepsilon \to 0$. The extra factor $\bar\kappa$ stems from our PL upper bound, whose contraction factor $1 - \frac{\alpha_{\mathrm{PL}}^2}{4L\mathcal{L}(m)}$ is a factor $\frac{\alpha_{\mathrm{PL}}}{2L}$ worse than in the strongly convex case.
\end{itemize}
This concludes the proof.
\end{proof}

\subsection{Proofs for the Near-Interpolation Setting}
\begin{lemma}
\label{lem:Les_noise}
Let $f_i : \mathbb{R}^d \mapsto \mathbb R$ for $i \in \{1, \dots, n\}$ be a convex function. For $i \in \{1, \dots, n\}$, let
\begin{equation}\label{def:h_i}
    \tilde f_i(\theta) \defeq f_i(\theta) - f_i(\theta^\star) - \langle \nabla f_i(\theta^\star), \theta - \theta^\star \rangle .
\end{equation}
The components $(\tilde f_i)$ satisfy Assumption~\ref{hyp:inter} with the same $\theta^\star$, and Definition~\ref{def:Les} applied to $(\tilde f_i)$ is Definition~\ref{def:Les_noise}. Consequently, $\Les$ is well defined and $L \le \Les \le L_{\max} \le nL$. Moreover, $\sigma_\star = 0$ if and only if Assumption~\ref{hyp:inter} holds.
\end{lemma}
\begin{proof}
Each $\tilde f_i$ is convex and $L_i$-smooth, as $f_i$ minus an affine function, and $\tilde f_i \ge 0 = \tilde f_i(\theta^\star)$ by convexity of $f_i$; hence $\tilde f_i(\theta^\star) = \inf \tilde f_i$ and $\nabla \tilde f_i(\theta^\star) = 0$. Their average $F - F(\theta^\star)$ is $L$-smooth. Since $\nabla \tilde f_i = \nabla f_i - \nabla f_i(\theta^\star)$, Definition~\ref{def:Les} applied to $(\tilde f_i)$ is Definition~\ref{def:Les_noise}, and Lemma~\ref{lem:Les} applied to $(\tilde f_i)$ shows that $\Les$ is well defined and $L \le \Les \le L_{\max}$. The inequality $L_{\max} \le nL$ is proved in Appendix~\ref{A}, using only the convexity of the components. Finally, if $\sigma_\star = 0$, then $\nabla f_i(\theta^\star) = 0$ for all $i$ and Assumption~\ref{hyp:inter} holds. Conversely, if $\nabla f_i(\theta') = 0$ for all $i$, then $\nabla F(\theta') = 0$, so that $\theta'$ minimizes the strongly convex function $F$, i.e., $\theta' = \theta^\star$ and $\sigma_\star = 0$.
\end{proof}

\begin{lemma}\label{lem:5noise}
Under the assumptions of this subsection, for all $\theta \in \mathbb{R}^d$ and $\beta, \lambda, \mu > 0$, we have the following extension of Lemma~\ref{lem:5}:

\begin{equation*}
    \mathbb{E}\left[\|g_v^\mu(\theta)\|^2\right] \le (1+\lambda)\left(2\mathcal L(m)\left(F(\theta) - F(\theta^\star)\right) + \mu^2\tilde c_2(m)\right) + (1 +\frac {1}{\lambda}) \sigma_m^2,
\end{equation*}

where $\sigma_m^2 \defeq \frac{\sigma_\star^2(d-\frac{m-1}{n-1})}{m}$.

\end{lemma}

\begin{proof}
    We begin this analysis by reducing the problem to an interpolating one. Let $(\tilde f_i)$ be the functions defined in~\eqref{def:h_i}. Since central differences are exact on affine functions,

    \begin{equation*}
        \frac{1}{m}\sum_{i \in v} g_i^\mu(\theta) = \frac{d}{2m\mu}\sum_{i\in v} \left[\tilde f_i(\theta+\mu U_i) - \tilde f_i(\theta-\mu U_i)\right]U_i + \frac{d}{m}\sum_{i\in v} \langle \nabla f_i(\theta^\star),U_i\rangle U_i
    \end{equation*}

    We define $g_i^\mu[\tilde f](\theta) \defeq \frac{d}{2\mu}(\tilde f_i(\theta+\mu U_i) - \tilde f_i(\theta-\mu U_i))U_i$ and set $z_i = d\langle \nabla f_i(\theta^\star), U_i\rangle U_i$.

    We have that $\mathbb E_U\left[z_i\right] = \nabla f_i(\theta^\star)$ and $\mathbb E_U\left[\|z_i\|^2\right] = d\|\nabla f_i(\theta^\star) \|^2$.

    Following the same step of the proof in Lemma~\ref{lem:5}, we have $\mathrm{Tr}\;\mathrm{Cov}_U(z_i) = d\|\nabla f_i(\theta^\star) \|^2 - \|\nabla f_i(\theta^\star) \|^2 = (d-1)\|\nabla f_i(\theta^\star) \|^2$.

    Hence, we can develop the second order moment of $z_i$ by:

    \begin{align*}
        \mathbb E \left[\left\|\frac{1}{m} \sum_{i\in v} z_i\right\|^2\right] &= \mathbb E_{v\sim \mathcal{U}(\mathcal{V}_m)}\left\|\frac{1}{m} \sum_{i \in v}\nabla f_i(\theta^\star)\right\|^2 + \mathbb E_{v\sim \mathcal{U}(\mathcal{V}_m)}\left[\frac{d-1}{m^2} \sum_{i\in v}\|\nabla f_i(\theta^\star)\|^2\right]\\
        &= \frac{n-m}{m(n-1)} \sigma_\star^2 + \frac{d-1}{m}\sigma_\star^2\\
        &= \frac{\sigma_\star^2}{m}\left[d - \frac{m-1}{n-1}\right] \defeq \sigma_m^2.
    \end{align*}

    Hence, we have

    \begin{align*}
        \mathbb E \left[\left\|g_v^\mu(\theta)\right\|^2\right] &= \mathbb E\left[\left\|g_v^\mu[\tilde f](\theta) + \frac{1}{m} \sum_{i\in v} z_i\right\|^2\right]\\
        &\le (1+\lambda)\mathbb E\left[\|g_v^\mu[\tilde f](\theta)\|^2\right] + (1+\frac 1\lambda)\mathbb E\left[\left\|\frac{1}{m} \sum_{i\in v} z_i\right\|^2\right]\\
        &\le (1+\lambda) \left(2\mathcal L(m)\left(F(\theta) - F(\theta^\star)\right) + \mu^2\tilde c_2(m)\right) + (1+\frac 1\lambda)\sigma_m^2.
    \end{align*}

    where the last inequality follows from Lemma~\ref{lem:5} applied to the components $(\tilde f_i)$, which satisfy its assumptions with the same constants $L$, $L_i$ and $\Les$ by Lemma~\ref{lem:Les_noise}, and whose average is $F - F(\theta^\star)$.
\end{proof}

\begin{proof}[\textbf{Proof of Theorem~\ref{thm:noise_conv}}]
The proof is identical to that of Theorem~\ref{thm:linear_conv} with a constant smoothing parameter, using Lemma~\ref{lem:5noise} instead of Lemma~\ref{lem:5}.
\end{proof}

\begin{proof}[\textbf{Proof of Corollary~\ref{cor:noise_conv_opt}}]
The contraction factor $1 - \frac{\alpha\gamma}{2}$ in~\eqref{eq:noise_conv} decreases with $\gamma$, so the optimal contraction rate is attained at the largest admissible step size $\gamma = \frac{1}{(1+\lambda)\mathcal{L}(m)}$. Substituting this value into~\eqref{eq:noise_conv} gives the stated bound.
\end{proof}

\begin{proof}[\textbf{Proof of Theorem~\ref{thm:noise_nfe}}]

As in Section~\ref{query-complexity}, we choose a precision $\varepsilon >0$, and set $\mu>0$ small enough such that $\mu^2 \left(\frac{4L^2}{\alpha^2} + \frac{2\tilde c_2(m)}{\alpha\mathcal L(m)}\right) \le \varepsilon/4$. Since the smoothing parameter $\mu$ does not affect the noise at the optimum, we have to choose $\lambda$ such that $\frac{2\sigma_m^2}{\lambda \alpha \mathcal L(m)} \le \varepsilon /4$.

This condition is equivalent to $\lambda \ge \lambda_m \defeq \frac{8\sigma_\star^2(d-\frac{m-1}{n-1})}{\alpha \varepsilon (D\Les + (m-1)B)}$. Since increasing $\lambda$ decreases the step size, we set $\lambda = \lambda_m$, the smallest admissible value of $\lambda$ for a fixed $m$.

Hence, the optimal step size becomes $\gamma = \frac{1}{\mathcal L(m) + \frac{8 \sigma_\star^2 (d-\frac{m-1}{n-1})}{\alpha \varepsilon m}} = \frac{m}{D\Les + (m-1)B + \frac{8\sigma_\star^2(d-\frac{m-1}{n-1})}{\alpha \varepsilon}}$.

By Corollary~\ref{cor:noise_conv_opt} and these choices, $\mathbb E\left[\|\theta_{k+1}-\theta^\star\|^2\right] \le (1 - \frac{\alpha\gamma}{2})^k\,\mathbb E\left[\|\theta_1-\theta^\star\|^2\right] + \frac\varepsilon2$. Thus, it suffices that $(1 - \frac{\alpha\gamma}{2})^k\,\mathbb E\left[\|\theta_1-\theta^\star\|^2\right] \le \frac\varepsilon2$. Since $\varepsilon < 2\mathbb{E}\left[\|\theta_1 - \theta^\star\|^2\right]$, we have $C_\varepsilon^{\mathrm{sc}} > 0$, and this condition reads $k \ge C_\varepsilon^{\mathrm{sc}}/\left(-\log(1 - \frac{\alpha\gamma}{2})\right)$. Multiplying by the $2m$ function evaluations of an iteration gives~\eqref{eq:nfe_noise_exact}, since $\frac{\alpha\gamma}{2} = \frac{\alpha}{2(1+\lambda)\mathcal{L}(m)}$. Moreover, from the choice of $\lambda$ and $\gamma$, we have $m(1+\lambda)\mathcal{L}(m) = \frac{m}{\gamma} = D\Les + (m-1)B + \frac{8\sigma_\star^2}{\alpha\varepsilon}\left(d - \frac{m-1}{n-1}\right)$, and grouping the terms in $m - 1$ gives~\eqref{eq:noise_affine}.

Now, we will show the quasi-concavity of the NFE function. In the rest of the proof, we write $G_1 \defeq D\Les + \frac{8d\sigma_\star^2}{\alpha\varepsilon}$ and $b_\sigma \defeq B - \frac{8\sigma_\star^2}{(n-1)\alpha\varepsilon}$, so that~\eqref{eq:noise_affine} reads $m(1+\lambda)\mathcal{L}(m) = G_1 + (m-1)b_\sigma$. For $t \in [1, n]$, let
\begin{equation*}
    X_t \defeq \frac{\alpha t}{2\left(G_1 + (t-1)b_\sigma\right)}, \qquad \text{so that} \qquad \mathrm{NFE}_\sigma(t, \varepsilon) = \frac{2tC_\varepsilon^{\mathrm{sc}}}{-\log(1 - X_t)}
\end{equation*}

Since $G_1 \ge D\Les > B \ge b_\sigma$, the map $t \mapsto X_t$ is increasing on $[1, n]$. Let $u(t) = \log(1 - X_t)$.

Hence, we have that 

\begin{equation*}
    \partial_t \frac{t}{-u(t)} = -\left(\frac{1}{u(t)} - \frac{t u'(t)}{u(t)^2}\right) = -\frac{h(X_t)}{u(t)^2}, \quad h(X) \defeq \log(1-X) + \frac{X(1-\bar c X)}{1-X}, 
\end{equation*}
for $\bar c \defeq \frac{2b_{\sigma}}{\alpha}$ and $X\in(0,1)$.
The monotonicity of the NFE is therefore governed by the sign of $h$. We have that $h(0) = 0$ and $h'(X) = \frac{X(1 - 2\bar c + \bar c X)}{(1-X)^2}$.
If $\bar c > \frac12$, $h'$ changes sign at most once on $(0, 1)$, from negative to positive; since $h(0) = 0$, $h$ is negative near $0$ and vanishes at most once on $(0, 1)$, where it changes sign from negative to positive. If $\bar c \le \frac12$, then $1 - 2\bar c + \bar c X > 0$ for all $X \in (0, 1)$, both when $\bar c \le 0$, since then $1 - 2\bar c + \bar c X \ge 1 - \bar c > 0$, and when $0 < \bar c \le \frac12$, since then $1 - 2\bar c + \bar c X \ge \bar c X > 0$; hence $h > 0$ on $(0, 1)$. In both cases, since $t \mapsto X_t$ is increasing, $\mathrm{NFE}_\sigma(\cdot, \varepsilon)$ is strictly increasing and then strictly decreasing on $[1, n]$, one of the two phases being possibly empty. It is therefore quasi-concave on $[1, n]$, and $\mathrm{NFE}_\sigma(t, \varepsilon) > \min\{\mathrm{NFE}_\sigma(1, \varepsilon), \mathrm{NFE}_\sigma(n, \varepsilon)\}$ for all $t \in (1, n)$: it admits no interior local minimum, and its minimizers over $\{1, \dots, n\}$ lie in $\{1, n\}$.

We express now the condition to have $m^\star = 1$. By the quasi-concavity step, $m^\star = 1$ is the unique minimizer as soon as $\mathrm{NFE}_\sigma(1, \varepsilon) < \mathrm{NFE}_\sigma(n, \varepsilon)$. Let $G_n \defeq G_1 + (n-1)b_\sigma = D\Les + (n-1)B + \frac{8(d-1)\sigma_\star^2}{\alpha\varepsilon}$, so that $X_1 = \frac{\alpha}{2G_1}$ and $X_n = \frac{\alpha n}{2G_n}$. The inequality $\mathrm{NFE}_\sigma(1, \varepsilon) < \mathrm{NFE}_\sigma(n, \varepsilon)$ is equivalent to $-\log(1 - X_n) < -n\log(1 - X_1)$. To obtain an explicit sufficient condition, we compare the power series term by term: $z + \frac{z^2}{2} < -\log(1-z) < z + \frac{z^2}{2(1-z)}$ for $z \in (0, 1)$, so that it suffices that $X_n + \frac{X_n^2}{2(1 - X_n)} \le n\left(X_1 + \frac{X_1^2}{2}\right)$. Dividing by $\frac{\alpha n}{2}$ and multiplying by $G_1G_n > 0$, this inequality reads
\begin{equation}
\label{eq:suff_cond_noise}
    (n-1)b_\sigma = G_n - G_1 \ge \frac\alpha4\left(\frac{nG_1}{G_n(1 - X_n)} - \frac{G_n}{G_1}\right).
\end{equation}
Let $d_\kappa \defeq \max\{d, 2\kappa\}$. By the expression of $(n-1)b_\sigma$ above, condition~\eqref{eq:m1_condition_noise} is equivalent to $(n-1)b_\sigma \ge \frac\alpha4\left(n\frac{d_\kappa}{d_\kappa - 1} - 1\right)$. In particular, it implies $b_\sigma > 0$, hence $G_n \ge G_1$ and $-\frac{G_n}{G_1} \le -1$. It therefore suffices to show that
\begin{equation*}
    \frac{G_1}{G_n(1 - X_n)} \le \frac{d_\kappa}{d_\kappa - 1} = \min\left\{\frac{2\kappa}{2\kappa - 1}, \frac{d}{d-1}\right\},
\end{equation*}
where the equality holds because $t \mapsto \frac{t}{t-1}$ is decreasing on $(1, +\infty)$. On the one hand, $X_n \le \frac{1}{2\kappa}$ and $G_1 \le G_n$ give $\frac{G_1}{G_n(1 - X_n)} \le \frac{1}{1 - X_n} \le \frac{2\kappa}{2\kappa - 1}$. On the other hand, using $(n-1)B = nL - \Les$ and $nL \ge \Les$ (Lemma~\ref{lem:Les_noise}),
\begin{align*}
    G_n(1 - X_n) = G_n - \frac{\alpha n}{2} &= (D-1)\Les + nL\left(1 - \frac{1}{2\kappa}\right) + \frac{8(d-1)\sigma_\star^2}{\alpha\varepsilon} \\
    &\ge \left(D - \frac{1}{2\kappa}\right)\Les + \frac{8(d-1)\sigma_\star^2}{\alpha\varepsilon},
\end{align*}
so that:
\begin{equation}\label{eq:ineqG1GN}
    \frac{G_1}{G_n(1 - X_n)} \le \frac{D\Les + \frac{8d\sigma_\star^2}{\alpha\varepsilon}}{\left(D - \frac{1}{2\kappa}\right)\Les + \frac{8(d-1)\sigma_\star^2}{\alpha\varepsilon}} \le \max\left\{\frac{2D\kappa}{2D\kappa - 1}, \frac{d}{d-1}\right\} = \frac{d}{d-1}.
\end{equation}
The second inequality follows from $\frac{a_1 + a_2}{b_1 + b_2} \le \max\{\frac{a_1}{b_1}, \frac{a_2}{b_2}\}$ for $a_1, a_2 \ge 0$ and $b_1, b_2 > 0$; if $\sigma_\star = 0$, the middle term equals $\frac{2D\kappa}{2D\kappa - 1}$. The equality follows from $2D\kappa \ge 2d > d$, since $D \ge d$ and $\kappa \ge 1$, and from the monotonicity of $t \mapsto \frac{t}{t-1}$. 

Hence we have the following with $(n-1)b_\sigma = nL-\Les - \frac{8\sigma_\star^2}{\alpha\varepsilon}$:

\begin{align*}
    nL-(\Les + \frac{8\sigma_\star^2}{\alpha \varepsilon}) &\ge \frac\alpha4 \left(n\frac{d_\kappa}{d_\kappa -1} -1\right)\\
    1 - \frac{\Les +\frac{8\sigma^2_\star}{\alpha \varepsilon}}{nL} &\ge \frac\alpha{4nL}\left(n\frac{d_\kappa}{d_\kappa - 1} - 1\right)\\
    \frac{\Les +\frac{8\sigma^2_\star}{\alpha \varepsilon}}{nL} &\le 1 - \frac{1}{4n\kappa}\left(n\frac{d_\kappa}{d_\kappa -1} - 1\right)\\
    \frac{\Les +\frac{8\sigma^2_\star}{\alpha \varepsilon}}{nL} &\le 1 - \frac{n-1}{4n\kappa}\left(1 + \frac{n}{(n-1)(d_\kappa - 1)}\right),
\end{align*}
which is~\eqref{eq:m1_condition_noise}. Hence~\eqref{eq:m1_condition_noise} implies~\eqref{eq:suff_cond_noise}, and therefore $\mathrm{NFE}_\sigma(1, \varepsilon) < \mathrm{NFE}_\sigma(n, \varepsilon)$.

We now establish the condition under which the full-batch estimator is optimal ($m^\star = n$). 
From the quasi-concavity analysis above, if $\bar c \le \frac{1}{2}$ (where $\bar c = \frac{2b_\sigma}{\alpha}$), then $h > 0$ on $(0, 1)$, which implies that $\mathrm{NFE}_\sigma(\cdot, \varepsilon)$ is strictly decreasing on $[1, n]$, so that the minimizer is uniquely $m^\star = n$. 
The condition $\bar c \le \frac{1}{2}$ is equivalent to $b_\sigma \le \frac{\alpha}{4}$, or $(n-1)b_\sigma \le \frac{(n-1)\alpha}{4}$. Substituting $(n-1)b_\sigma = nL - \left(\Les + \frac{8\sigma_\star^2}{\alpha\varepsilon}\right)$ and dividing by $nL$, this inequality is equivalent to:
\begin{equation*}
    \frac{\Les + \frac{8\sigma_\star^2}{\alpha\varepsilon}}{nL} \ge 1 - \frac{n-1}{4n\kappa},
\end{equation*}
which proves the second claim of the theorem.

Between them, the right-hand sides of the two thresholds differ by $\frac{(n-1)n}{4n\kappa(n-1)(d_\kappa - 1)} = \frac{1}{4\kappa(d_\kappa - 1)}$, and $m^\star \in \{1, n\}$ in all cases by the quasi-concavity step.
\end{proof}

\begin{proof}[\textbf{Proof of Corollary~\ref{cor:noise_batch}}]
We keep the notation $G_1$, $b_\sigma$ and $X_m$ of the proof of Theorem~\ref{thm:noise_nfe}. Using for all $z \in (0,1), z \le -\log(1-z) \le \frac{z}{1-z}$, we have:

\begin{equation*}
    X_1 \le -\log(1-X_1) \quad \text{and} \quad -\log(1-X_n) \le \frac{X_n}{1-X_n}.
\end{equation*}

Hence we have the following inequalities for the $\mathrm{NFE}_\sigma$:

\begin{equation*}
    \mathrm{NFE}_\sigma(1,\varepsilon) \le \frac{4C^{\mathrm{sc}}_\varepsilon}{\alpha}G_1 \quad \text{and} \quad \mathrm{NFE}_\sigma(n,\varepsilon) \ge \frac{4C_\varepsilon^{\mathrm{sc}}}{\alpha}G_n(1-X_n).
\end{equation*}

Hence, using the inequality in~\eqref{eq:ineqG1GN}
\begin{equation*}
    \frac{\mathrm{NFE}_\sigma(1,\varepsilon)}{\mathrm{NFE}_\sigma(n,\varepsilon)} \le \frac{G_1}{G_n(1 - X_n)} \le \frac{d}{d-1}.
\end{equation*}

We can state the safe default bound for the \emph{near}-interpolation regime

\begin{equation*}
    \mathrm{NFE}_\sigma(1, \varepsilon) \le \frac{d}{d-1} \mathrm{NFE}_\sigma(n, \varepsilon),
\end{equation*}
which corresponds to
\begin{equation*}
    \mathrm{NFE}_\sigma(1, \varepsilon) \le \frac{d}{d-1}\min_{m \in \{1, \dots, n\}} \mathrm{NFE}_\sigma(m, \varepsilon),
\end{equation*}
since $\min_{m\in\{1,\dots,n\}} \mathrm{NFE}_\sigma(m, \varepsilon) = \min\{\mathrm{NFE}_{\sigma}(1,\varepsilon),\mathrm{NFE}_\sigma(n,\varepsilon)\}$ by Theorem~\ref{thm:noise_nfe}.

For the critical batch size, setting $G_m \defeq G_1 + (m-1)b_\sigma$, since $b_\sigma > 0$ by~\eqref{eq:nearinter}, we have $\frac{G_m}{G_1} = 1 + \frac{(m-1)b_\sigma}{G_1} = 1 + \frac{m-1}{m_{\mathrm{crit}}(\sigma_\star, \varepsilon)}$. Finally, $m_{\mathrm{crit}}(\sigma_\star, \varepsilon) \ge \frac{D\Les}{B}$ because $G_1 \ge D\Les$ and $0 < b_\sigma \le B$.
\end{proof}

\section{Additional Proofs}
\label{appendix}

\subsection{Relationship Between Global and Individual Smoothness}
\label{A}

In this section, we establish the fundamental relationship between the global smoothness constant $L$ of the objective $F$ and the maximum individual smoothness constant $L_{\max}$ of its components $f_i$. Specifically, we demonstrate that $nL \ge L_{\max}$ inherently holds under our standard convexity assumptions. We assume for all $j$ in $\{1, \dots, n\}$, $L_j, L$ and $L_{\text{max}}$ as the smallest smoothness parameters of the corresponding functions.

Recall that $F : \mathbb{R}^d \to \mathbb{R}$ is defined as $F(\theta) = \frac{1}{n} \sum_{i = 1}^{n}f_i(\theta)$. For any $j \in \{1,\dots, n\}$, $L_j$ is the Lipschitz constant of $\nabla f_j$, that is
\begin{align*}
    L_j = \sup_{x \neq y} \frac{\|\nabla f_j(x) - \nabla f_j(y)\|}{\|x-y\|},
\end{align*}
and similarly, $L$ is the Lipschitz constant of $\nabla F$, that is $L = \sup_{x \neq y} \frac{\|\nabla F(x) - \nabla F(y)\|}{\|x-y\|}$. Let $L_{\max} = \max_j L_j$. Note that $L \le L_{\max}$.

By standard equivalent characterizations of smooth convex functions (see e.g., \cite[Theorem 2.1.5]{Nesterov2004}), $L$ (resp. $L_j$) is equal to the smallest constant $C$ satisfying for all $x, y \in \mathbb R^d$:
\begin{align*}
    \mathcal{R}(x,y) &:= F(y) - F(x) - \langle \nabla F(x), y-x\rangle \leq \frac{C}{2}\|y-x\|^2\\
    \text{and} \quad \mathcal{R}_j(x,y) &:= f_j(y) - f_j(x) - \langle \nabla f_j(x), y-x\rangle \leq \frac{C}{2}\|y-x\|^2.
\end{align*}

Note that by the convexity of $F$ and $f_j$, the first-order approximation always underestimates the function, yielding $\mathcal{R}(x,y) \geq 0$ and $\mathcal{R}_j(x,y) \geq 0$ for all $x,y$. Furthermore, by linearity of the objective, we can exactly decompose the residual:
\begin{equation*}
    \mathcal{R}(x,y) = \frac{1}{n} \sum_{i=1}^n \mathcal{R}_i(x,y).
\end{equation*}

Hence, since all individual residuals $\mathcal{R}_i(x,y)$ are non-negative, for any arbitrary index $j \in \{1,\dots, n\}$ and any $x,y\in\mathbb R^d$, we have:
\begin{align*}
    \frac{L}{2}\|y-x\|^2 \geq \mathcal{R}(x,y) = \frac{1}{n} \sum_{i=1}^n \mathcal{R}_i(x,y) \geq \frac{1}{n} \mathcal{R}_j(x,y).
\end{align*}
Multiplying by $n$, we obtain $\mathcal{R}_j(x,y) \leq \frac{nL}{2}\|y-x\|^2$ globally. By the aforementioned equivalence, this ensures that the Lipschitz constant $L_j$ satisfies $L_j \leq nL$. Since this holds for all $j \in \{1, \dots, n\}$, it holds for the maximum, hence $L_{\max} \leq nL$, which concludes the proof that $nL - L_{\max} \ge 0$.

\subsection{Shared Direction}
\label{sec:shared}

The estimator~\eqref{mini-batch-forward-estimator} assigns to each sampled component its own direction. MeZO~\cite{malladi2023mezo} instead uses a single direction for the whole mini-batch, at the same cost of $2m$ function evaluations. We show that, for our guarantees, this choice is never better, and that the Single-Sample Rule holds for it as well.

\begin{lemma}\label{lem:5shared}
Under Assumptions~\ref{hyp:smooth} and~\ref{hyp:inter} (without assuming the convexity of $F$ or of any $f_i$), for all $\theta \in \mathbb{R}^d$ and $\beta > 0$, we have $\mathbb{E}\left[g^\mu_{v,\mathrm{sh}}(\theta)\right] = \nabla F^\mu(\theta)$ and
\begin{equation*}
\mathbb{E}_k \left[\|g^{\mu_k}_{v,\mathrm{sh}}(\theta_k)\|^2\right] \le 2D\,c_1(m)\left(F(\theta_k)-F(\theta^\star)\right) + \mu_k^2\Big(c_2(m) + \Big(1 + \frac1\beta\Big)\frac{d^2L_{\max}^2}{4}\Big),
\end{equation*}
with $D = 1 + (1+\beta)(d-1)$.
\end{lemma}

\begin{proof}
In this proof, we use the same arguments as in the proof of Lemma~\ref{lem:5}. Conditionally on $v$, let $f_v(\theta) \defeq \frac1m\sum_{i \in v} f_i(\theta)$. Lemma~\ref{lem:2} applied to $f_v$ gives $\mathbb{E}_U\left[g^{\mu_k}_{v,\mathrm{sh}}(\theta_k) \mid v\right] = \nabla f_v^{\mu_k}(\theta_k)$, and averaging over $v \sim \mathcal{U}(\mathcal{V}_m)$ yields $\mathbb{E}\left[g^{\mu_k}_{v,\mathrm{sh}}(\theta_k)\right] = \nabla F^{\mu_k}(\theta_k)$.
By Taylor's theorem, write $g^{\mu_k}_{v,\mathrm{sh}}(\theta_k) = z_v + \xi_v$, where $z_v = d\langle \nabla f_v(\theta_k), U\rangle U$ and $\|\xi_v\| \le \frac{dL_{\max}\mu_k}{2}$. Since $\mathbb{E}_U\left[\|z_v - \nabla f_v(\theta_k)\|^2 \mid v\right] = (d-1)\|\nabla f_v(\theta_k)\|^2$, decomposing the variance and applying Young's inequality gives
\begin{align*}
\mathbb{E}_U\left[\|g^{\mu_k}_{v,\mathrm{sh}}(\theta_k)\|^2 \,\middle|\, v\right]
&\le \|\nabla f_v^{\mu_k}(\theta_k)\|^2 + \mathbb{E}_U\left[\|(z_v - \nabla f_v(\theta_k)) + \xi_v\|^2 \,\middle|\, v\right] \\
&\le \|\nabla f_v^{\mu_k}(\theta_k)\|^2 + (1+\beta)(d-1)\|\nabla f_v(\theta_k)\|^2 + \Big(1 + \frac1\beta\Big)\frac{d^2L_{\max}^2\mu_k^2}{4}.
\end{align*}
Taking the expectation over $v \sim \mathcal{U}(\mathcal{V}_m)$, Lemma~\ref{lem:4} and the proof of Lemma~\ref{lem:5} give
\begin{align*}
    \mathbb{E}_v\left[\|\nabla f_v^{\mu_k}(\theta_k)\|^2 \right] &\le 2c_1(m)\left(F(\theta_k) - F(\theta^\star)\right) + \mu_k^2c_2(m), \\
    \mathbb{E}_v\left[\|\nabla f_v(\theta_k)\|^2 \right] &\le 2c_1(m)\left(F(\theta_k) - F(\theta^\star)\right).
\end{align*} Summing both terms and using $1 + (1+\beta)(d-1) = D$ concludes the proof.
\end{proof}

Since the proofs of Theorems~\ref{th1}, \ref{thm:linear_conv} and~\ref{thm:pl_convergence} and of Corollaries~\ref{cor_1}, \ref{cor_2} and~\ref{cor:pl_optimal_step} use the estimator only through its expectation and the second-moment bound of Lemma~\ref{lem:5}, they hold for $g^\mu_{v,\mathrm{sh}}$ with $\mathcal{L}(m)$ and $\tilde{c}_2(m)$ replaced by
\begin{equation*}
    \mathcal{L}_{\mathrm{sh}}(m) \defeq Dc_1(m) \qquad\text{and}\qquad \tilde{c}_{2,\mathrm{sh}}(m) \defeq c_2(m) + \Big(1 + \frac1\beta\Big)\frac{d^2L_{\max}^2}{4}.
\end{equation*}
In the strongly convex and PL settings, the query complexity guaranteed for the shared-direction estimator is therefore, as in Section~\ref{query-complexity}, $\mathrm{NFE}_{\mathrm{sh}}(m, \varepsilon) \defeq 2C_\varepsilon\,\Phi_{\mathrm{sh}}(a, m)$, where $\Phi_{\mathrm{sh}}(a, t) \defeq t/\left(-\log(1 - a/\mathcal{L}_{\mathrm{sh}}(t))\right)$, with the same $C_\varepsilon$ and $a$ as in $\mathrm{NFE}(m, \varepsilon) = 2C_\varepsilon\,\Phi(a, m)$.

\begin{proposition}[Shared versus Independent Directions]
\label{prop:shared}
In the strongly convex and PL settings of Theorem~\ref{thm:query_complexity}, we have for every $m \in \{1, \dots, n\}$, $\mathrm{NFE}(m, \varepsilon) \le \mathrm{NFE}_{\mathrm{sh}}(m, \varepsilon)$, with equality for $m = 1$. In particular, $\min_m \mathrm{NFE}(m, \varepsilon) \le \min_m \mathrm{NFE}_{\mathrm{sh}}(m, \varepsilon)$.

Moreover, $m=1$ remains a safe default:

\begin{equation*}
    \mathrm{NFE}_{\mathrm{sh}}(1,\varepsilon) \le \frac76 \operatorname*{min}_{1 \le m \le n}\mathrm{NFE}_{\mathrm{sh}}(m,\varepsilon),
\end{equation*}
and the critical batch size $m_{\mathrm{crit,sh}} = \frac{\Les}{B} = \frac{m_{\mathrm{crit}}}{D}$.
\end{proposition}

Thus, in terms of guaranteed query complexity and under interpolation, assigning an independent direction to each sampled component is never worse than sharing a single direction across the mini-batch, and the two estimators coincide for $m = 1$. Intuitively, sharing a direction prevents the averaging of directional variance across the batch (which remains proportional to $D$), so that mini-batching only reduces the data-sampling noise.

\begin{proof}[\textbf{Proof of Proposition~\ref{prop:shared}}]
Since $m c_1(m) = \Les + (m-1)B$, we have $\mathcal{L}_{\mathrm{sh}}(m) - \mathcal{L}(m) = (D-1)\left(c_1(m) - \frac{\Les}{m}\right) = (D-1)\frac{(m-1)B}{m} \ge 0$, with equality for $m = 1$. As $\mathcal{L}(m) \ge L \ge 2a$ and $t \mapsto -\log(1 - a/t)$ is decreasing on $(a, +\infty)$, this gives $\Phi(a, m) \le \Phi_{\mathrm{sh}}(a, m)$, with equality for $m = 1$.

We have $\mathrm{NFE}_{\mathrm{sh}}(1, \varepsilon) = \mathrm{NFE}(1, \varepsilon)$ and $\mathrm{NFE}(m,\varepsilon) \le \mathrm{NFE}_{\mathrm{sh}}(m, \varepsilon)$ for all $m\in\{1, \ldots, n\}$. Hence, by item~3 of Proposition~\ref{prop:asymmetry-regret} and since $D\kappa_{\mathrm{obj}} \ge 2$:

\begin{align*}
    \mathrm{NFE}_{\mathrm{sh}}(1, \varepsilon) = \mathrm{NFE}(1, \varepsilon) &\le \left(1 + \frac{1}{2(2D\kappa_{\mathrm{obj}}-1)}\right)\operatorname*{min}_{1\le m\le n}\mathrm{NFE}(m,\varepsilon)\\
    & \le \left(1 + \frac{1}{2(2D\kappa_{\mathrm{obj}}-1)}\right)\operatorname*{min}_{1\le m\le n}\mathrm{NFE}_{\mathrm{sh}}(m,\varepsilon)\\
    &\le \frac{7}{6}\operatorname*{min}_{1 \le m \le n}\mathrm{NFE}_{\mathrm{sh}}(m,\varepsilon)
\end{align*}

Hence, for the critical batch size, we have 

\begin{equation*}
    \frac{m\mathcal L_{\mathrm{sh}}(m)}{\mathcal L_{\mathrm{sh}}(1)} = \frac{D(\Les +(m-1)B)}{D\Les} = 1 + \frac{(m-1)B}{\Les},
\end{equation*}
with therefore $m_{\mathrm{crit,sh}} = \frac{\Les}{B} = \frac{m_{\mathrm{crit}}}{D}$.
\end{proof}

\section{Experimental Details}
\label{sec:exp_details}

\paragraph{Reproducibility.} All random seeds are fixed, and the experiments can be reproduced from the description below.

\paragraph{Common parameters.} In all experiments, $n = 5000$, $d = 10$, $\beta = 1$ (so that $D = 19$), $\mu = 10^{-4}$, and the batch sizes are $m \in \{1, 2, 5, 10, 20, 50, 100, 200, 500, 1000, 2000, 5000\}$. Each reported NFE is computed from $16$ independent runs. Mini-batches are drawn uniformly without replacement, and directions uniformly on $\mathbb{S}^{d-1}$. For a given problem, the random numbers of the runs are generated from the same seed for every batch size and every step size.

\paragraph{Initialization.} For the least-squares problem and the PL objective, $\theta_1 = \theta^\star + u$, where $u$ is drawn uniformly on the unit sphere, independently for each run, so that $\|\theta_1 - \theta^\star\| = 1$. For the hard instance, every run starts from $\theta_1 = \theta^\star + (e_1 + e_2)/\sqrt{2}$, which satisfies $\langle \theta_1 - \theta^\star, e_1\rangle^2 = \frac12\|\theta_1 - \theta^\star\|^2$, as in Proposition~\ref{prop:zo-batching}.

\paragraph{Stopping rule.} The error is the empirical mean over the $16$ runs of $\|\theta_k - \theta^\star\|^2$, or of $F(\theta_k) - F(\theta^\star)$ for the PL objective. The reported NFE is the first NFE, a multiple of $2m$, at which the error is at most $10^{-4}$ times its initial value. A run is declared divergent if the error exceeds $10$ times its initial value, and is stopped after $4 \cdot 10^6$ function evaluations. All reported values are finite and below this budget.

\paragraph{Tuned step sizes.} The grid $c_\gamma \in \{2^{j/2} : -2 \le j \le 8\}$ is scanned from the largest to the smallest value. A run is stopped as soon as its NFE exceeds the best NFE found so far, and ties are broken in favor of the larger step size. A step size for which the run diverges is discarded. For the least-squares problem and the hard instance, the search is also capped at our guarantee, so that a tuned NFE above the guarantee would be reported as infinite; this never happens. For the PL objective, the cap is the NFE of the run with $c_\gamma = 1$.

\paragraph{Lower bound.} On the hard instance, the lower bound of Proposition~\ref{prop:zo-batching} reported in Section~\ref{numexp} is the closed form
\begin{equation*}
    \frac{(d+1)L_{\max} + (m-1)B}{8\alpha} \log\left(\frac{\|\theta_1-\theta^\star\|^2}{2\varepsilon}\right),
\end{equation*}
with $L_{\max} = \Lambda$, $\alpha = 1$, $\|\theta_1 - \theta^\star\| = 1$ and $\varepsilon = 10^{-4}$.

\paragraph{Resolution at large batch sizes.} The NFE is a multiple of $2m$, and few iterations are needed at large $m$: for instance, $4$ iterations at $m = 5000$ for the least-squares problem of Figure~\ref{fig:critical_batch}. The ratios reported at $m = 5000$ are therefore coarse: one more or one fewer iteration changes them by about $20$ to $25\%$.

\end{document}